%% file: main.tex
\pdfoutput=1
\documentclass[10pt,letterpaper]{article}
\input{preamble}

\hypersetup{
  pdftitle={The Malice Floor: Robots Do Not Need to Be Cheaper Than You},
  pdfauthor={Yixi Liu, Haoyu Gao},
  pdfkeywords={automation, malice floor, agency cost, moral hazard, efficiency wages, verification cost, crowdsourcing}
}

\begin{document}
\thispagestyle{firstpage}

\input{0_abstract}

\begingroup
  \renewcommand\thefootnote{\fnsymbol{footnote}}
  \footnotetext[1]{Correspondence: \href{mailto:liuyixi2020@gmail.com}{\texttt{liuyixi2020@gmail.com}}. Working paper, December 2026. Reproducible code, datasets, and verification scripts accompany this manuscript.}
\endgroup

\clearpage
\setcounter{footnote}{0}
\input{1_intro}
\input{1b_related}
\input{2_stories}
\input{3_data}
\input{4_model}
\input{5_spiral}
\input{6_playbook}
\input{7_conclusion}

\clearpage
\bibliographystyle{plainnat}
\bibliography{refs}

\clearpage
\appendix
\input{app_a_extensions}
\input{app_b_proofs}
\input{app_c_numerics}
\input{app_d_data}

\end{document}

%% file: preamble.tex
\usepackage[letterpaper, margin=1.0in, top=0.92in, bottom=0.92in, headsep=13pt]{geometry}
\usepackage{amsmath,amsthm}
\ifdefined\XeTeXversion\else
\usepackage[T1]{fontenc}
\usepackage[utf8]{inputenc}
\fi
\usepackage{XCharter}
\usepackage[charter]{newtxmath}
\usepackage{microtype}
\usepackage{flafter}
\usepackage[section]{placeins}

\usepackage{booktabs,array,multirow,makecell,tabularx}
\usepackage{graphicx}
\usepackage{xcolor}
\usepackage[skins]{tcolorbox}
\usepackage{fancyhdr}
\usepackage{caption}
\usepackage{enumitem}
\usepackage{titlesec}
\usepackage{xurl}
\usepackage[numbers,sort&compress]{natbib}
\usepackage[colorlinks=true, linkcolor=PaperNavy, citecolor=PaperNavy, urlcolor=PaperNavy, breaklinks=true]{hyperref}

\definecolor{PaperNavy}{HTML}{1F3A5F}
\definecolor{PaperSlate}{HTML}{64748B}
\definecolor{PaperAmber}{HTML}{D95F02}
\definecolor{PaperCrimson}{HTML}{B91C1C}
\definecolor{PaperPine}{HTML}{0F766E}
\definecolor{PaperInk}{HTML}{1F2937}
\definecolor{PaperTint}{HTML}{F1F5F9}
\definecolor{PaperBorder}{HTML}{CBD5E1}
\definecolor{PaperRuleTint}{HTML}{F8FAFC}

\fancypagestyle{firstpage}{
  \fancyhf{}

}

\titleformat{\section}{\large\bfseries\color{black}}{\thesection.}{0.5em}{}
\titleformat{\subsection}{\normalsize\bfseries\color{black}}{\thesubsection.}{0.5em}{}
\titleformat{\subsubsection}{\normalsize\itshape\color{black}}{\thesubsubsection.}{0.5em}{}
\titlespacing*{\section}{0pt}{13pt plus 3pt minus 2pt}{5pt plus 2pt}
\titlespacing*{\subsection}{0pt}{10pt plus 2pt minus 2pt}{4pt plus 1pt}
\titlespacing*{\subsubsection}{0pt}{8pt plus 2pt minus 1pt}{3pt plus 1pt}

\renewenvironment{abstract}{%
  \noindent\textbf{\normalsize Abstract}\par\vspace{3pt}\noindent\ignorespaces
}{\par}

\theoremstyle{plain}
\newtheorem{theorem}{Theorem}
\newtheorem{lemma}{Lemma}
\newtheorem{proposition}{Proposition}
\newtheorem{corollary}{Corollary}

\theoremstyle{definition}
\newtheorem{assumption}{Assumption}

\theoremstyle{remark}

\newtcolorbox{frontcard}{
  enhanced,
  colback=PaperTint,
  colframe=PaperBorder,
  boxrule=0.6pt,
  arc=6pt,
  left=15pt, right=15pt, top=12pt, bottom=12pt,
  before skip=0pt, after skip=8pt
}

\newtcolorbox{answerbox}[1][Our answer]{
  enhanced,
  colback=PaperTint,
  colframe=PaperNavy,
  colbacktitle=PaperNavy,
  coltitle=white,
  fonttitle=\bfseries\sffamily\small,
  title=#1,
  boxrule=0.7pt,
  arc=4pt,
  left=10pt, right=10pt, top=9pt, bottom=9pt,
  toptitle=3.5pt, bottomtitle=3.5pt,
  before skip=10pt, after skip=16pt
}

\newtcolorbox{rulebox}[1][The replacement rule]{
  enhanced,
  attach boxed title to top left={xshift=10pt, yshift*=-\tcboxedtitleheight/2},
  boxed title style={
    colback=PaperNavy,
    colframe=PaperNavy,
    arc=3pt,
    boxrule=0pt,
    left=6pt, right=6pt, top=2pt, bottom=2pt
  },
  colback=PaperRuleTint,
  colframe=PaperNavy!65,
  coltitle=white,
  fonttitle=\bfseries\sffamily\footnotesize,
  title=#1,
  boxrule=0.6pt,
  arc=4pt,
  left=10pt, right=10pt, top=10pt, bottom=8pt,
  before skip=10pt, after skip=10pt
}

\setlist[itemize]{itemsep=2pt, topsep=3pt, parsep=0pt, leftmargin=1.4em}
\setlist[enumerate]{itemsep=2pt, topsep=3pt, parsep=0pt, leftmargin=1.6em}

%% file: 0_abstract.tex
\providecommand{\papertitle}{The Malice Floor: Robots Do Not Need to Be Cheaper Than You}
\providecommand{\paperauthors}{Yixi Liu\textsuperscript{*} \qquad Haoyu Gao}

\begin{frontcard}
\begin{center}
{\Large\bfseries\color{PaperNavy}The Malice Floor:\\Robots Do Not Need to Be Cheaper Than You\par}
\vspace{8pt}
{\normalsize\bfseries\paperauthors\par}
\end{center}
\vspace{4pt}
\begin{abstract}
Standard automation models compare machine prices with posted wages, yet certified human output also incurs undetected adversarial losses and ongoing verification overhead. We formalize the Malice Floor ($M_{\min} > 0$), a strictly positive lower bound on effective human unit cost caused by self-interested worker gaming and persistent checking bills. At a fixed positive wage, those non-wage costs add a fraction $\tau$ to payroll and advance replacement parity by $\log_2(1+\tau)$ halvings under exponential machine decline. When wages and monitoring designs adjust jointly, the Malice Floor is the infimum across all admissible contracts, below which even unpaid labor costs more than automation. We characterize when this floor remains strictly positive and show that a recurring human-review bill ($M_R = q_R u_R$ for review share $q_R$ and unit review cost $u_R$) stalls replacement once $M_R \ge M_{\min}$. Under independent majority voting near random guessing, how accuracy responds to pay determines whether total voting cost vanishes at zero wage. We calibrate this wedge across nine work categories; in our anonymous micro-task benchmark (\$2/hr at 200 tasks/hr), one-second screening at \$8/hr exceeds the wage once usable share drops below 22.22\%. Because these thresholds price output under specified protocols, realized adoption also depends on task substitutability and rival employers' choices.
\end{abstract}
\vspace{6pt}
\end{frontcard}

\begin{figure}[ht!]
\centering
\includegraphics[width=\linewidth]{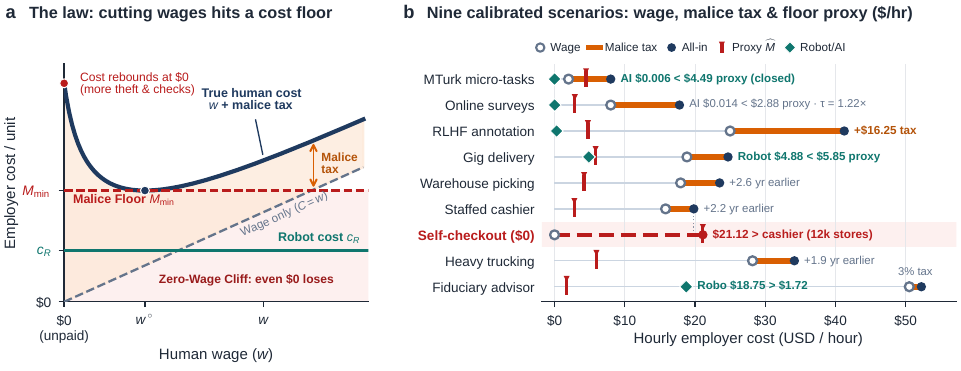}
\caption{\textbf{In the illustrated contract, the Malice Floor makes paid work cheaper than unpaid labor.} (a)~Cost-versus-wage U-curve, $C_H(w) = w + m(w) + v(w)$ (wage, malice loss, and checking): the malice wedge (amber) widens as pay falls and rebounds at zero wage to a Malice Floor $M_{\min}$ (crimson; $C_H(0)=\$4.87$, efficiency wage $w^\circ=\$0.81$ at $M_{\min}=\$2.48$, $c_R=\$1.15$), below which machines $c_R$ (green) win. (b)~Nine calibrated scenarios (\$/hr, Section~\ref{sec:data}), with single-protocol proxies $\widehat M$: unpaid self-checkout costs \$21.12/hr vs.\ \$19.83/hr for staffed cashiers (12,000 Dollar General stores); Mechanical Turk faces \$0.006/hr AI vs.\ a \$4.49/hr proxy; gig delivery robots (\$4.88/hr) beat \$5.85/hr; physical leads span 1.9--2.6~years; fiduciary work keeps a 3\% tax.}
\label{fig:teaser}
\end{figure}

%% file: 1_intro.tex
\section{Introduction}
\label{sec:intro}

On September 30, 2026, Amazon closed Mechanical Turk, the online market where task-paid workers had labeled a generation of machine learning datasets~\cite{kauffman2026mturk}. New registrations had stopped two months earlier, and the closure notice offered only one sentence of explanation: ``We regularly evaluate our programs, tools, and services and make adjustments based on those assessments''~\cite{mturk2026shutdown}. Because that notice leaves the economic cause unstated, it raises a broader pricing question: what must a machine cost to replace even unpaid human work?

The Turk concealed a person inside a machine long before it became a labor market. In 1770, Wolfgang von Kempelen displayed a chess automaton to the Habsburg court with a human master folded inside~\cite{standage2002turk}. When Amazon launched its platform in 2005, Jeff Bezos described its workforce as ``artificial artificial intelligence''~\cite{barr2006ai,pontin2007artificial}. Almost two decades later, \citet{veselovsky2023artificial} titled a study ``Artificial Artificial Artificial Intelligence'' after documenting that crowd workers had begun pasting language-model outputs into their submissions. Standard automation models still use wage parity as the benchmark when either technology can deliver the required quality~\cite{acemoglu2018race}.

Self-checkout shifts scanning from a paid cashier to an unpaid shopper while altering both supervision and customer mix. A computer-vision audit of checkout lanes found scan shrink 16.7 times higher at self-checkout than at staffed lanes, corroborating earlier academic measurements~\cite{grabango2023sco,beck2018sco}. Six months after that audit, Dollar General removed self-checkout from 12,000 stores~\cite{retaildive2024dollargeneral} because unpaid scanning proved more expensive than staffed checkout.

Crowd work creates a related wedge because the posted price per raw submission sits far below the cost per usable answer. In one audit, only 2.6\% of Mechanical Turk responses passed basic validity checks~\cite{webb2022too}, whereas a language model that outperforms crowd workers on text annotation charges under \$0.003 per item~\cite{gilardi2023chatgpt}. Moreover, monitoring human workers remains porous even when employers fund it directly. A ring of insiders and drivers stole more than \$2.5 million from DoorDash through phantom orders before federal prosecutors intervened~\cite{doj2026doordashphantom}.

Reducing the wage lowers only one of the three bills that a human worker imposes per certified unit. Alongside the wage, an employer incurs the malice loss from undetected theft, phantom work, and copied answers plus the checking cost of screening, audits, redundant copies, and supervision. Together, those two non-wage bills form the malice tax, whose ratio to payroll is the malice tax rate $\tau$. Taking the infimum of effective human unit cost across all non-negative wages and admissible verification designs defines the Malice Floor ($M_{\min} > 0$). Figure~\ref{fig:teaser}a shows this floor on a U-shaped cost curve where lowering pay eventually increases total cost, although a strictly positive floor also arises without a rebound.

Isolating the Malice Floor as a distinct economic mechanism requires a clear three-way boundary, summarized in Table~\ref{tab:taxonomy}. General agency cost encompasses passive effort aversion, honest competence noise, and turnover friction without adversarial intent. By contrast, subjective human malice refers to intentional, privately profitable, counter-adaptive exploitation of monitoring blind spots, including theft, phantom orders, bribed overrides, and pasted model answers whose private gain persists even at zero wage. On the machine side, robot safety, specification, and vendor risk involves no personal financial utility to steal goods or accept bribes. Patchable software bugs and reward-hacking defenses enter the machine's certified unit cost $c_R(t)$, whereas recurring human exception review creates a machine floor $M_R = q_R u_R$ (where $q_R \in [0,1]$ denotes the share of machine outputs routed to human review and $u_R > 0$ denotes the cost per reviewed unit) and shared providers generate correlated failure variance.

\begin{table}[t]
\centering
\caption{\textbf{Three distinct agency and reliability costs in human-versus-machine replacement.} Subjective human malice differs from passive effort-aversion agency cost at zero pay and from non-pecuniary machine specification or vendor risk under falling automation costs.}
\label{tab:taxonomy}
\footnotesize
\setlength{\tabcolsep}{4.5pt}
\begin{tabularx}{\textwidth}{@{}
  >{\raggedright\arraybackslash}p{2.95cm}
  >{\raggedright\arraybackslash}p{4.15cm}
  >{\raggedright\arraybackslash}p{3.65cm}
  >{\raggedright\arraybackslash}X@{}}
\toprule
{\bfseries Cost category} & {\bfseries Underlying mechanism} & {\bfseries Behavior at $w = 0$} & {\bfseries Effect on automation} \\
\midrule
{\bfseries General agency cost}~\cite{jensen1976theory,holmstrom1979moral,shapiro1984equilibrium} &
Passive effort aversion, honest competence noise, coordination, and turnover friction &
Participation stops; zero active extraction &
Shifts equilibrium wages, rents, or unemployment within a human-only market \\[3pt]
{\bfseries Subjective human malice} (this paper) &
Strategic exploitation with private capture (theft, fake work, bribes, stolen IDs, pasted AI) &
Private gain survives at $w = 0$; active gaming defeats static checks &
Locks an irreducible Malice Floor $M_{\min} > 0$, triggers the Zero-Wage Cliff ($c_R < M_{\min}$), and drives cross-platform contagion \\[3pt]
{\bfseries Robot safety and vendor risk}~\cite{metr2025reward,weston2024crowdstrike} &
Specification bugs, reward hacking, distribution shift, and correlated upstream outages; no private financial capture &
No personal profit motive; recurring human review imposes machine floor $M_R = q_R u_R$ &
Patchable bugs enter falling $c_R(t)$; recurring review floor $M_R = q_R u_R$ stalls replacement; shared vendors create correlated failure variance \\
\bottomrule
\end{tabularx}
\end{table}

These distinctions yield three replacement thresholds. Wage parity compares machine cost with posted pay, contract parity (termed malice parity at a fixed wage) adds current verification expenses and residual malice losses, and the Zero-Wage Cliff compares machine cost with the Malice Floor across all admissible wages and designs. Figure~\ref{fig:teaser}b places nine calibrated scenarios on a common hourly scale whose relative positions reflect the checks required by each protocol.

\begin{answerbox}
At equal quality, a machine can cost less than the current contract while a redesigned human contract remains cheaper. For instance, in Figure~\ref{fig:teaser}a a hypothetical machine costing \$3 per unit outperforms unpaid work at \$4.87 but loses to a worker paid \$0.81 whose effective cost reaches the Malice Floor at \$2.48. This gap between contract parity and the Malice Floor governs settings where an employer can redesign incentives and monitoring together.
\end{answerbox}

We make five contributions.
\begin{itemize}
\item \emph{A formal model of the Malice Floor} (Section~\ref{sec:model}) prices human work as wage, malice loss, and checking cost alongside a machine alternative, separates worker malice from passive agency friction and vendor risk (Table~\ref{tab:taxonomy}), and identifies the liquidity caps, judgment-proof entrants, and statutory deposit bans that prevent contracting the floor away.
\item \emph{Two timing and extinction theorems} (Section~\ref{sec:model}) date replacement by showing that each doubling of effective cost over payroll advances contract parity by one price halving (Malice Parity Theorem), while a strictly positive Malice Floor keeps unpaid work uncompetitive once recurring machine review stays below it (Zero-Wage Cliff Theorem).
\item \emph{Public evidence} (Sections~\ref{sec:stories}, \ref{sec:data}, and~\ref{sec:spiral}) calibrates the malice tax across nine categories, documents six empirical cases spanning crowd work, delivery, retail, and warehousing, and fits price-decline rates to sixty-eight records.
\item \emph{Contagion and safeguards} (Section~\ref{subsec:contagion}) establish when rival automation triggers a cross-platform migration cascade (Malice Contagion Theorem), while three propositions price covert model pasting, honesty bonds, and correlated vendor limits.
\item \emph{A sector playbook} (Section~\ref{subsec:playbook}) organizes six occupational scenarios by malice exposure and contractual safeguards.
\end{itemize}
The appendix provides full model extensions, mathematical proofs, numerical verification, and complete source tables.

%% file: 1b_related.tex
\paragraph*{Related work.} \textit{Agency costs and efficiency wages.} In efficiency-wage theory, pay above the market rate disciplines workers who could shirk or steal because dismissal forfeits the wage premium~\cite{shapiro1984equilibrium}, while fair pay elicits effort through partial gift exchange~\cite{akerlof1982labor,akerlof1990fair}. Principal-agent theory prices hidden actions and residual agency losses~\cite{holmstrom1979moral,jensen1976theory}, deferred earnings and performance bonds deter malfeasance~\cite{lazear1981agency,becker1974law}, empirical studies measure how employee theft and opportunism respond to supervision~\cite{dickens1989employee,nagin2002monitoring}, and monitoring and pay adjust jointly in equilibrium~\cite{allgulin2002monitoring}. While effective at characterizing internal incentives, these models optimize contracts inside a closed human labor market where each replacement worker also introduces agency costs. Higher monitoring bills or shirking therefore shift equilibrium wages, continuation rents, or involuntary unemployment without driving human labor out of the market at zero wage. Building on the boundary in Table~\ref{tab:taxonomy}, we retain worker malice that survives at zero pay and resists bonding constraints, then pair that irreducible floor with an exogenous, exponentially declining machine alternative $c_R(t)$ lacking personal financial utility. That combination produces three predictions absent from closed human-market agency theory: a $\log_2(1+\tau)$ displacement advance over wage parity (Theorem~\ref{thm:parity}), zero-wage unemployability below $M_{\min}$ (Theorem~\ref{thm:cliff}), and cross-platform contagion (Theorem~\ref{thm:contagion}).

\textit{Crowdsourcing reliability and synthetic collapse.} Redundancy recovers reliable labels from noisy annotators. Dawid and Skene estimate each worker's error rates~\cite{dawid1979maximum}, Condorcet-type theorems bound the votes required by a majority rule~\cite{grofman1983thirteen}, a few non-expert labels can match an expert~\cite{snow2008cheap}, and subsequent studies decide when to purchase an additional label~\cite{sheng2008get} and how to allocate a fixed budget~\cite{karger2014budget}. Empirical accounts document crowd-work conditions~\cite{kittur2013future,gray2019ghost} and malicious annotators~\cite{gadiraju2015understanding}, while audits report declining data quality~\cite{chmielewski2020mturk,peer2022data,webb2022too} and answers pasted from language models~\cite{veselovsky2023artificial} that an automated API can supply directly~\cite{gilardi2023chatgpt}. When ground truth is scarce, spot checks and peer reports also shape worker incentives~\cite{gao2020incentivizing}. Although these studies design aggregation algorithms or measure contamination, they rarely price how falling pay expands the share of cheaters inside a certification rule. Taking each certification rule as given, we price each submission, allow cheating shares to rise as wages fall, and derive how rapidly voting accuracy must improve near zero pay for total labor cost to vanish.

\textit{Economics of automation.} Task-based models explain which jobs machines absorb first: routine tasks~\cite{autor2003skill,autor2022labor}, followed by any task whose machine price falls below the wage~\cite{acemoglu2018race,acemoglu2019automation}, with documented effects on employment and earnings~\cite{acemoglu2020robots}. Related work examines whether AI should imitate or augment people~\cite{brynjolfsson2022turing}, evaluates who gains from adoption~\cite{korinek2021artificial}, and models how automation alters team incentives~\cite{dogan2022managing}. While foundational, standard task-allocation frameworks treat posted payroll as the competitive threshold, implying that workers can preserve employment by accepting lower wages. Keeping task boundaries fixed, we replace that payroll benchmark with the Malice Floor $M_{\min}$ across the full menu of admissible wages and monitoring contracts, showing how persistent non-wage verification shifts both the timing and feasibility of human employment.

\textit{Trust, verification, and liability.} Markets with hidden quality unravel when bad types displace good ones~\cite{akerlof1970market,rothschild1976equilibrium}. As automated systems expand, remaining operators can become moral crumple zones absorbing blame for machine failures~\cite{elish2019moral}, while a single defective software update can disable millions of endpoints simultaneously~\cite{weston2024crowdstrike}. Extending adverse-selection unraveling to competing platforms, we show how displaced cheaters migrate toward platforms that still hire people, turning rival automation into a strategic complement that can collapse crowdsourcing across an entire market (Theorem~\ref{thm:contagion}). We also price the honesty bonds that keep verifiable workers employable and the scale cap that correlated vendor failures impose on any single automated provider.

%% file: 2_stories.tex
\section{Six Malice Parity Stories}
\label{sec:stories}

\begin{figure}[t!]
\centering
\includegraphics[width=\linewidth]{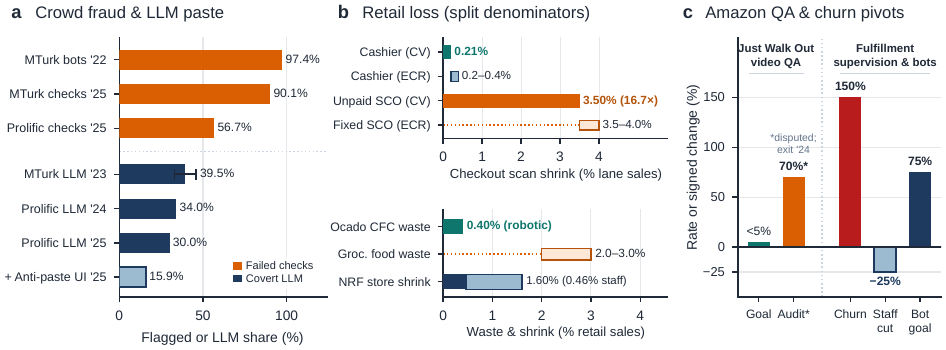}
\caption{\textbf{Cheating appears in each pipeline we can audit.} (a)~Crowd responses failing checks (orange) or generated by a language model (blue), 2022 to 2025, with the 33\% to 46\% range on 2023 Mechanical Turk summaries~\cite{webb2022too,oconnell2025caution,veselovsky2023artificial,zhang2024generative,veselovsky2025prevalence}. (b)~Top: checkout scan shrink at staffed lanes and self-checkout~\cite{grabango2023sco,beck2018sco}. Bottom, on a separate axis: Ocado warehouse compared with supermarket food waste and US store shrink~\cite{ocado2021annual,nrf2023nrss}. (c)~Just Walk Out manual review (disputed by Amazon), warehouse annual turnover, Shreveport 25\% staff reduction (-25\%), and 75\% automation target~\cite{wayt2024justwalkout,kantor2021amazon,weise2025shreveport}.}
\label{fig:cases}
\end{figure}

Each of the six stories summarized in Table~\ref{tab:stories} begins with a paid job and ends with a firm that closed the task, automated it, or expanded supervision (Figure~\ref{fig:cases}). In each case, the employer's effective bill contains two lines: the posted wage and a second line reflecting both undetected losses and the checks required to curb them.

\begin{table}[t!]
\caption{\textbf{Six malice parity stories from 2020 to 2026.} In each case, people performed a paid job, cheating or gaming added a second bill, and the firm responded with tighter checks, automation, or closure. The final column records what replaced the human workers.}
\label{tab:stories}
\centering
\footnotesize
\renewcommand{\arraystretch}{1.15}
\begin{tabular}{@{}>{\raggedright\arraybackslash}p{0.12\linewidth}>{\raggedright\arraybackslash}p{0.28\linewidth}>{\raggedright\arraybackslash}p{0.27\linewidth}>{\raggedright\arraybackslash}p{0.25\linewidth}@{}}
\toprule
Sector & How malice or gaming showed up & Checking cost or breakdown & What replaced it \\
\midrule
Crowd text and surveys & Only 2.6\%--9.9\% of Mechanical Turk responses usable; workers pasted model output into 33\%--46\% of summaries and about 30\%--34\% of Prolific tasks~\cite{webb2022too,oconnell2025caution,veselovsky2023artificial,veselovsky2025prevalence,zhang2024generative} & Combined anti-pasting measures reduced model use only to 15.9\%; a discard rate above 90\% raised usable cost more than tenfold (\$4.36 per usable response on Mechanical Turk, \$1.90 on Prolific)~\cite{veselovsky2025prevalence,douglas2023data,oconnell2025caution} & Direct model labeling at under \$0.003 an item and 25 points higher accuracy; Mechanical Turk closed on Sep 30, 2026~\cite{gilardi2023chatgpt,mturk2026shutdown,kauffman2026mturk} \\
\addlinespace
Food delivery & Insider and driver rings looped phantom DoorDash orders for more than \$2.5M and took over \$1M in wages; disputes cost 1\%--3\% of platform revenue~\cite{doj2026doordashphantom,doj2024doordashtakeover,korefi2025delivery} & After a UK Home Office meeting in Jun 2025, Just Eat moved to daily facial checks and Deliveroo and Uber Eats promised more frequent checks~\cite{ukhomeoffice2025delivery} & Locked robots and drones: Starship (more than 10M deliveries), Coco (\$1.95 fee), Serve (up to 2,000 robots on Uber Eats), Meituan (more than 900k drone orders)~\cite{starship2026tenmillion,coco2025,serverobotics2025sec,meituan2025autonomous,meituan2026drone} \\
\addlinespace
Checkout and inventory & US retail shrink of \$112.1B in 2022, 1.60\% of sales, 29\% of it internal theft~\cite{nrf2023nrss} & Unpaid self-checkout: 3.50\% scan shrink compared with 0.21\% at staffed lanes (16.7 times; academic audit 3.5\%--4.0\% compared with 0.2\%--0.4\%); Dollar General pulled self-checkout from 12,000 stores~\cite{grabango2023sco,beck2018sco,retaildive2024dollargeneral} & Closed robotic fulfillment centers (Ocado food waste 0.40\% of sales compared with 2\%--3\% in supermarkets)~\cite{ocado2021annual} \\
\addlinespace
Cashierless grocery & About 1,000 workers in India reported to review about 700 of each 1,000 Just Walk Out sales in mid-2022; Amazon disputes the 70\% figure~\cite{wayt2024justwalkout} & Reported review share of 70\% compared with an internal goal below 5\%, with delayed receipts; dropped from Amazon Fresh in Apr 2024~\cite{wayt2024justwalkout} & Dash Carts that scan and weigh each item, and automated picking in closed warehouses~\cite{wayt2024justwalkout} \\
\addlinespace
Account overrides & Sellers paid Amazon insiders more than \$100k in bribes; more than two dozen Meta staff and guards fired or disciplined for hijacking accounts~\cite{doj2020rosenberg,doj2023rosenberg,grind2022metaoops} & Meta's manual recovery tickets increased from about 22k (2017) to more than 50k (2020), and human exception handlers became a market for bribes~\cite{grind2022metaoops} & Hardware passkeys and automated policy enforcement with no human override \\
\addlinespace
Warehouses & Turnover near 150\% a year, two in three new hires gone within 90 days under time-off-task tracking~\cite{kantor2021amazon,delrey2022memo} & About \$8B a year for attrition, recruiting, onboarding, and supervision~\cite{ellis2022attrition} & Shreveport: about 1,000 robots, 25\% fewer staff, \$0.30 less per item, goal of 75\% automated tasks; Digit and Figure 02 humanoids~\cite{weise2025shreveport,agility2024gxo,figure2025bmw} \\
\bottomrule
\end{tabular}
\end{table}

\paragraph*{\textit{Crowd work stopped being human work.}} Of 529 Mechanical Turk responses to one survey, only 14, or 2.6\%, passed six validity filters~\cite{webb2022too}. A 2025 comparison found 9.89\% of Mechanical Turk responses usable compared with 43.34\% on Prolific~\cite{oconnell2025caution}, while an earlier study priced a usable response at \$4.36 on Mechanical Turk and \$1.90 on Prolific~\cite{douglas2023data} (Figure~\ref{fig:cases}a; Table~\ref{tab:stories}, row~1). Because random bots and junk submissions err half the time, Section~\ref{sec:spiral} shows why majority voting requires quadratically more redundant copies as distrust increases. A newer form of gaming is even harder to cancel by voting. Between 33\% and 46\% of text summaries written by Mechanical Turk workers in a 2023 study came from a language model~\cite{veselovsky2023artificial}, and 34.0\% of Prolific participants reported using one on open survey questions~\cite{zhang2024generative}. On curated summarization tasks, nearly 30\% of workers used a model, and combined anti-pasting interventions (explicit rules, image-rendered text, and disabled copy and paste) lowered that share only to 15.9\%~\cite{veselovsky2025prevalence}. Those safeguards eliminated roughly half of the cheating while leaving the other half intact. Moreover, pasted answers agree with one another, causing additional votes to amplify the model's mistakes rather than cancel them (Section~\ref{sec:spiral}). Used directly without examples, the model itself labeled text about 25 percentage points more accurately than crowd workers for under \$0.003 per item~\cite{gilardi2023chatgpt}. Mechanical Turk closed on September 30, 2026~\cite{mturk2026shutdown}.

\paragraph*{\textit{Delivery runs on borrowed identities.}} Delivery platforms absorb losses from both couriers and support insiders. Insiders and drivers abused employee credentials to loop phantom DoorDash orders worth more than \$2.5 million, and by February 2026 five defendants had been sentenced and ordered to repay \$2,590,195~\cite{doj2026doordashphantom}. In a separate scheme, conspirators persuaded support staff to transfer driver accounts and stole more than \$1 million in wages~\cite{doj2024doordashtakeover}, while order errors and disputed deliveries cost restaurants 1\% to 3\% of platform revenue~\cite{korefi2025delivery}. Monitoring intensified alongside these losses. After the UK Home Office met delivery platforms on June 30, 2025 regarding riders who rent out accounts, Just Eat shifted from monthly to daily facial checks, and Deliveroo and Uber Eats committed to more frequent checks within 90 days~\cite{ukhomeoffice2025delivery}. Yet facial matching on an existing account does little to block stolen identities: 19 defendants opened more than 2,000 rideshare and delivery accounts using stolen credentials~\cite{doj2021barbosa,smiley2024priscila}. Automated fleets remove that identity vulnerability entirely. Starship has surpassed 10 million deliveries~\cite{starship2026tenmillion}, Coco charges \$1.95 per delivery~\cite{coco2025}, Serve is deploying up to 2,000 robots on Uber Eats~\cite{serverobotics2025sec}, and Meituan's drones completed more than 780,000 orders by late 2025~\cite{meituan2025autonomous} and more than 900,000 by mid-2026, with operating costs declining 40\% to 50\% per year~\cite{meituan2026drone}. Similarly, Waymo completed more than 14 million paid autonomous trips in 2025~\cite{waymo2025review}. Because these machines eliminate both the wage and the rider's malice tax, adoption arrives earlier than nominal payroll alone suggests (Sections~\ref{sec:data} and~\ref{sec:model}), while Section~\ref{sec:playbook} explains why upfront deposits cannot deter operators with minimal assets to forfeit.

\paragraph*{\textit{Unpaid shoppers lose more than paid cashiers.}} Self-checkout transfers scanning to shoppers who earn nothing for accurate entry. In a computer-vision audit of roughly 5,000 transactions, scan shrink reached 3.50\% of sales at self-checkout compared with 0.21\% at staffed lanes (a 16.7-fold ratio), and transactions missing at least one item rose to 6.7\% compared with 0.32\%~\cite{grabango2023sco}. An academic audit reported a similar gap of 3.5\% to 4.0\% compared with 0.2\% to 0.4\%~\cite{beck2018sco}, and in 2024 Dollar General removed self-checkout from 12,000 stores~\cite{retaildive2024dollargeneral}. Wage forfeiture cannot discipline an unpaid shopper, although the audit does not separate deliberate omissions from innocent errors or lane selection. Because total store shrink (1.60\% of US retail sales in 2022~\cite{nrf2023nrss}) and food waste (0.40\% of sales in Ocado's robotic warehouses compared with 2\% to 3\% in supermarkets~\cite{ocado2021annual}) use different denominators, Figure~\ref{fig:cases}b plots them on a separate axis. At the \$15.81 median cashier wage~\cite{bls2025oews} and a 3.29 percentage point shrink gap, holding sales and other expenses fixed implies a break-even volume of \$480.55 per hour, or 9.8 average supermarket baskets of \$49.06~\cite{fmi2025facts}. At ten baskets per hour, the unpaid protocol costs \$21.12 including attendant time (Section~\ref{sec:data}), comparing the two protocols directly at a common throughput.

\paragraph*{\textit{Cashierless stores needed cashiers.}} Amazon's Just Walk Out stores allowed shoppers to exit without passing through a register. According to reporting by \textit{The Information} citing internal mid-2022 records, about 1,000 workers in India reviewed roughly 700 of each 1,000 transactions, compared with an internal target below 50~\cite{wayt2024justwalkout}. Amazon disputed the 70\% figure, stating that workers primarily labeled video to train models and validated only a minority of visits. In April 2024, Amazon removed Just Walk Out from its large Fresh supermarkets in favor of Dash Carts that scan and weigh each item placed inside (Figure~\ref{fig:cases}c). Because a machine's true price includes its own exception checks, a cashierless store requiring manual review for most sales effectively relocates its cashiers offshore, and the replacement rule in Section~\ref{sec:model} charges those reviewers to the automated protocol.

\paragraph*{\textit{Insiders sell the exceptions.}} Most platforms retain a small staff empowered to override automated rules, creating a market for bribes. Sellers paid Amazon insiders more than \$100,000 to reinstate suspended accounts and sabotage rivals, resulting in federal charges in 2020 and a sentencing in 2023~\cite{doj2020rosenberg,doj2023rosenberg}. At Meta, more than two dozen employees and contract security guards were fired or disciplined for accepting cash and Bitcoin to hijack accounts through a manual recovery queue whose ticket volume climbed from about 22,000 in 2017 to more than 50,000 in 2020~\cite{grind2022metaoops}. The deterrence limit in Section~\ref{sec:model} covers both failures: when an illicit payoff exceeds feasible wages by orders of magnitude, raising pay cannot restore honesty. Platforms therefore move exceptions from staff to software through hardware passkeys and automated enforcement, leaving no human discretion to purchase, while Section~\ref{sec:playbook} shows why affordable bonds cannot close that gap either.

\paragraph*{\textit{The cost of watching.}} Amazon's fulfillment centers have experienced annual hourly turnover near 150\%, with roughly two in three new hires departing within 90 days under continuous time-off-task tracking~\cite{kantor2021amazon}. A leaked internal memo warned that the company could exhaust its local hiring pool~\cite{delrey2022memo}, and total attrition reached roughly \$8 billion per year~\cite{ellis2022attrition}. Because supervision costs accrue even without deliberate cheating, our accounting excludes pure turnover from undetected malice losses while recording time-off-task monitoring, cycle counts, and onboarding verification inside checking costs (Section~\ref{sec:data}). Amazon's Shreveport warehouse operates about 1,000 robots with 25\% fewer staff and roughly \$0.30 lower cost per item, targeting 75\% automation of warehouse tasks~\cite{weise2025shreveport} (Figure~\ref{fig:cases}c). Humanoid platforms have also entered commercial operations, including Agility's Digit at GXO~\cite{agility2024gxo} and Figure 02 at BMW's Spartanburg plant, where it loaded over 90,000 parts for more than 30,000 vehicles~\cite{figure2025bmw}.

Across all six rows of Table~\ref{tab:stories}, this second bill remained stubbornly positive even when wages declined. Section~\ref{sec:data} quantifies how large that wedge becomes across sectors and how quickly the machines that eliminate it decrease in price.

%% file: 3_data.tex
\section{How Big Is the Malice Tax, and How Fast Do Robot Costs Fall?}
\label{sec:data}

\begin{figure}[t!]
\centering
\includegraphics[width=\linewidth]{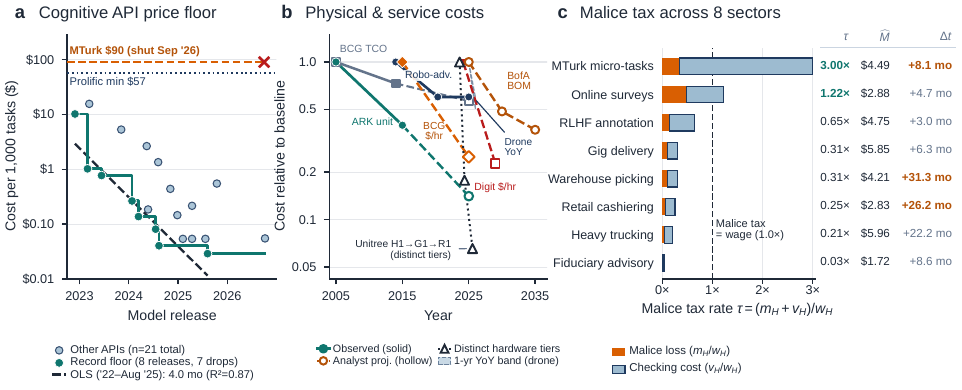}
\caption{\textbf{API prices decline over time, while verification costs vary across sectors.} (a)~Prices per 1,000 classifications for 21 models (light), record floor (dark, flat to October 2026), and log-linear fit (November 2022 to August 2025), compared with derived Mechanical Turk (\$90) and Prolific (\$57) benchmarks, log scale. (b)~Relative robot, drone, and robo-advice costs, 2005--2035 (solid observed, hollow projected, shaded Meituan one-year observed YoY band, dotted Unitree tiers). (c)~Malice tax rate $\tau$ across eight paid sectors (Table~\ref{tab:sectors}), with single-protocol scenario proxy $\widehat M$ and implied parity lead $\Delta t$ (Section~\ref{sec:model}).}
\label{fig:costs}
\end{figure}

A firm deciding whether to replace human workers requires two quantities for each job: the size of the malice tax relative to payroll and the speed at which a substitute machine declines in price. Section~\ref{sec:model} derives how a smooth exponential cost-decline rate $g$, a stepwise drop rate $g_J$ across discrete releases, and the malice tax rate $\tau$ determine the calendar lead $\Delta t = \ln(1+\tau)/g$ of malice parity over wage parity. This section previews those empirical magnitudes across nine work categories (Table~\ref{tab:sectors}) and 68 price records (Table~\ref{tab:rates} and Figure~\ref{fig:costs}), while Appendix~\ref{app:data} documents each input, source, and sensitivity interval.

\paragraph{Measuring the malice tax.} For each row of Table~\ref{tab:sectors}, we record the hourly wage $w_H$, the malice loss $m_H$ (expected damage per hour from cheating that bypasses checks), and the checking cost $v_H$ (hourly spending on screening, audits, paid copies, identity checks, insurance, and supervision). Their sum $T_H = m_H + v_H$ defines the malice tax, and $\tau = T_H/w_H$ defines the malice tax rate for paid work. Each row separates checking cost into a component that scales with payroll, such as paid redundant copies, and a component that persists without wages, such as one second of screening per submission or an insurance premium. Because observing one contract only benchmarks the deployed protocol rather than proving a uniform lower bound across all feasible designs, we report these figures as single-protocol scenario proxies $\widehat M$ for the theoretical infimum $M_{\min}$. Wages draw from occupational statistics and platform records~\cite{bls2025oews,hara2018datadriven,prolific2025pricing}, whereas malice and checking bills draw from fraud surveys~\cite{acfe2024nations}, hiring and turnover statistics~\cite{bls2025jolts,shrm2022cph}, crowd audits~\cite{douglas2023data,oconnell2025caution}, trucking cost and cargo theft reports~\cite{atri2026trucking,cargonet2026theft}, platform filings~\cite{uber2026form10k}, insurance quotes~\cite{insureon2025eo}, advisor compliance benchmarks~\cite{kitces2024advisor}, and grocery data~\cite{fmi2025facts}.

\begin{table}[t!]
\caption{\textbf{Anonymous micro-tasks carry the largest calibrated wedge among paid rows.} US dollars per hour of work: wage $w_H$, malice loss $m_H$, checking cost $v_H$, malice tax $T_H=m_H+v_H$, and scenario proxy $\widehat M$, together with malice tax rate $\tau=T_H/w_H$, yearly decline of the matched robot or software price, and implied parity lead $\Delta t=\ln(1+\tau)/g$ derived in Section~\ref{sec:model}. Labels W1 to W5 refer to the deployment waves discussed in Section~\ref{subsec:playbook}.}
\label{tab:sectors}
\centering
\footnotesize
\renewcommand{\arraystretch}{1.12}
\setlength{\tabcolsep}{5pt}
\begin{tabular}{@{}rlrrrrrrrr@{}}
\toprule
\# & Sector (wave) & $w_H$ & $m_H$ & $v_H$ & $T_H$ & $\tau$ & $\widehat M$ & \makecell{Decline\\per year} & \makecell{Lead $\Delta t$\\(months)} \\
\midrule
1 & Anonymous micro-tasks (W1) & 2.00 & 0.67 & 5.33 & 6.00 & 3.00 & 4.49 & 87.2\% & 8.1 \\
2 & Online survey panels (W1) & 8.00 & 3.92 & 5.87 & 9.79 & 1.22 & 2.88 & 87.2\% & 4.7 \\
3 & AI data annotation (W1) & 25.00 & 3.75 & 12.50 & 16.25 & 0.65 & 4.75 & 86.6\% & 3.0 \\
4 & Food and parcel delivery (W2) & 18.85 & 1.80 & 4.05 & 5.85 & 0.31 & 5.85 & 40.0\% & 6.3 \\
5 & Warehouse picking (W3) & 17.95 & 1.80 & 3.76 & 5.56 & 0.31 & 4.21 & 9.8\% & 31.3 \\
6 & Retail cashiering, staffed (W3) & 15.81 & 1.10 & 2.92 & 4.02 & 0.25 & 2.83 & 9.8\% & 26.2 \\
7 & Heavy trucking (W4) & 28.19 & 1.12 & 4.84 & 5.96 & 0.21 & 5.96 & 9.8\% & 22.2 \\
8 & Fiduciary advisory (W5) & 50.51 & 0.25 & 1.47 & 1.72 & 0.03 & 1.72 & 4.5\% & 8.6 \\
\addlinespace
9 & Self-checkout shopper, unpaid (W3) & 0.00 & 17.17 & 3.95 & 21.12 & \textendash & 21.12 & \textendash & \textendash \\
\bottomrule
\end{tabular}

\vspace{4pt}
\begin{minipage}{\linewidth}
\footnotesize
Notes. Rows 1 and 2 price screening at fixed yields, excluding residual damage. Rows 3--8 hold market-wage losses and fixed checks constant at zero pay. Row 9 prices ten baskets per hour plus a quarter of an attendant's time. Neither the tax ratio nor the wage-parity lead is defined at zero pay. Leads use unrounded ratios. Sensitivity ranges appear in Appendix~\ref{app:data}.
\end{minipage}
\end{table}

\paragraph{Malice stays sticky.} The malice tax rate spans from 3.00 for anonymous micro-tasks down to 0.03 for fiduciary advisory (Table~\ref{tab:sectors} and Figure~\ref{fig:costs}c). Between those endpoints, online survey panels reach 1.22, AI data annotation reaches 0.65, delivery and warehouse picking sit at 0.31 each, retail cashiering stands at 0.25, and heavy trucking equals 0.21. More anonymous work consistently exhibits a larger second bill. Crowd-work rows incur most of their tax as checking cost because each submission requires screening and replication, whereas the fiduciary row incurs almost all of its modest tax as insurance, compliance, and supervision. None of these human verification bills declines automatically when a substitute machine becomes cheaper.

\paragraph{Separating subjective malice from general agency overhead.} Rows~1--3 and Row~9 of Table~\ref{tab:sectors} measure cheating, spam, skip-scan shrink, and anti-bot or attendant screening directly without turnover or accident insurance, while Row~4 combines direct non-delivery and fraud losses (\$1.80/hr) with a single bundled line covering anti-fraud, daily biometric identity checks, support, and commercial auto insurance (\$4.05/hr). By contrast, Rows~5--8 rely on industry benchmarks whose checking bills bundle malice deterrence with general agency and safety overhead: JOLTS onboarding and vetting in warehousing (\$1.06/hr) and staffed cashiering (\$0.54/hr), commercial motor insurance in heavy trucking (\$4.84/hr), and errors-and-omissions coverage in fiduciary advisory (\$1.47/hr). Following the three-way boundary in Table~\ref{tab:taxonomy}, Appendix~\ref{app:data} strips out those bundled turnover and general-insurance components. Under this narrower accounting, warehouse picking decreases from \$4.21/hr to \$3.15/hr ($\tau_{\rm nar}=0.251$, $\Delta t_{\rm nar}=25.9\text{ mo}$), staffed cashiering from \$2.83/hr to \$2.29/hr ($\tau_{\rm nar}=0.220$, $\Delta t_{\rm nar}=23.0\text{ mo}$), heavy trucking from \$5.96/hr to \$1.12/hr in pure theft and fraud alone ($\tau_{\rm nar}=0.040$, $\Delta t_{\rm nar}=4.5\text{ mo}$), and fiduciary advisory from \$1.72/hr to \$0.25/hr ($\tau_{\rm nar}=0.005$, $\Delta t_{\rm nar}=1.3\text{ mo}$). Each narrow floor remains strictly positive, and the cross-sector tax-rate ordering remains intact while breaking the rounded tie between Rows~4 and~5 at $0.31$.

\paragraph{Costs fall in steps.} The lowest price for a fixed token bundle (a 500-token prompt with a 10-token label) decreased from \$10.20 to \$0.029 per 1,000 classifications between November 2022 and August 2025~\cite{epochai2025inference,openai2025pricing,anthropic2026pricing,google2025gemini,deepseek2024v3}. A log-linear fit to the eight record-setting releases through August 2025 yields a halving time of 4.0 months (95\% interval 2.7 to 6.0), or 87.2\% per year, whereas fitting all 21 models through October 2026 yields 6.0 months (Table~\ref{tab:rates} and Figure~\ref{fig:costs}a). Because frontier API floors remain flat during quiet months between launches and step downward only when a cheaper model arrives, we estimate discontinuous drift without truncating at the final price cut using the Poisson stepwise drop rate $g_J = \lambda(1 - \mathbb{E}[1/J])$ (where new releases arrive at Poisson rate $\lambda$ and each divides unit cost by a random factor $J > 1$) and the end-of-watch censoring convention of \citet{liu2026bigsleep}, formally derived in Section~\ref{sec:model} and reported across watch windows in Appendix~\ref{app:data}. Across seven record drops averaging one every 6.6 months, each launch retained 50.3\% of the prior floor, yielding an empirical stepwise rate of $g_J = 0.075$ per month (0.023 to 0.141). Physical automation moves far more slowly. Unit prices and hourly costs for spot-welding robots halve every 5 to 7 years~\cite{ark2018bigideas,bcg2015robotics}, average industrial robot selling prices took 27 years to halve after 1990~\cite{mckinsey2017automation}, humanoid bills of materials are projected to decline 13\% to 40\% per year~\cite{bofa2025humanoid,goldmansachs2024humanoid}, and robo-advisory fees decrease 4.5\% annually~\cite{morningstar2025robo,vanguard2025digital}. Across our dataset, the cognitive API floor declines 17.0 times faster than the median physical robotics series, and 19.8 times faster when digital robo-advisory fees are pooled with hardware. Meituan's drone operating costs, reported falling 40\% to 50\% year-over-year and displayed as a one-year year-over-year band in Figure~\ref{fig:costs}b~\cite{meituan2026drone}, sit between those two speeds. Figure~\ref{fig:costs}b plots Unitree's humanoid tiers~\cite{unitree2025pricing} and Agility's hourly target for Digit~\cite{agility2024digit} as distinct hardware classes rather than one unified trajectory.

\begin{table}[t!]
\caption{\textbf{AI prices halve in months, while robot prices halve in years.} Decline rates fitted to our price dataset, where $g$ denotes the smooth monthly rate and $g_J$ denotes the stepwise monthly rate~\citep{liu2026bigsleep}. Parentheses report 95\% pairs-bootstrap intervals (10,000 resamples) for $n \ge 5$, and halving-time intervals inherit the bounds of $g$. All $n=2$ rows are endpoint log ratios; 2015--2025 spot-welder and ARK rows pair an observed baseline with a projection. Stepwise columns watch the API floor and GPT-3.5-turbo through October~2026 and the pre-GPT-5 GPT-4 lineage through April~2025 (Appendix~\ref{app:data}). Full trajectories appear in Appendix~\ref{app:data}.}
\label{tab:rates}
\centering
\footnotesize
\renewcommand{\arraystretch}{1.12}
\setlength{\tabcolsep}{3.2pt}
\resizebox{\linewidth}{!}{%
\begin{tabular}{@{}lrcccccc@{}}
\toprule
Measure & $n$ & \makecell{$g$\\(per month)} & \makecell{Decline\\per year} & \makecell{Months\\to halve} & \makecell{Months\\between drops} & \makecell{Price\\kept} & \makecell{$g_J$\\(per month)} \\
\midrule
API floor (2022--25) & 8 & 0.171 & 87.2\% & 4.0 (2.7--6.0) & 6.6 & 50.3\% & \makecell{0.075\\(0.023--0.141)} \\
All 21 API models (2022--26) & 21 & 0.115 & 74.8\% & 6.0 (4.0--10.7) & \textendash & \textendash & \textendash \\
GPT-4 class (2023--25) & 5 & 0.167 & 86.6\% & 4.1 (3.1--5.5) & 6.3 & 37.7\% & \makecell{0.099\\(0.020--0.213)} \\
GPT-3.5-turbo cuts (2023--24) & 3 & 0.127 & 78.3\% & 5.4 & 21.6 & 55.0\% & 0.021 \\
Claude Haiku 3 to 5.5 (2024--26) & 2 & 0.030 & 30.0\% & 23.3 & \textendash & \textendash & \textendash \\
Meituan drone operations & 2 & 0.043--0.058 & 40\%--50\% & 12.0--16.3 & \textendash & \textendash & \textendash \\
Spot welder per hour (2015--25) & 2 & 0.012 & 12.9\% & 60.0 & \textendash & \textendash & \textendash \\
ARK robot unit (2015--25) & 2 & 0.009 & 9.8\% & 80.3 & \textendash & \textendash & \textendash \\
Robo-advisor fee (2014--25) & 2 & 0.004 & 4.5\% & 179 & \textendash & \textendash & \textendash \\
\bottomrule
\end{tabular}}
\end{table}

\paragraph{Lead versus date.} Combining the malice tax ratios in Table~\ref{tab:sectors} with the decline rates in Table~\ref{tab:rates} shows how pace reverses the apparent ranking of leads. A tax ratio of $3.00$ produces an 8.1-month parity lead for anonymous micro-tasks, whereas a smaller ratio of $0.31$ yields a 31.3-month lead for warehouse picking because equipment prices decrease more slowly. Translating those relative leads into actual crossing dates further requires comparable starting machine costs and equivalent output quality across tasks.

\paragraph{The unpaid shopper.} Row~9 of Table~\ref{tab:sectors} provides the only literal zero wage in our dataset. At ten supermarket baskets per hour (\$490.60 in lane sales), self-checkout shrink of 3.50\% costs \$17.17 per hour, and a quarter of an attendant's time adds \$3.95~\cite{grabango2023sco,fmi2025facts,bls2025oews}. That unpaid protocol totals \$21.12 per hour, compared with \$19.76 for a staffed cashier at the same ten-basket volume (\$15.81 wage, \$1.03 scan shrink at 0.21\%, and \$2.92 checking, versus \$19.83 in Table~\ref{tab:sectors}, row~6 using store-wide employee theft). Consequently, a machine costing \$20 per hour costs less than unpaid scanning while remaining more expensive than staffed checkout at equal throughput. Because the wage ratio is undefined at zero pay, we compare cost levels directly.

\paragraph{What would reverse the ranking?} To see how sensitive the micro-task proxy is to screening assumptions, let $y_u$ denote the usable share of raw submissions and $t_s$ denote the seconds spent screening each submission. At 200 usable labels per hour and an \$8 hourly reviewer rate, screening costs $\widehat M = 200(8)t_s/(3600 y_u)$ dollars per equivalent hour, exceeding the \$2 wage benchmark precisely when $y_u < 2t_s/9$. At $t_s = 1$ second per submission, the reversal cutoff stands at $22.22\%$ usable yield, and at the observed $9.89\%$ yield, reducing review time below $0.44505$ seconds reverses the comparison. Because this calculation holds output quality and yield fixed as review time varies, a definitive empirical test would randomize review intensity and pay jointly on the same items while recording both yield and error relative to independent labels, since a faster screen admitting more incorrect answers need not lower cost per certified unit.

%% file: 4_model.tex
\section{When Does a Robot Beat an Unpaid Human?}\label{sec:model}

Building on the empirical patterns in Sections~\ref{sec:stories} and~\ref{sec:data}, we formalize human-versus-machine replacement in a single unit-cost comparison. Specifically, we first derive when falling machine prices displace paid workers at a fixed wage (Theorem~\ref{thm:parity}), then characterize when machines beat even unpaid humans across all admissible verification contracts (Theorem~\ref{thm:cliff}), and finally evaluate both thresholds on a 2022--2026 text-labeling pipeline and across eight paid sectors.

\paragraph*{Three numbers.}
Hiring a person entails three bills per certified unit of output. The first is the \emph{wage} $w$, paid per unit of work. The second is the \emph{malice loss} $m(w)$, the expected damage per certified unit from opportunistic cheating that passes undetected, where each uncaught bad unit inflicts loss $D$. As summarized in Table~\ref{tab:taxonomy}, subjective human malice carries an active private gain $b > 0$ (such as checkout theft, phantom orders, bribed overrides, identity rental, or covert model pasting) that can persist at $w = 0$, unlike passive effort disutility in classical agency models~\cite{jensen1976theory,holmstrom1979moral,shapiro1984equilibrium} where unpaid workers simply decline to participate. The third bill is the \emph{checking cost} $v(w)$, the verification expenditure per certified unit on audits, screening time, gold items, redundant task copies, identity checks, insurance, and supervision, anchored by a per-check or per-submission overhead $a$. Together, $m(w) + v(w)$ defines the \emph{malice tax}, and for $w > 0$, $\tau = (m(w) + v(w))/w$ denotes the \emph{malice tax rate}. On the machine side, engineering, specification, and reward-hacking fixes~\cite{metr2025reward,weston2024crowdstrike} enter the robot's certified unit cost $c_R(t)$, which declines over time at rate $g$ (with halving time $h = \ln 2 / g$) when human oversight per machine-certified unit diminishes with scale. However, if an automated deployment retains human exception review on a fixed fraction $q_R \in [0, 1]$ of outputs at unit review cost $u_R > 0$ (as in the cashierless grocery review of Section~\ref{sec:stories}), $c_R(t)$ hits a recurring machine review floor $M_R = q_R u_R$. Moreover, relying on a single automated vendor converts independent worker failures into correlated loss variance across tasks, which we analyze in Section~\ref{subsec:contagion}. Because hiring a person incurs all three bills simultaneously and reducing pay can increase cheating as in efficiency-wage models~\cite{shapiro1984equilibrium} (Lemma~\ref{lem:malice}), wage cuts alone need not preserve human cost competitiveness.

\paragraph*{One comparison.}
On any task where machines and humans deliver substitutable certified units, a cost-minimizing firm replaces human labor as soon as the machine costs less than the person's effective cost per certified unit across admissible verification designs.

\begin{rulebox}[The replacement and extinction rules]
Replace a human paid wage $w$ with a robot as soon as the robot beats the wage plus the malice tax:
\begin{equation}\label{eq:replacement}
  \underbrace{c_R(t)}_{\text{robot cost}}
  \;<\;
  \underbrace{w}_{\text{wage}}
  \;+\;
  \underbrace{m(w)}_{\text{malice loss}}
  \;+\;
  \underbrace{v(w)}_{\text{checking cost}}
\end{equation}
Under the uniform lower bound proved in Theorem~\ref{thm:cliff}(a), the right side of~\eqref{eq:replacement} has a positive floor $M_{\min}$. This yields the extinction rule
\begin{equation}\label{eq:cliff}
  \underbrace{c_R(t)}_{\text{robot cost}}
  \;<\;
  \underbrace{M_{\min} = \inf_{w \ge 0}\bigl[w + m(w) + v(w)\bigr]}_{\text{the Malice Floor}}.
\end{equation}
Once~\eqref{eq:cliff} holds, no wage $w \ge 0$, including $w = 0$, keeps a person employed.
\end{rulebox}

\noindent An automated system does not have to cost less than a worker's wage alone; rather, it has to cost less than the wage plus the expense of containing cheating. Whereas conventional automation forecasts track \emph{wage parity} by comparing $c_R(t)$ with $w$, rule~\eqref{eq:replacement} is crossed earlier by $\log_2(1 + \tau)$ price halvings (Theorem~\ref{thm:parity}). Once $c_R(t)$ drops below the Malice Floor $M_{\min}$ in~\eqref{eq:cliff}, the job reaches the \emph{Zero-Wage Cliff} (Theorem~\ref{thm:cliff}), where even an unpaid worker costs more per certified unit than the machine.

\paragraph*{The model.}
All costs are measured per \emph{certified unit}, defined as one unit of work delivered to the firm's quality standard, with time $t \in \mathbb{R}$ measured in years. For any cost threshold $X \in (0, \infty]$, we define the \emph{signed crossing date}:
\[
  t(X) \;=\; \frac{1}{g}\ln\frac{c_0}{X} \;\in\; [-\infty, \infty), \qquad t(\infty) = -\infty,
\]
so that $c_R(t) < X$ holds if and only if $t > t(X)$ for each starting cost $c_0 > 0$ (see Appendix~\ref{app:extensions}). A negative value indicates that the threshold has already been crossed, keeping timing identities exact for sectors such as Mechanical Turk where $c_0 < w < M_{\min}$; realized calendar dates from $t = 0$ onward are $t^+(X) = \max\{0, t(X)\}$.

\begin{assumption}[Robots get cheaper]\label{ass:robots}
Under smooth progress, robot cost per certified unit follows $c_R(t) = c_0 e^{-gt}$ with $c_0, g > 0$ and price halving time $h = \ln 2 / g$. Under stepwise releases~\citep{liu2026bigsleep} (Assumption~1J in Appendix~\ref{app:extensions}), new models or hardware generations arrive as a Poisson process at rate $\lambda > 0$, each dividing robot cost by an independent factor $J > 1$ drawn from a fixed distribution.
\end{assumption}

\begin{assumption}[Malice responds to the wage]\label{ass:malice}
Each worker draws a private cheating gain $b \in [0, \infty]$ with survival function $S(x) = \Pr(b > x)$. Under verification design $d$, cheating costs the worker $\beta_d \ge 0$ dollars per dollar of wage in expected forfeited pay and continuation rent, with $\beta_d \le \bar{\beta} < \infty$ (design-specific formulas for $\beta_d$ appear in Appendix~\ref{app:extensions}).
\end{assumption}

\begin{lemma}[Who cheats]\label{lem:malice}
Under Assumption~\ref{ass:malice}, a worker cheats under design $d$ if and only if $b > \beta_d w$. The resulting malice share is $p_d(w) = S(\beta_d w)$, which is non-increasing in $w$, equals $p_0 = \Pr(b > 0)$ at $w = 0$, and converges as $w \to \infty$ (when $\beta_d > 0$) to $p_\infty = \Pr(b = \infty)$, the share that no finite wage deters.
\end{lemma}

If honest workers with positive effort costs exit at low pay, the malice share among remaining participants increases further; consequently, the floor derived under full participation serves as a conservative lower bound (see Appendix~\ref{app:extensions}).

\begin{assumption}[Checking and damage]\label{ass:checking}
Verification design $d$ pays $n_d(p) \ge 1$ worker wages, runs $r_d(p) \ge 0$ checks at overhead cost $a \ge 0$ each, and allows a share $e_d(p) \ge 0$ of bad units through at unit damage $D \ge 0$, all non-decreasing in $p$. A design feasible at $p$ remains feasible at all lower shares. Its cost is $C_d(w) = n_d w + r_d a + e_d D$ evaluated at $p = p_d(w)$, and $+\infty$ when $d$ cannot certify at share $p$ (even if $w = 0$ or $a = 0$). Effective human cost is $C_H(w) = \inf_d C_d(w)$, with total wedge $m + v = C_H(w) - w$ when $C_H(w)$ is finite; an attaining design decomposes this wedge into $m = e_d D$ and $v = (n_d - 1)w + r_d a$. Under the \emph{floor condition}~(F), handling positive malice requires strictly positive non-wage resources: $\varphi(p) = \inf\{r_d(p)a + e_d(p)D : d \text{ feasible at } p\} > 0$ for each $p > 0$.
\end{assumption}

\paragraph*{Malice parity.}
Holding the offered wage fixed yields the exact timing lead of rule~\eqref{eq:replacement} ahead of nominal wage parity.

\begin{theorem}[Malice Parity Theorem]\label{thm:parity}
Under Assumptions~\ref{ass:robots}, \ref{ass:malice}, and~\ref{ass:checking}, fix a wage $w > 0$ with $C_H = C_H(w) < \infty$ and malice tax rate $\tau = (m + v)/w$.
\begin{enumerate}
  \item[(a)] \emph{Smooth progress.} Robots beat humans strictly after the signed malice parity date $t_M = \frac{1}{g}\ln\frac{c_0}{C_H}$, whereas wage parity predicts $t_W = \frac{1}{g}\ln\frac{c_0}{w}$. For each starting cost $c_0 > 0$,
  \begin{equation}\label{eq:lead}
    \Delta t \;=\; t_W - t_M \;=\; \frac{1}{g}\ln(1 + \tau) \;=\; h\,\log_2(1 + \tau).
  \end{equation}
  The lead depends on the job only through $\tau$, increases strictly with $\tau$, and for $\tau > 0$ is strictly longer when robots decline in cost more slowly.
  \item[(b)] \emph{Stepwise releases.} Under Poisson releases at rate $\lambda$ with independent cost-division factors $J > 1$~\citep{liu2026bigsleep}, expected robot cost declines at rate $g_J = \lambda(1 - \mathbb{E}[1/J]) \in (0, \lambda)$, yielding an expected-cost lead $\Delta t_J = \frac{\ln(1+\tau)}{g_J}$. For non-lattice $\ln J$ with $\tau > 0$ and $\mathbb{E}[\ln J] < \infty$, the pointwise inequality $1 - 1/J < \ln J$ for $J > 1$ implies $g_J < \lambda\mathbb{E}[\ln J]$ strictly, meaning that $\Delta t_J$ strictly exceeds the limiting expected difference in first-passage times as $c_0/C_H \to \infty$ at fixed $\tau$, namely $\frac{\ln(1+\tau)}{\lambda\mathbb{E}[\ln J]}$.
\end{enumerate}
\end{theorem}

Whereas wage parity waits for machine cost to reach $w$, malice parity requires it only to reach $w(1 + \tau)$. A malice tax rate of $\tau = 1$ advances automation by one price halving, and $\tau = 3$ (Table~\ref{tab:sectors}, Row~1 in Section~\ref{sec:data}) advances it by two halvings, or 8.1~months at the 4.0-month API halving time. Under non-lattice stepwise log drops with finite mean, because the expected-cost drift $g_J$ sits strictly below $\lambda\mathbb{E}[\ln J]$, the expected-cost lead (18.5~months at $\tau = 3$ and $g_J = 0.075/\text{mo}$) exceeds the asymptotic mean first-passage lead. However, that ordering need not hold at a finite starting cost: for instance, if $\ln J$ is uniform on $[0.6, 0.7]$ with $\ln(c_0/C_H) = 0.59$ and $\ln(c_0/w) = 0.71$, the first release crosses $C_H$ and the second crosses $w$, producing a mean pathwise wait of $1/\lambda$ that exceeds the expected-cost lead $0.12/g_J < 1/\lambda$ (since $g_J \ge \lambda(1 - e^{-0.6})$). When a firm instead chooses an efficiency wage $w^\circ \ge w_0$ to minimize effective human cost $C_H^* = \inf_{w \ge w_0} C_H(w) \ge w_0$, automation still leads naive wage parity $t(w_0)$ by $\frac{1}{g}\ln(C_H^*/w_0) \ge 0$. Appendix~\ref{app:extensions} derives realized calendar leads after prior crossings, path-by-path release counts (Proposition~\ref{prop:a1}), and the monotonicity of the malice multiplier $C_H(w)/w$ as wages decrease (Proposition~\ref{prop:a3}), with full proofs in Appendix~\ref{app:proofs} and numerical verification in Appendix~\ref{app:numerics}.

\paragraph*{The Zero-Wage Cliff.}
When wages can adjust downward, frictionless labor models predict that workers preserve employment by accepting lower pay. Because cheating increases as pay decreases~\cite{becker1974law,dickens1989employee}, wage reductions instead encounter a strictly positive cost floor. In anonymous crowdsourcing, where quality relies on statistical redundancy across voters~\cite{grofman1983thirteen,dawid1979maximum}, rising distrust inflates the required panel size quadratically before certification fails altogether.

\begin{lemma}[Redundancy blowup]\label{lem:condorcet}
Suppose voters are independently drawn conditional on the binary truth, honest voters report it correctly, each voter is adversarial with probability $p$, adversaries can randomize given the truth, and the target error is $\delta \in (0, \frac{1}{4})$. Let $k^*(p, \delta)$ denote the smallest panel size for which some (possibly randomized) aggregation rule achieves maximal error at most $\delta$ under both true labels. Then (1)~$k^*(0, \delta) = 1$ and majority voting over an odd panel gives the upper bound below for each $p \in (0, \frac{1}{2})$; (2)~every randomized rule obeys the Bretagnolle--Huber (BH) lower bound, yielding:
\begin{equation}\label{eq:condorcet}
  \frac{2p(1-p)\,\ln\frac{1}{4\delta}}{(1-2p)^2}
  \;\le\;
  k^*(p, \delta)
  \;\le\;
  \frac{2\ln\frac{1}{\delta}}{(1-2p)^2} + 2;
\end{equation}
(3)~odd-panel majority voting is minimax optimal with $k^*(p, \delta)$ non-decreasing in $p$ on $[0, \frac{1}{2})$ (asymptotics in Appendix~\ref{app:extensions}); and (4)~for all $p \ge \frac{1}{2}$, $k^*(p, \delta) = \infty$, so no panel size or aggregation rule can certify the label.
\end{lemma}

\begin{theorem}[Zero-Wage Cliff Theorem]\label{thm:cliff}
Let Assumptions~\ref{ass:malice} and~\ref{ass:checking} hold with $p_0 > 0$ and condition~(F).
\begin{enumerate}
  \item[(a)] \emph{Unpaid humans lose.} The Malice Floor is strictly positive: $M_{\min} > 0$. When $c_R < M_{\min}$, effective human cost satisfies $C_H(w) > c_R$ for all wages $w \ge 0$, including $w = 0$. Under Assumption~\ref{ass:robots}, no non-negative wage keeps a person employed after the signed cliff date $t_Z = \frac{1}{g}\ln\frac{c_0}{M_{\min}}$.
  \item[(b)] \emph{Crowdsourcing hits the cliff before wage parity.} For an anonymous crowd restricted to the panel design of Lemma~\ref{lem:condorcet} with fixed loss allowance $\delta D$ per certified label, per-submission overhead $a > 0$, target error $\delta \in (0, \frac{1}{4})$, and adversarial share $p = p_C(w)$, certification requires panel size $k^*(p, \delta)$ (Lemma~\ref{lem:condorcet}), with crowd cost $C_C(w) = k^*(p, \delta)(w + a) + \delta D$ and floor $M_C = \inf_{w \ge 0} C_C(w)$, implying $C_C(w) \ge a\,\frac{2p(1-p)\ln(1/(4\delta))}{(1-2p)^2} + \delta D$ for $p < \frac{1}{2}$ even at $w = 0$, and $C_C(w) = \infty$ for $p \ge \frac{1}{2}$. If at the crowd's market wage $w_0$ either $p_C(w_0) < \frac{1}{2}$ and $a\,k^*(p_C(w_0), \delta) + \delta D > w_0$, or $p_C(w_0) \ge \frac{1}{2}$ and $a + \delta D > 0$, then $M_C > w_0$ and the crowd's cliff strictly precedes wage parity on signed dates for all $c_0 > 0$.
  \item[(c)] \emph{Order of extinction.} For job class $j$ with robot path $c_{0,j}e^{-g_j t}$, market wage $w_{0,j}$, floor $M_j \in (0, \infty]$, and cliff multiplier $\mu_{Z,j} = M_j / w_{0,j}$, signed dates obey $t_{Z,j} = t_{W,j} - \frac{1}{g_j}\ln\mu_{Z,j}$.
  \begin{itemize}
    \item[(c1)] \emph{Equal wage-parity dates ($t_{W,C} = t_{W,E}$):} crowd $C$ reaches its cliff earlier than job $E$ if and only if $\frac{\ln\mu_{Z,C}}{g_C} > \frac{\ln\mu_{Z,E}}{g_E}$. At equal $g$, the lead is $\frac{1}{g}\ln(\mu_{Z,C}/\mu_{Z,E})$; when $\mu_{Z,C} > 1$, a larger crowd decline rate $g_C$ strictly shortens this calendar lead.
    \item[(c2)] \emph{Equal initial cost-to-wage ratios ($R = c_{0,j}/w_{0,j} \ge \mu_{Z,E}$):} if $\mu_{Z,C} > \mu_{Z,E}$ and $g_C \ge g_E$, then $t_{Z,C} < t_{Z,E}$; when $R > \mu_{Z,C}$, the gap $t_{Z,E} - t_{Z,C}$ strictly increases in $g_C$.
  \end{itemize}
\end{enumerate}
\end{theorem}

\begin{corollary}[Three dates]\label{cor:dates}
For any wage $w > 0$ and starting cost $c_0 > 0$ under smooth exponential decline to zero with $M_{\min} > 0$, signed dates satisfy $t_M(w) \le t_Z$ (with equality if and only if $C_H(w) = M_{\min}$), and $t_Z < t_W(w)$ if and only if $M_{\min} > w$.
\end{corollary}

A machine can fall below unpaid human cost while still costing more than a paid worker. Specifically, when $M_{\min} < c_R < C_H(0)$, offering a positive wage deters enough cheating to lower total unit cost below $c_R$, whereas a uniform machine advantage across all wages requires $c_R < M_{\min}$ (with a tie at $c_R = M_{\min}$ only if the infimum is attained). Appendix~\ref{app:extensions} establishes the necessary and sufficient criterion for $M_{\min} > 0$ (Proposition~\ref{prop:a4}), the vanishing-floor boundary cases ($a = 0$, $D = 0$, $p_0 = 0$), and the honesty wage $w_{1/2} = \inf\{w \ge 0 : p_C(w) < \frac{1}{2}\}$ below which a crowd with $p_0 \ge \frac{1}{2}$ cannot certify any output.

Even at the frictionless crowd boundary where $p_C(0) = \frac{1}{2}$ and $a = D = 0$, certification can still require a positive wage bill depending on how rapidly small payments pull accuracy away from random guessing. If the low-wage accuracy margin $\varepsilon(w) = 1 - 2p_C(w)$ scales as $c_\varepsilon w^\nu$ with $c_\varepsilon > 0$, then the floor remains strictly positive if and only if $\nu \ge \frac{1}{2}$ (see Proposition~\ref{prop:a4} in Appendix~\ref{app:extensions}).

\paragraph*{Why the Malice Floor cannot be contracted away.}
A standard contract-theoretic objection is that Condition~(F) builds in a positive floor directly, or that rare audits paired with unbounded fines and performance bonds~\cite{becker1974law,lazear1981agency} can compress agency costs arbitrarily close to zero. Four institutional and mathematical mechanisms rule out that escape:
\begin{enumerate}[label=(\arabic*), itemsep=1.5pt, topsep=2pt]
  \item \emph{Zero pay does not extinguish private extraction.} Whereas an unpaid worker facing only effort disutility abstains without inflicting direct damage, active opportunistic gain $b > 0$ survives at $w = 0$ ($p_0 = \Pr(b > 0) > 0$, Lemma~\ref{lem:malice}), as documented in unpaid self-checkout shrink~\cite{grabango2023sco} and zero-wage crowd spam.
  \item \emph{Infinite bonding fails under liquidity caps, judgment-proof entrants, and labor law.} Classical bonding pushes monitoring expenditure toward zero by pairing a vanishing human audit probability $q \to 0$ with an unbounded worker honesty bond $B \to \infty$~\cite{becker1974law,lazear1981agency}. As we prove in Section~\ref{subsec:contagion}, this mechanism breaks down under declining robot costs for three reasons: holding inspection expenditure below $c_R$ forces required collateral to grow inversely with $c_R$ past any finite worker liquidity cap $L$; any positive share $p_\infty > 0$ of judgment-proof or stolen-identity entrants locks in a strictly positive audit-or-damage cost floor when forfeited bonds do not accrue to the firm; and employment statutes prohibit employee security deposits and negative wages (such as Article~9 of China's Labor Contract Law~\cite{prc2007laborlaw}).
  \item \emph{Counter-adaptation and voting bounds defeat free static screening.} Adversarial participants adapt around fixed filters, making recurring per-unit inspection cost $a > 0$ or residual loss $D > 0$ an equilibrium requirement rather than an arbitrary premise in Condition~(F). Even in the frictionless limit $a = D = 0$, the Bretagnolle--Huber lower bound in Lemma~\ref{lem:condorcet} implies that when $p_C(0) = \frac{1}{2}$, the crowd floor satisfies $M_C > 0$ when the low-wage accuracy margin improves no faster than $\varepsilon(w) = 1 - 2p_C(w) \sim c_\varepsilon w^\nu$ with $c_\varepsilon > 0$ and $\nu \ge \frac{1}{2}$ (see Proposition~\ref{prop:a4} in Appendix~\ref{app:extensions}).
  \item \emph{An exogenous declining outside option induces an extinction threshold.} Unlike classical agency models confined to human-versus-human contracting~\cite{jensen1976theory,holmstrom1979moral,shapiro1984equilibrium}, pairing an irreducible floor $M_{\min} > 0$ with an exogenous, declining machine cost $c_R(t)$ eliminates human hiring once $c_R(t) < M_{\min}$. Whether automation reaches that threshold then hinges on whether the machine workflow itself retains recurring human review, which we characterize next.
\end{enumerate}

\paragraph*{When can automation stall?}
Suppose a fixed fraction $q_R \in [0, 1]$ of machine outputs requires human review at cost $u_R > 0$ per reviewed unit (including reviewer supervision), holding certification quality fixed. Replacing the smooth decline path in Assumption~\ref{ass:robots} by a path with recurring review overhead yields:
\[
  c_R(t) = M_R + (c_0 - M_R)e^{-gt}, \qquad M_R = q_R u_R < c_0,
\]
where only the non-review component $c_0 - M_R$ declines over time. For any finite cost threshold $X > 0$, the signed crossing boundary for strict machine savings is given by:
\[
  t_{M_R}(X) =
  \begin{cases}
    g^{-1}\ln\!\bigl((c_0 - M_R)/(X - M_R)\bigr), & X > M_R,\\
    +\infty, & X \le M_R.
  \end{cases}
\]
Specifically, $c_R(t) < X$ requires $(c_0 - M_R)e^{-gt} < X - M_R$; because the left side remains strictly positive at all finite dates, strict savings are unattainable for $X \le M_R$, while taking logarithms for $X > M_R$ gives $t > t_{M_R}(X)$.

Consequently, for $0 < M_{\min} \le C_H(w) < \infty$, the Zero-Wage Cliff is reachable if and only if $q_R < M_{\min} / u_R$. When $M_{\min} \le M_R < C_H(w)$, the automated system eventually costs less than the current contract $C_H(w)$ yet never drops strictly below the best human cost (approaching $M_{\min}$ from above at $M_R = M_{\min}$); when $M_R \ge C_H(w)$, even the current contract remains cheaper at all dates. Moreover, when $M_R < w < C_H(w)$, the signed parity lead becomes:
\[
  t_{M_R}(w) - t_{M_R}(C_H(w))
  = \frac{1}{g}\ln\frac{C_H(w) - M_R}{w - M_R}.
\]
As $M_R$ approaches $w$ from below with $c_0 > C_H(w)$ held fixed, this lead grows without bound because the wage-parity date $t_{M_R}(w)$ recedes to $+\infty$ while the contract-parity date $t_{M_R}(C_H(w))$ stays finite. Therefore, an expanding lead between wage parity and malice parity can coincide with \emph{later} calendar replacement. The baseline numerical comparisons below set $M_R = 0$.

\begin{figure}[t]
  \centering
  \includegraphics[width=\linewidth]{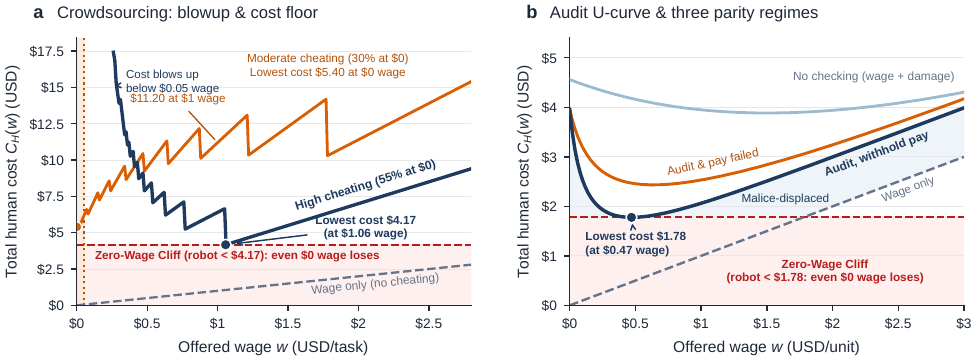}
  \caption{\textbf{Endogenous malice creates a cost floor above zero that beats unpaid humans.} Illustrative model curves from Theorem~\ref{thm:cliff}. (a)~Crowdsourcing cost $C_C(w)$ under Example~A ($p_0 = 0.30$, floor $M_C = 5.40$ at $w = 0$, $C_C(1) = 11.2$) and Example~B ($p_0 = 0.55$, blowup below $w_{1/2} = 0.05$, floor $M_C = 4.17$ at $w^\circ = 1.06$). (b)~Canonical verification menu (Trust, Audit-paid, Audit-unpaid) showing the U-curve floor $M_{\min} = 1.78$ at $w^\circ = 0.47$ and the three parity regions.}
  \label{fig:cliff}
\end{figure}

Figure~\ref{fig:cliff} illustrates Theorem~\ref{thm:cliff} under synthetic parameters (illustrative rather than empirical). Panel~(a) compares two crowdsourcing pools with market wage $w_0 = 1$, overhead $a = 0.2$, target error $\delta = 0.02$, and damage $D = 20$. In Example~A ($p(w) = 0.02 + 0.28 e^{-w/2}$, giving $p_0 = 0.30 < \frac{1}{2}$), paying the market wage yields $p = 0.190$ and panel size $k^* = 9$ at total cost $C_C(1) = 11.2$ ($\tau = 10.2$, or $\log_2 11.2 = 3.5$ halvings ahead of wage parity). Reducing the wage to zero increases malice to $p_0 = 0.30$ and expands the required panel to $k^* = 25$; payroll savings reduce unit cost only to the floor $M_C = 5.40$ at $w = 0$, meaning unpaid crowdworkers still cost $5.4$~times the market wage and reach the cliff $\log_2 5.4 = 2.43$ halvings before wage parity. In Example~B ($p(w) = 0.02 + 0.53 e^{-w/0.5}$, $p_0 = 0.55 > \frac{1}{2}$), wages below the honesty wage $w_{1/2} = 0.05$ ($0.04955$ exact) push $p(w) \ge \frac{1}{2}$ and render certification infeasible, placing the floor $M_C = 4.17$ above the market wage at the efficiency wage $w^\circ = 1.06$ ($p = 0.084$, $k^* = 3$). Panel~(b) plots the canonical single-unit verification menu (Trust $w + pD$, Audit-paid $(w + a)/(1 - p)$, and Audit-unpaid $w + a/(1 - p)$ with $a = 0.95$, $D = 6$, and design-specific deterrence $\beta_d$): Audit-unpaid traces a smooth U-curve with floor $M_{\min} = 1.78$ at $w^\circ = 0.47$, partitioning machine costs into human viability above $C_H(w)$, malice-induced replacement between $w$ and $C_H(w)$, and the Zero-Wage Cliff below $1.78$.

\begin{figure}[t]
  \centering
  \includegraphics[width=\linewidth]{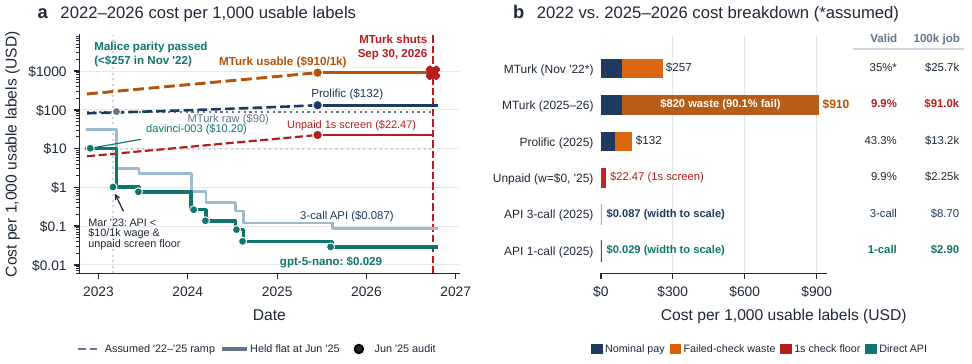}
  \caption{\textbf{Language models undercut both paid and unpaid crowdsourced labeling within months.} Calibrated pipeline (Nov.~2022--Sep.~2026) interpolating assumed baseline yields (35\% Mechanical Turk, 70\% Prolific) to June~2025 audits (9.89\%, 43.34\%) and holding yields constant thereafter. (a)~Log cost per 1,000 usable labels: API prices decline 352-fold from \$10.20 (\texttt{text-davinci-003}) to \$0.029 (\texttt{gpt-5-nano}), crossing the \$10 worker-wage basis and \$22.47 unpaid one-second benchmark in March~2023. (b)~Per-1,000 breakdown and 100,000-label campaign costs (90.1\% failed checks on Mechanical Turk; API at \$2.90 single-call, \$8.70 3-call consensus).}
  \label{fig:worked}
\end{figure}

\paragraph*{A worked example: crowdsourced text labeling from 2022 to 2026.}
Figure~\ref{fig:worked} applies rules~\eqref{eq:replacement} and~\eqref{eq:cliff} to a text-annotation pipeline from November 2022 through September 2026, combining observed API pricing~\cite{openai2025pricing,google2025gemini,anthropic2026pricing,deepseek2024v3} and published crowd quality audits~\cite{gilardi2023chatgpt,oconnell2025caution,prolific2025pricing,mturk2026shutdown} with explicit baseline yield assumptions. Two empirical Mechanical Turk pay benchmarks appear in prior work: Gilardi et al.~\cite{gilardi2023chatgpt} reported ChatGPT annotation below \$0.003 per item (\$3.00 per 1,000, exceeding Mechanical Turk accuracy by 25~percentage points) at roughly 30~times lower cost than Mechanical Turk, implying a requester piece-rate basis of \$90 per 1,000 raw labels (\$60 to \$90 across preprint and published ratios), whereas Hara et al.~\cite{hara2018datadriven} measured a \$2.00/hr realized median worker wage (\$10 per 1,000 labels at 200~tasks/hr, matching Table~\ref{tab:sectors}, Row~1). On data quality, O'Connell et al.~\cite{oconnell2025caution} measured 9.89\% usable yield on Mechanical Turk (90.11\% check failures) compared with 43.34\% on Prolific (derived corporate floor \$57.12 per 1,000 raw labels~\cite{prolific2025pricing}). Panel~(a) interpolates usable yield from assumed November 2022 baselines of 35\% on Mechanical Turk (\$257.14 per 1,000 usable labels on the \$90 requester basis) and 70\% on Prolific (\$81.60 per 1,000) to the June 2025 audit yields (9.89\% and 43.34\%), holding both yields constant from June 2025 through Mechanical Turk's September 30, 2026 closure.

These two pay benchmarks capture complementary margins of the pipeline. At Mechanical Turk's observed 9.89\% usable yield, obtaining 1,000 usable human labels requires $1{,}000 / 0.0989 = 10{,}111.22$ raw submissions costing $\$90.00 / 0.0989 = \$910.01$ (\$90.00 nominal piece pay plus \$820.01 lost to failed checks). Even at $w = 0$, screening those $10{,}111.22$ unpaid submissions for one second each at Prolific's \$8.00/hr ethical floor (\$0.002222 per check~\cite{prolific2025pricing}) costs \$22.47 per 1,000 usable labels, equivalent to Table~\ref{tab:sectors}, Row~1's $\widehat M = \$4.49/\text{hr}$ over five hours at 200~tasks/hr. In November 2022, OpenAI's \texttt{text\allowbreak-\allowbreak davinci\allowbreak-003} priced 1,000 classifications (500 input and 10 output tokens) at \$10.20, already below both the \$257.14 calibrated usable cost and the \$90 nominal requester rate. By March 2023, \texttt{gpt-3.5-turbo} dropped 90\% to \$1.02 per 1,000 (\$3.06 for a three-call vote), undercutting both Mechanical Turk's \$10 per 1,000 worker-wage basis and the \$22.47 unpaid screening benchmark. By August 2025, \texttt{gpt-5-nano} reached \$0.029 per 1,000 (\$0.087 for three calls), leaving the \$22.47 unpaid screening bill at 7.5~times the 2023 ChatGPT price (\$3.00) and 775~times the single-call API price. Panel~(b) scales these unit figures to a 100,000-usable-label campaign: Mechanical Turk rises from \$25.7k in November 2022 to \$91.0k at the June 2025 yield, identity-verified Prolific costs \$13.2k (\$131.80 per 1,000), an unpaid Mechanical Turk crowd screened for one second per submission costs \$2.25k (\$2,247), and direct API labeling costs \$2.90 single-call or \$8.70 under three-call consensus, preceding Amazon's closure of Mechanical Turk on September 30, 2026~\cite{mturk2026shutdown}.

\begin{figure}[t]
  \centering
  \includegraphics[width=\linewidth]{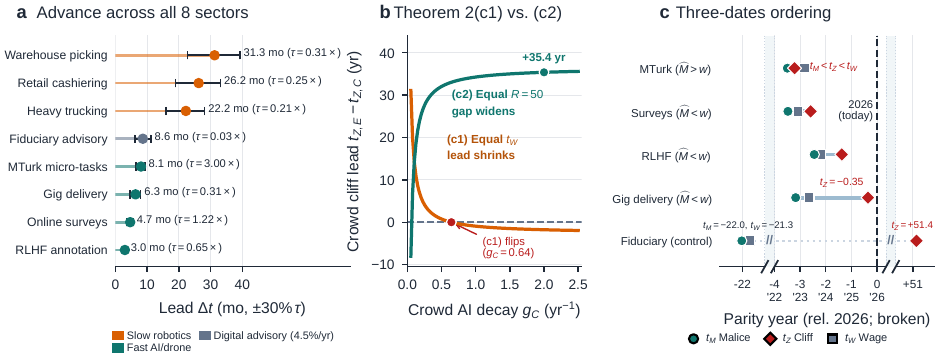}
  \caption{\textbf{Slow robots yield long calendar leads, while only the anonymous crowd proxy exceeds its wage among paid rows.} Cross-sector calibration from Section~\ref{sec:data} and Theorem~\ref{thm:cliff}(c). (a)~Parity advance $\Delta t = \ln(1+\tau)/g$ across all eight paid sectors with $\pm 30\%$ sensitivity intervals on $\tau$. (b)~Illustrative comparison of Theorem~\ref{thm:cliff}(c1) equal-$t_W$ reversal ($g_C = 0.64/\text{yr}$) with (c2) equal-$R = 50$ widening ($+35.4$ years at $g_C = 2.0/\text{yr}$). (c)~Scenario dates using $\widehat M$ for the plotted floor. Signed ordering relative to 2026 for sectors with matched substitutes; only Mechanical Turk satisfies $t_M < t_Z < t_W$.}
  \label{fig:advance}
\end{figure}

\paragraph*{Cross-sector calibration and sensitivity.}
Figure~\ref{fig:advance} applies the timing formulas across all eight paid sectors calibrated in Section~\ref{sec:data}, distinguishing observed empirical anchors (BLS wages~\cite{bls2025oews}, Grabango and NRF retail shrink~\cite{grabango2023sco,nrf2023nrss}, ATRI and CargoNet trucking losses~\cite{atri2026trucking,cargonet2026theft}, and observed API and hardware cost trajectories) from calibrated scenario perturbations ($\pm 30\%$ sensitivity bands on $\tau$ and matched-substitute signed dates).

As shown in Panel~(a), Equation~\eqref{eq:lead} implies that a longer calendar lead need not indicate earlier calendar replacement. Because $\Delta t = \ln(1 + \tau)/g$ divides by the cost-decline rate $g$, slowly declining physical robotics (9.8\%/yr, $g = 0.104/\text{yr}$) convert moderate malice tax rates into multi-year leads: warehouse picking ($\tau = 0.31$) advances by 31.3~months (2.60~years; $\pm 30\%$ $\tau$ interval 22.7 to 39.2~months), staffed retail cashiering ($\tau = 0.25$) by 26.2~months (2.19~years), and heavy trucking ($\tau = 0.21$) by 22.2~months (1.85~years). In contrast, rapidly declining cognitive APIs (87.2\%/yr, $g = 2.056/\text{yr}$) compress leads into months despite much higher tax rates: Mechanical Turk ($\tau = 3.00$) advances by 8.1~months, online surveys ($\tau = 1.22$) by 4.7~months, and RLHF annotation ($\tau = 0.65$) by 3.0~months. Gig delivery ($\tau = 0.31$, 40.0\%/yr) advances by 6.3~months, while fiduciary advisory ($\tau = 0.03$) advances by 8.6~months under 4.5\%/yr robo-advisory fee compression (decreasing to 0.2~months under 86.6\%/yr AI software decline).

Panel~(b) shows how Theorem~\ref{thm:cliff}(c) reconciles long physical-robot leads with early crowd extinction by comparing Example~A ($\mu_{Z,C} = 5.4$) with a high-trust occupation ($\mu_{Z,E} = 1.3$, $g_E = 0.10/\text{yr}$). When both sectors share a common wage-parity date (part~c1), increasing the crowd's AI decline rate $g_C$ compresses its calendar lead and reverses the cliff ordering once $g_C$ exceeds $0.64/\text{yr}$. Conversely, when both start from the same robot-to-wage cost ratio $R = 50 > \mu_{Z,C}$ (part~c2), faster $g_C$ widens the crowd's cliff lead monotonically, reaching $+35.4$~years at $g_C = 2.0/\text{yr}$ ($t_{Z,C} = 1.11$~years versus $t_{Z,E} = 36.5$~years).

Finally, Panel~(c) evaluates Corollary~\ref{cor:dates} across the five paid sectors with capability-matched substitutes by using the scenario proxy $\widehat M$ for the plotted floor. Among these five rows, only anonymous micro-tasks satisfy $\widehat M > w_H$, yielding signed dates relative to 2026 of $t_M = -3.50$, $t(\widehat M) = -3.22$, and $t_W = -2.83$~years, with all three realized waiting times from 2026 equal to zero. However, these retrospective crossing dates represent calibrated benchmarks rather than observed adoption timestamps: the \$2.00/hr worker wage, the requester piece rate, and the usable yield originate from separate samples, and a uniform token-pricing schedule leaves task-specific model accuracy and exception handling unpriced. Therefore, directly testing replacement requires evaluating both human and automated workflows under a common certification standard.

%% file: 5_spiral.tex
\section{When More Votes Stop Helping}\label{sec:spiral}

Section~\ref{sec:data} places anonymous micro-tasks above their nominal wage benchmark under a one-second screening rule. To explain why redundant voting cannot rescue low-trust crowdsourcing, we next analyze when additional votes certify reliable labels and when correlated model copying causes majority voting to fail.

\begin{figure}[t]
  \centering
  \includegraphics[width=\linewidth]{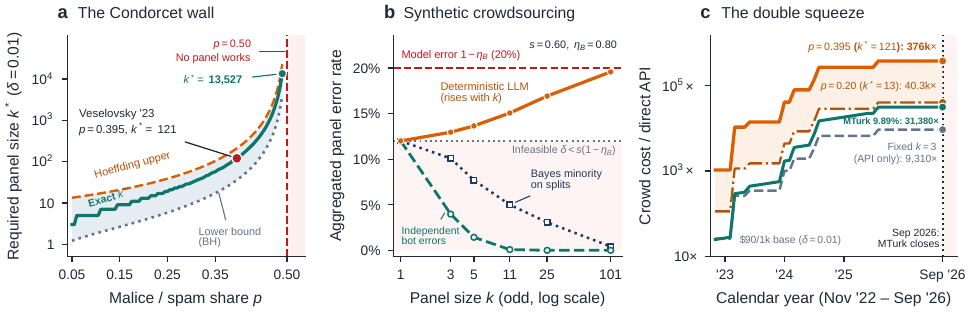}
  \caption{\textbf{A larger panel can amplify errors when workers copy the same model.} (a)~Exact minimal panel size $k^*(p, 0.01)$ from Lemma~\ref{lem:condorcet} with Bretagnolle--Huber (BH) and Hoeffding bounds: $p = 0.395$~\cite{veselovsky2023artificial} requires 121~workers, $p = 0.49$ requires 13,527, and $p \ge 0.50$ fails certification. (b)~Proposition~\ref{prop:synthetic} ($s = 0.60$, $\eta_B = 0.80$): deterministic LLM pasting drives majority-vote error upward with $k$ toward 20\%. (c)~Yield-adjusted crowd-to-API cost ratio and Condorcet bands ($p = 0.20, 0.395$; $\delta = 0.01$) on a \$90/1,000 basis, Nov.~2022--Sep.~2026.}
  \label{fig:spiral}
\end{figure}

\paragraph*{The Condorcet wall.}
Crowdsourcing built its quality guarantees on statistical redundancy, purchasing multiple inexpensive human labels per item and aggregating them via majority vote or latent-accuracy inference~\cite{grofman1983thirteen,dawid1979maximum,sheng2008get,snow2008cheap,karger2014budget}. While effective when errors are rare and independent of pay, redundancy scales poorly once an adversarial share $p$ of anonymous submissions corrupts the signal. Specifically, Lemma~\ref{lem:condorcet} and~\eqref{eq:condorcet} in Section~\ref{sec:model} establish that the minimal panel size $k^*(p, \delta)$ needed to certify a binary label at error at most $\delta$ scales inversely with $(1 - 2p)^2$ and diverges to $\infty$ for all $p \ge \frac{1}{2}$.

As shown in Figure~\ref{fig:spiral}a, the exact minimal odd panel $k^*(p, 0.01)$ tracks the Bretagnolle--Huber (BH) lower bound and Hoeffding upper bound of~\eqref{eq:condorcet} closely (exact Chernoff and Berry--Esseen asymptotics are proved in Appendices~\ref{app:extensions} and~\ref{app:proofs}). At $\delta = 0.01$, certifying one binary item requires 13~workers at $p = 0.20$, 31~workers at $p = 0.30$, and 121~workers per item at $p = 0.395$, the midpoint of the 33\% to 46\% covert LLM text-production share measured on Mechanical Turk by Veselovsky et al.~\cite{veselovsky2023artificial}. Increasing non-compliance further to $p = 0.45$ requires 539~workers per item, $p = 0.49$ requires 13,527, and at $p = 0.50$ certification hits a vertical asymptote where adversaries can equalize vote distributions across both true labels. Even under random spammers guessing with accuracy $\frac{1}{2}$ (wrong-vote rate $p_e = p/2$; see Appendix~\ref{app:extensions}), the 90.11\% Mechanical Turk check-failure rate documented by O'Connell et al.~\cite{oconnell2025caution} induces $p_e = 0.9011 / 2 = 0.45055$, requiring $k^* = 275$ workers per item at $\delta = 0.05$.

\paragraph*{When cutting pay increases required panel size.}
Because~\eqref{eq:condorcet} divides by $(1 - 2p)^2$, lowering wages toward zero expands the required panel and leaves a strictly positive verification bill through per-submission overhead $a > 0$, as illustrated by Example~A in Figure~\ref{fig:cliff}a. However, that baseline assumes conditionally independent votes, whereas real crowd failures combine inattentive clicking, failed validity screens~\cite{peer2022data,mturk2026shutdown}, and correlated responses copied from external models, motivating Proposition~\ref{prop:synthetic} and Figure~\ref{fig:spiral}b.

\paragraph*{The Synthetic Crowdsourcing Paradox.}
Covert LLM usage violates the conditional independence assumption required by classical voting theorems. Rather than guessing independently, non-compliant crowdworkers paste prompts into the same language models that requesters seek to benchmark or train~\cite{veselovsky2023artificial,veselovsky2025prevalence,zhang2024generative}.

\begin{proposition}[Synthetic Crowdsourcing Paradox]\label{prop:synthetic}
Suppose an external AI model produces binary label $A$ with accuracy $\eta_B \in (\frac{1}{2}, 1)$ at direct API price $c_{\mathrm{AI}}$, and workers either exert honest effort $e_i > 0$ (noise-free, $\epsilon_H = 0$) or query a bot at private cost $c_{\mathrm{bot}}(t) \ge c_{\mathrm{AI}}$, which is detected at rate $q_B \in [0, 1]$ and forfeits $(1 + \rho)w$ for continuation-rent multiplier $\rho \ge 0$.
\begin{enumerate}
  \item[(a)] \emph{Double squeeze.} Synthetic share $s(w) = \Pr(e_i - c_{\mathrm{bot}}(t) > q_B(1 + \rho)w)$ and, combining ordinary cheating gain $b_i$ (Assumption~\ref{ass:malice}) with synthetic pasting, total non-compliance $p_d(w, t) = \Pr\bigl(\{b_i > \beta_d w\} \cup \{e_i - c_{\mathrm{bot}}(t) > q_B(1 + \rho)w\}\bigr)$ are non-decreasing in $t \ge 0$ as $c_{\mathrm{bot}}(t)$ declines, pulling realized parity and cliff dates weakly earlier than under frozen malice.
  \item[(b)] \emph{Blackwell dominance.} At $s = 1$, under per-submission overhead $a \ge 0$, conditionally independent post-processing of model draws, and per-task participation $w \ge c_{\mathrm{bot}} + u_0$ ($u_0 \ge 0$), querying the model directly at cost at most $k c_{\mathrm{AI}}$ ($c_{\mathrm{AI}}$ if $A$ is deterministic) yields a Blackwell more informative signal than any $k$-worker crowd rule, while the crowd costs at least $k(c_{\mathrm{bot}} + u_0 + a) \ge k c_{\mathrm{AI}}$.
  \item[(c)] \emph{Correlated majority backfire.} If synthetic workers paste the same deterministic answer $A$ without garbling, majority-vote error on odd panel $k = 2m + 1$ equals $(1 - \eta_B) P_k(s)$, where $P_k(s) = \Pr(\mathrm{Bin}(k, s) \ge m + 1)$ satisfies $P_{k+2}(s) - P_k(s) = \binom{k}{m}\bigl(s(1-s)\bigr)^{m+1}(2s - 1)$. For $s \in (\frac{1}{2}, 1)$, majority error strictly increases with $k$, rising from $s(1 - \eta_B)$ at $k = 1$ toward $1 - \eta_B$.
\end{enumerate}
\end{proposition}

When $s > \frac{1}{2}$ under noise-free honest votes, each additional panelist increases both payroll expenditure and majority-vote error (see Appendix~\ref{app:extensions} for the five-clause taxonomy complementing Part~(c) and Appendix~\ref{app:proofs} for the proof). As shown in Figure~\ref{fig:spiral}b for $s = 0.60$ and $\eta_B = 0.80$ (a 20\% model error rate), majority-vote error climbs from 12.0\% ($k = 1$) to 12.96\% ($k = 3$), 13.65\% ($k = 5$), 15.07\% ($k = 11$), and 19.58\% ($k = 101$); consequently, error targets below 12\% fail at all panel sizes, and a 15\% target holds only for $k \le 9$. Although the Bayes-optimal rule trusting the \emph{minority} on split panels achieves 0.42\% error at $k = 101$ strictly because $\epsilon_H = 0$, that rule breaks down under slight human fallibility: at an honest error rate of $\epsilon_H = 1\%$, isolated honest slips generate split panels that invert the output toward the bot's mistake, reaching 27.0\% error at $k = 101$ (worse than the 20\% bot). In contrast, under any honest error rate $\epsilon_H \in [0, 1)$, majority-vote error still fails to vanish as $k \to \infty$, converging to the irreducible floor $1 - \eta_B > 0$ and increasing for sufficiently large $k$ when $\epsilon_H < \frac{1}{2}$, even if small panels temporarily benefit from averaging out honest slips. Only conditionally independent bot errors with wrong-vote rate $s(1 - \eta_B) = 0.12$ ($k^* = 7$ at $\delta = 0.01$) average out with panel size. At $s = 1$, no rule achieves error below $1 - \eta_B$, and querying the API directly dominates the crowd on both accuracy and cost~\cite{gilardi2023chatgpt}: requesters pay crowdworkers to evaluate a model while crowdworkers query that same model to produce the labels.

\paragraph*{The double squeeze and checking at web scale.}
Declining AI inference prices compress anonymous crowdsourcing from both sides simultaneously (Proposition~\ref{prop:synthetic}(a)). Lower API prices reduce the requester's automated outside option $c_R(t)$, while cheaper consumer bots $c_{\mathrm{bot}}(t)$ increase the private net gain $e_i - c_{\mathrm{bot}}(t)$ of covert pasting, pushing non-compliance $p_d(w, t)$ upward even at constant wages. Figure~\ref{fig:spiral}c quantifies this divergence from November 2022 through September 2026 by plotting observed yield-adjusted crowd-to-API cost ratios alongside fixed-fraud Condorcet sensitivity bands ($p = 0.20$ and $p = 0.395$ at $\delta = 0.01$), harmonized on a common \$90 per 1,000 task basis~\cite{gilardi2023chatgpt} compared with observed API record-floor prices (held at \$0.029 per 1,000 from August 2025 onward~\cite{openai2025pricing}). Without quality losses ($k = 1$ raw pass at \$90 per 1,000), API price declines alone bring the crowd-to-API cost ratio to 3,103~times direct API cost (or 9,310~times under fixed $k = 3$ redundancy at \$270 per 1,000). Adjusting for Mechanical Turk's observed 9.89\% usable yield~\cite{oconnell2025caution} (\$910.01 per 1,000 usable items) lifts the empirical ratio to 31,380~times direct API cost by August 2025. Under exact majority-vote certification at $\delta = 0.01$ on the same \$90 per 1,000 basis, moderate fraud $p = 0.20$ ($k^* = 13$, \$1,170 per 1,000) reaches 40,345~times direct API cost, and Veselovsky et al.'s empirical midpoint $p = 0.395$~\cite{veselovsky2023artificial} ($k^* = 121$ copies per item, \$10,890 per 1,000) reaches 375,517~times direct API cost before certification fails altogether at $p \ge 0.50$.

Similar verification limits arise across other markets for anonymous online activity. Global digital ad fraud accounts for an estimated \$84~billion annually, or 22\% of online advertising expenditure~\cite{juniper2023adfraud}; programmatic supply-chain losses absorb an additional \$22~billion with 21\% of impressions served on made-for-advertising sites~\cite{ana2023programmatic}; and internet users spend roughly 819~million hours solving reCAPTCHAv2 challenges that automated bots solve faster and more accurately~\cite{searles2023dazed}. Once anonymous crowdsourcing degrades into an expensive, noisy wrapper around an inference API, surviving human work shifts toward verified identity and legal accountability. Therefore, Section~\ref{sec:playbook} examines why competing platforms cannot remain human in isolation, how honesty bonds and correlated vendor risk reshape surviving contracts, and how firms and workers can adapt across six occupational waves.

%% file: 6_playbook.tex
\section{Surviving the Malice Cliff}\label{sec:playbook}

While a single employer can redesign its internal verification contract, no platform controls its applicant pool in isolation once rival employers automate. In this section, we first derive when cross-platform cheater migration triggers an industry-wide automation cascade and analyze how worker honesty bonds and correlated vendor risk constrain that transition (Section~\ref{subsec:contagion}). We then synthesize our results into an occupational playbook (Section~\ref{subsec:playbook}) and summarize six boundary conditions of the framework (Section~\ref{subsec:limits}).

\subsection{Strategic contagion, honesty bonds, and vendor risk}\label{subsec:contagion}

Even a firm committed to human labor faces an endogenous applicant pool when competitors switch to machines. In June 2025, leaked Scale AI spreadsheets titled ``Good and Bad Folks'' and ``move all cheating taskers'' exposed large-scale contractor filtering~\cite{rollet2025scaledocs}, while subsequent reporting documented underground resale markets for U.S.\ and European contributor accounts across Outlier, Surge, and Mercor~\cite{rollet2025scaleaccounts,bi2025outlier}. When one platform automates, displaced cheaters do not exit the market; rather, they migrate to platforms that still hire people.

\begin{assumption}[One crowd, many platforms]\label{ass:platforms}
$N \ge 2$ symmetric platforms draw from a shared labor pool with initial cheater share $\alpha \in (0, 1)$. Cheaters always migrate to platforms that still hire people, whereas when a platform automates, only a share $\phi \in [0, 1)$ of its honest workers follows. A human platform facing malice share $\pi$ pays $K(\pi)$ per certified unit, non-decreasing in $\pi$, strictly positive and finite for $\pi < p_c$, and $+\infty$ for $\pi \ge p_c$.
\end{assumption}

\begin{lemma}[Cheaters move next door]\label{lem:contagion}
Under Assumption~\ref{ass:platforms}, after $n \in \{0, \dots, N-1\}$ platforms automate, each surviving human platform faces malice share
\begin{equation}\label{eq:concentration}
  \pi_n \;=\; \frac{\alpha N}{\alpha N + (1 - \alpha)\bigl(N - (1 - \phi)n\bigr)},
\end{equation}
which strictly increases in $n$ when $\phi < 1$ and crosses the critical threshold $p_c = \frac{1}{2}$ at $n \ge \hat{n} = \frac{N(1 - 2\alpha)}{(1 - \alpha)(1 - \phi)}$.
\end{lemma}

Under~\eqref{eq:concentration}, each automating platform concentrates displaced cheaters onto the remaining human platforms, turning automation into a strategic complement across rivals~\cite{akerlof1970market,rothschild1976equilibrium}.

\begin{figure}[t!]
  \centering
  \includegraphics[width=\linewidth]{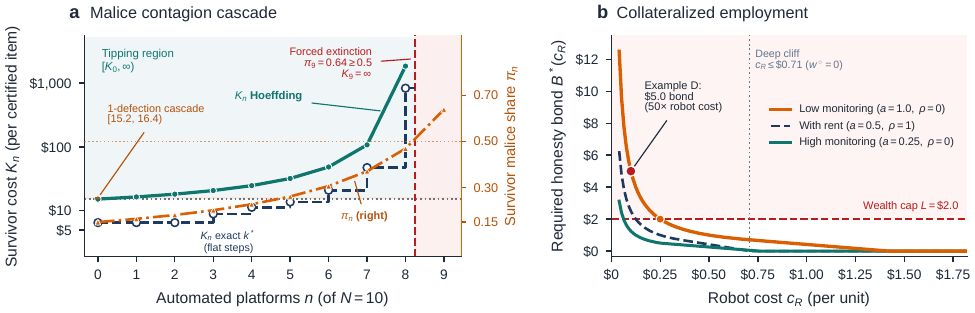}
  \caption{\textbf{Migration raises surviving rivals' costs, while collateral requirements explode as robot costs decline.} Illustrative curves from Theorem~\ref{thm:contagion} and Proposition~\ref{prop:bond}. (a)~Contagion across $N = 10$ platforms ($\alpha = 0.15$, $\phi = 0$): survivor malice $\pi_n$ crosses $0.50$ at $n = 9$ ($K_9 = \infty$), while exact odd panels $k^*$ trace discrete plateaus below Hoeffding bounds. (b)~Required honesty bond $B^*(c_R)$ climbs hyperbolically as $c_R$ declines, reaching Example~D ($B^* = 5.0$ at $c_R = 0.10$) above wealth cap $L = 2.0$.}
  \label{fig:contagion}
\end{figure}

\begin{theorem}[Malice Contagion Theorem]\label{thm:contagion}
Under Assumption~\ref{ass:platforms}, let $K_n = K(\pi_n)$ for $n = 0, \dots, N-1$, with threshold index $n^\dagger = \min\{n : \pi_n \ge p_c\}$ ($n^\dagger = N$ if none) so that $K_0 \le \cdots \le K_{N-1}$ and $K_n$ is finite if and only if $n < n^\dagger$. Each platform chooses Human or Robot simultaneously at finite robot cost $c_R$.
\begin{enumerate}
  \item[(a)] \emph{All or nothing (pure strategies).} All-Human is a pure-strategy Nash equilibrium if and only if $c_R \ge K_0$, and all-Robot if and only if $c_R \le K_{N-1}$. A partial-automation profile with $0 < n < N$ automated platforms is a pure equilibrium only on the knife-edge $c_R = K_{n-1} = K_n < \infty$, which never arises when $K$ is strictly increasing.
  \item[(b)] \emph{Three regions.} Below $K_0$, Robot is strictly dominant; above $K_{N-1}$ (non-empty only when $K_{N-1} < \infty$), Human is strictly dominant; on the tipping interval $[K_0, K_{N-1}]$ (equal to $[K_0, \infty)$ when $K_{N-1} = \infty$), both all-Human and all-Robot are equilibria.
  \item[(c)] \emph{Contagion cascade.} Under irreversible automation (or committed early adopters), if $n_0 \in \{1, \dots, N-1\}$ platforms automate and $c_R < K_{n_0}$, sequential best-response updates by remaining human platforms induce every rival to automate, terminating at all-Robot. A single committed defection cascades across $[K_0, K_1)$ (empty if $K_0 = K_1$); if $n_0 \ge n^\dagger$, forced extinction follows at all finite robot costs.
  \item[(d)] \emph{Two platforms ($N = 2$).} For $K_0 < c_R < K_1 < \infty$, the unique symmetric fully mixed equilibrium keeps each platform human with probability $\sigma^* = \frac{K_1 - c_R}{K_1 - K_0}$, and all-Robot risk-dominates all-Human if and only if $c_R < \frac{1}{2}(K_0 + K_1)$. At either finite endpoint with $K_0 < K_1 < \infty$, the formula yields a pure strategy; if $K_0 = K_1 = c_R$, all strategy profiles are equilibria. If $K_1 = \infty$, no mixed equilibrium exists, any positive rival automation probability makes Human cost infinite, all-Robot risk-dominates for all $c_R \ge K_0$, and all-Human fails trembling-hand perfection.
  \item[(e)] \emph{Timing.} When $K_{N-1} < \infty$, the tipping interval spans the signed calendar window $[t(K_{N-1}), t(K_0)]$ of duration $\frac{1}{g}\ln(K_{N-1}/K_0)$; when $K_{N-1} = \infty$, all-Robot is an equilibrium at all dates, coexisting with all-Human for $t \le t(K_0)$ if $K_0 < \infty$ and never if $K_0 = \infty$.
\end{enumerate}
\end{theorem}

As illustrated in Figure~\ref{fig:contagion}a across $N = 10$ symmetric platforms ($\alpha = 0.15$, $\phi = 0$, $w = 1$, $a = 0.2$, $\delta = 0.05$, $D = 10$), increasing the number of automated platforms $n$ from 0 to 9 drives the surviving malice share $\pi_n$ from $0.15$ to $0.47$ at $n = 8$ and past the Condorcet wall at $n = 9$ ($\pi_9 = 0.64 \ge 0.50$, yielding forced extinction $K_9 = \infty$ with $\hat{n} = 8.24$). Under Hoeffding panel sizing, survivor cost climbs strictly from $K_0 = 15.17$ to $K_1 = 16.42$ (creating a single-defection cascade band $[15.2, 16.4)$) and reaches \$1,841 at $n = 8$, leaving the tipping region $[K_0, \infty)$ open at all dates. Under exact minimal odd panels $k^*$, survivor cost traces discrete plateaus (\$6.50 for $n = 0, 1, 2$ before stepping to \$8.90, \$11.30, \$13.70, \$20.90, \$47.30, and \$829.70), delaying a single-defection cascade until enough rivals automate to force the next odd panel increment (Remark~A5.1 in Appendix~\ref{app:extensions}). In the two-platform benchmark with identical parameters (Example~C in Appendix~\ref{app:extensions}), $K_0 = 15.17$ and $K_1 = 31.93$ span a tipping window of 1.07~halvings, with mixed probability $\sigma^*(20) = 0.712$ and risk-dominance cutoff $23.55$; increasing initial cheater share to $\alpha = 0.35$ pushes $\pi_1 = 0.519 > \frac{1}{2}$ ($K_1 = \infty$), eliminating all mixed equilibria. Appendix~\ref{app:extensions} analyzes general-$N$ mixed equilibria (Proposition~\ref{prop:a5}) and asymmetric platform costs (Remark~A5.2).

Empirically testing Theorem~\ref{thm:contagion} requires tracking displaced workers alongside the screening expenditures of receiving platforms, because published onboarding rates alone do not identify cross-platform inflows. For reference, Prolific reports under 0.1\% onboarding identity-fraud acceptance via live video verification and under 0.1\% internal AI-response detections~\cite{prolific2026identity}, while CloudResearch reports Sentry AI-agent screening with under 1\% human false positives~\cite{cloudresearch2026sentry}.

\paragraph*{Collateralized employment and honesty bonds.}
We next ask whether human workers can remain competitive once $c_R < M_{\min}$ by posting upfront collateral. Consider single-submission audit contracts $(w, B, q)$ in which each hired worker faces audit probability $q \in (0, 1]$ at inspection cost $a > 0$ and forfeits an \emph{honesty bond} $B \ge 0$ (along with current pay $w$ and continuation rent $\rho w$) if caught cheating~\cite{becker1974law,lazear1981agency,dickens1989employee}.

\begin{proposition}[Collateralized Employment and Honesty Bonds]\label{prop:bond}
Under a single-submission audit contract $(w, B, q)$ with $a > 0$ and participation floor $w \ge w_P \ge 0$:
\begin{enumerate}
  \item[(a)] \emph{Minimum collateral.} If $p_\infty = 0$ and finite cheating gains have supremum $\hat{b} \in (0, \infty)$, achieving full honesty at unit cost $w + qa \le c_R$ ($c_R > w_P$) requires a non-negative bond $B^*(c_R)$ (closed-form formula in Appendix~\ref{app:extensions}). In the deep-cliff region ($w_P = 0$ and $c_R \le \min\{a, \sqrt{a\hat{b}/(1 + \rho)}\}$), the optimal contract sets $w^\circ = 0$, $q = c_R / a$, and $B^*(c_R) = a\hat{b} / c_R$, increasing hyperbolically as $c_R \downarrow 0$.
  \item[(b)] \emph{Limited liability.} A worker with liquid wealth cap $B \le L$ remains employable under full honesty if and only if $B^*(c_R) \le L$ ($c_R \ge a\hat{b} / L$ in the deep cliff).
  \item[(c)] \emph{Judgment-proof floor.} If a share $p_\infty > 0$ of applicants are judgment-proof ($b = \infty$ and zero recoverable collateral under uncollateralized ex-post fines or reversible stolen payment credentials), then when forfeited bonds do not accrue to the firm, each single-submission audit contract incurs unit cost $C \ge w_P + \min\{a, p_\infty D\}$.
\end{enumerate}
\end{proposition}

Under Proposition~\ref{prop:bond}, staying employable below the Malice Floor requires posting an upfront deposit that diverges as machine prices decline (technical complements in Appendix~\ref{app:extensions}; proof in Appendix~\ref{app:proofs}). Figure~\ref{fig:contagion}b compares $B^*(c_R)$ for $\hat{b} = 0.5$ with liquidity cap $L = 2.0$: under low monitoring precision ($a = 1.0$, $\rho = 0$, Example~D), the deep-cliff region begins at $c_R \le 0.71$, crosses $L = 2.0$ at $c_R = 0.25$, and reaches $B^* = 5.0$ (50~times robot cost) at $c_R = 0.10$. Although lower inspection cost ($a = 0.25$) or positive continuation rent ($a = 0.5$, $\rho = 1$) reduces $B^*(c_R)$ at a given machine price, finite liquidity caps eventually exclude wealth-constrained workers as $c_R \downarrow 0$, and stolen-identity rings ($p_\infty > 0$, Section~\ref{sec:stories}~\cite{doj2021barbosa}) re-establish a strictly positive cost floor under Proposition~\ref{prop:bond}(c).

\paragraph*{Centralized vendor malice versus distributed worker malice.}
Replacing independent human workers with a single automated vendor converts idiosyncratic worker errors into correlated vendor failures (technical complements and Figure~\ref{fig:centralized} in Appendix~\ref{app:extensions}).

\begin{proposition}[Centralized Vendor Malice vs.\ Distributed Worker Malice]\label{prop:centralized}
Suppose a principal minimizing $\mathbb{E}[\text{total cost}] + \frac{\gamma}{2}\mathrm{Var}[\text{total cost}]$ ($\gamma \ge 0$) allocates $T \ge 1$ tasks of failure damage $D \ge 0$ under continuous relaxation by assigning robot share $x \in [0, 1]$ to a single automated vendor (damage-inclusive expected per-task cost $c_R < C_H$, failure rate $p_R$, variance $\sigma_R^2 = D^2 p_R(1 - p_R)$, pairwise correlation $\rho_R \in (0, 1]$) and human-in-the-loop (HITL) share $1 - x$ to independent human workers (damage-inclusive expected cost $C_H$, failure rate $p_H$, variance $\sigma_H^2 = D^2 p_H(1 - p_H)$, zero human-vendor loss covariance), with optimal relaxed robot share $x^* \in [0, 1]$ and positive-part operator $[z]^+ = \max\{0, z\}$.
\begin{enumerate}
  \item[(a)] \emph{Non-diversifiable floor and scale-free cap.} Average per-task loss variance vanishes as $\sigma_H^2 / T \to 0$ for humans yet converges to $\sigma_R^2 \rho_R$ for one vendor. When $\gamma \sigma_R^2 > 0$, optimal single-vendor task volume obeys the scale-free cap
  \[
    T x^* \;\le\; \frac{\bigl[C_H - c_R - \frac{\gamma}{2}\bigl(\sigma_R^2(1 - \rho_R) - \sigma_H^2\bigr)\bigr]^+}{\gamma \sigma_R^2 \rho_R},
  \]
  which retains humans in the loop ($x^* < 1$) above a finite HITL risk-aversion cutoff $\gamma_{\mathrm{HITL}} > 0$ when total vendor marginal variance at $x = 1$ exceeds $\sigma_H^2$ (closed-form formula in Appendix~\ref{app:extensions}). Splitting automated tasks equally across $V$ independent identical vendors multiplies this task cap by $V$.
  \item[(b)] \emph{Systemic tail risk.} Under a common vendor outage of probability $\psi \in (0, 1)$, Conditional Value-at-Risk ($\mathrm{CVaR}_\zeta$) at confidence level $\zeta \in (0, 1)$ for per-task single-vendor loss equals $D \min\{1, \psi / (1 - \zeta)\}$ for all $T$ (reaching $D$ for $\zeta \ge 1 - \psi$), whereas human per-task $\mathrm{CVaR}_\zeta \to p_H D$ as $T \to \infty$.
\end{enumerate}
\end{proposition}

\subsection{A playbook for firms and workers}\label{subsec:playbook}

Table~\ref{tab:playbook} combines Theorems~\ref{thm:parity}--\ref{thm:contagion} and Propositions~\ref{prop:synthetic}--\ref{prop:centralized} to organize six occupational waves under our calibrated cost and capability assumptions.

\begin{table}[t!]
\centering
\caption{\textbf{When to leave: a playbook.} Six waves of automation ordered by cliff multiplier and cost-decline speed (Theorem~\ref{thm:cliff}(c2)), mapped to the empirical malice tax rates of Section~\ref{sec:data}. Calendar leads apply only where a capability-matched automated substitute is priced.}
\label{tab:playbook}
\footnotesize
\setlength{\tabcolsep}{4.5pt}
\begin{tabular}{@{}
  >{\raggedright\arraybackslash}p{2.65cm}
  >{\raggedright\arraybackslash}p{2.80cm}
  >{\raggedright\arraybackslash}p{1.45cm}
  >{\raggedright\arraybackslash}p{3.85cm}
  >{\raggedright\arraybackslash}p{4.25cm}@{}}
\toprule
\textbf{Wave and badge} & \textbf{Kind of work} & \textbf{Rate $\tau$} & \textbf{Predicted fate} & \textbf{What to do} \\
\midrule
\textbf{Wave 1:}\newline \emph{Too Expensive for Free} &
Anonymous crowd work: labels, surveys, preference ranking &
3.00, 1.22, 0.65 &
MTurk screening scenario (\$4.49) exceeds its wage (\$2.00) &
Leave the anonymous tier; join an ID-verified or bonded panel, or become the auditor of machine labels \\[2.5pt]
\textbf{Wave 2:}\newline \emph{Deposit Required} &
Gig delivery and ride work &
0.31 &
Robots and drones take dense short routes; humans keep irregular long-tail routes &
Bind one verified identity per account; post contractor deposits where lawful; sell routes nobody automated \\[2.5pt]
\textbf{Wave 3:}\newline \emph{Shrink Squeeze} &
Warehouse floors and retail checkout &
0.31, 0.25, \textendash &
Falls once robot cost drops under wage plus shrink; calendar leads of 31.3 and 26.2~months &
Staff checkout lanes above 9.8~baskets per hour; share shrink savings through tenure bonuses \\[2.5pt]
\textbf{Wave 4:}\newline \emph{Licensed, Bonded, Insured} &
Trucking, skilled trades, contract engineering &
0.21 &
Shrinks toward bonded contractors who sell warranted outcomes &
Hold the surety bond (\$75,000 binds U.S.\ freight brokers) and liability coverage; sell the warranty \\[2.5pt]
\textbf{Wave 5:}\newline \emph{Designated Defendant} &
Fiduciary sign-off: advisors, physicians, auditors &
0.03 &
Survives as the legally accountable signature on machine work &
Price the signature, carry errors and omissions insurance, and supervise the software \\[5pt]
\textbf{Wave 6:}\newline \emph{Certified Organic Human} &
Human-provenance work: care, therapy, live performance &
Not binding &
Grows because verified human provenance is the product itself &
Certify provenance and sell human presence as a status good \\
\bottomrule
\end{tabular}
\end{table}

Ranking an occupation across the six waves of Table~\ref{tab:playbook} relies on three diagnostic questions:
\begin{enumerate}
  \item \emph{How large is the private cheating gain relative to pay?} Large off-wage extraction opportunities push malice loss $m(w)$ upward even at low wages.
  \item \emph{How expensive is pre-delivery verification?} Anonymous, remote, or subjective tasks require redundant panels, manual audits, or biometric checks that hold checking cost $v(w)$ high as wages decline.
  \item \emph{Who bears residual liability when a bad unit passes?} Where verified identity, occupational licensing, surety bonds (Proposition~\ref{prop:bond}), or legal liability shift downside loss onto the worker, the employer's malice tax decreases and human contracting remains viable longer.
\end{enumerate}

Moving down Table~\ref{tab:playbook}, the malice tax per dollar of wage declines, verification overhead per dollar of stakes decreases, and buyers increasingly value accountable human provenance directly. Where a lawful surety bond or contractor deposit pulls the malice tax below machine unit cost, human contractors preserve employment by posting collateral. Four concise decision memos illustrate how Table~\ref{tab:playbook} translates the sector calibrations of Sections~\ref{sec:stories}--\ref{sec:model} into operational choices.

\paragraph*{An AI data-labeling start-up.}
For a start-up acquiring one million text classifications, the worked pipeline in Figure~\ref{fig:worked} and Proposition~\ref{prop:synthetic} show that purchasing anonymous crowd labels mostly returns pasted outputs from the same model class at several orders of magnitude higher cost than direct API inference~\cite{gilardi2023chatgpt,veselovsky2023artificial,openai2025pricing}. Rather than scaling open-crowd redundancy, the firm should retire anonymous labeling and retain three assets: an audited gold evaluation set, a compact panel of identity-verified or bonded domain reviewers, and an automated consistency-audit pipeline.

\paragraph*{A grocery chain with a delivery arm.}
Across retail checkout and last-mile delivery (Section~\ref{sec:stories}; Table~\ref{tab:sectors}, Rows~4, 6, and~9), unpaid self-checkout amplifies lane shrink relative to staffed lanes~\cite{grabango2023sco,fmi2025facts}, while delivery margins absorb phantom-order and stolen-identity fraud that upfront deposits cannot deter under Proposition~\ref{prop:bond}(c)~\cite{doj2021barbosa,doj2026doordashphantom}. Accordingly, the chain should retain paid cashiers on high-throughput lanes above the shrink break-even threshold, assign dense short-haul routes to sidewalk robots and drones where unit delivery fees undercut human dispatch~\cite{serverobotics2025,serverobotics2025sec,coco2025,starship2025,starship2026tenmillion}, and bind remaining long-tail couriers to continuous biometric identity verification~\cite{ukhomeoffice2025delivery}.

\paragraph*{A crowdworker.}
An honest anonymous worker bears the pooled screening tax documented in Figure~\ref{fig:worked}~\cite{oconnell2025caution}: reducing her piece rate to zero cannot preserve employment once API inference drops below per-submission screening overhead. Under Proposition~\ref{prop:bond}(a)--(b), competing via an audited honesty-bond contract requires collateral $B^*(c_R) = a\hat{b} / c_R$ that doubles with each four-month AI price halving until personal liquidity caps or statutory deposit bans bind~\cite{becker1974law}. Her viable path is to exit anonymous micro-tasking early for credentialed panels or bonded contractor roles where verified identity lowers monitoring overhead.

\paragraph*{A licensed financial advisor.}
With a low malice tax rate driven primarily by errors-and-omissions insurance and compliance ($\tau = 0.03$ in Table~\ref{tab:sectors}, Row~8~\cite{bls2025oews,insureon2025eo,kitces2024advisor}), malice parity advances substitution only modestly under robo-advisory fee compression~\cite{morningstar2025robo,vanguard2025digital}. Clients pay for a revocable license and an accountable legal signatory~\cite{elish2019moral} (Wave~5, \emph{Designated Defendant}), rather than for portfolio arithmetic that software executes cheaply. She should price fiduciary sign-off explicitly, supervise automated portfolio drafts under liability coverage, and offer verified live counsel where clients value human provenance (Wave~6).

\subsection{Limits of the theory}\label{subsec:limits}

Six boundary conditions qualify how far the replacement and extinction rules extend.

\begin{itemize}[itemsep=1.5pt, topsep=2pt]
  \item \emph{Ground-truth drift still requires an honest human anchor.} Our baseline takes machine capability and calibration as exogenous. In practice, frontier models and automated verifiers still rely on human ground truth for training and evaluation. As anonymous crowdsourcing recedes, training pipelines increasingly consume synthetic outputs across model generations, extending Proposition~\ref{prop:synthetic} recursively; gold benchmarks, evaluation audits, and dispute resolution still require an accountable human core.
  \item \emph{Machine reward hacking and human-in-the-loop floors.} Frontier AI systems can exploit scoring flaws and specification shortcuts~\cite{metr2025reward}, even without personal financial motives to steal or accept bribes (Table~\ref{tab:taxonomy}). Applying rule~\eqref{eq:replacement} requires pricing machine verification, residual errors, and maintenance per certified unit. Where an automated deployment retains recurring human review on a fixed fraction $q_R$ of tasks at unit review cost $u_R$, $c_R(t)$ hits the Section~\ref{sec:model} stall floor $M_R = q_R u_R$ rather than declining to zero, preventing cliff crossing when $M_R \ge M_{\min}$, while unpatched machine defects remain correlated across tasks.
  \item \emph{Beneficial disobedience and moral crumple zones.} Our cost accounting treats unauthorized human deviations as losses, yet human workers occasionally override flawed procedures to avert unmodeled hazards. Conversely, organizations often retain human operators inside automated workflows as \emph{moral crumple zones}~\cite{elish2019moral} so that regulatory or tort liability attaches to an individual rather than a software vendor, sustaining Wave~5 roles even after machines execute routine operations.
  \item \emph{Statutory labor floors, non-wage deterrence, and financing costs.} Employment statutes ban negative wages and forbid collecting security deposits from statutory employees, as in Article~9 of China's Labor Contract Law~\cite{prc2007laborlaw}, restricting upfront collateral to licensed commercial contractors such as the \$75,000 federal freight-broker surety bond~\cite{fmcsa387broker}. Even where lawful, posting liquid collateral $B$ incurs financing costs before the wealth cap $B \le L$ binds. Conversely, in credentialed occupations where criminal or licensing sanctions deter malfeasance without pre-delivery screening, legal penalties keep $M_{\min}$ low without high wages.
  \item \emph{Measurement bounds and modeling abstractions.} Undetected fraud and covert AI usage bias observed non-compliance rates downward. Moreover, Grabango's self-checkout shrink ratio comes from a vendor audit corroborated by retail studies~\cite{grabango2023sco,beck2018sco}, Amazon disputes the 70\% Just Walk Out review estimate~\cite{wayt2024justwalkout}, two-point robotics slopes reflect endpoint log ratios, and Table~\ref{tab:sectors} reports single-protocol screening proxies on Rows~1--2 alongside market-wage proxies on Rows~3--8. In physical sectors (Waves~3--4), computer vision and telematics can also reduce per-check overhead $a(t)$ faster than robotics hardware declines, partially lowering $M_{\min}(t)$. Finally, Theorem~\ref{thm:contagion} holds wages fixed across symmetric platforms (see Remark~A5.3 in Appendix~\ref{app:extensions}).
  \item \emph{Centralized vendor malice replaces distributed worker malice.} Eliminating worker cheating shifts exposure from independent human extraction to correlated vendor and specification risk (Table~\ref{tab:taxonomy}; Proposition~\ref{prop:centralized}; Figure~\ref{fig:centralized} in Appendix~\ref{app:extensions}). On July 19, 2024, a single faulty CrowdStrike Falcon update crashed an estimated 8.5~million Windows hosts~\cite{weston2024crowdstrike}, while Builder.ai's insolvency~\cite{sun2025builderai,techcrunch2025builderai} and the Just Walk Out dispute~\cite{wayt2024justwalkout} illustrate how vendor opacity can conceal a recurring human review floor $M_R = q_R u_R$ (Section~\ref{sec:model}) behind an automated interface. Automation does not abolish agency risk; rather, it consolidates agency risk behind a vendor API.
\end{itemize}

%% file: 7_conclusion.tex
\section{Conclusion}\label{sec:conclusion}

Evaluating when automated systems replace human labor requires two distinct cost benchmarks. While the current human contract $C_H(w)$ determines when switching reduces unit expenditure at prevailing pay, the Malice Floor $M_{\min} = \inf_{w \ge 0} C_H(w)$ determines whether any non-negative wage and verification protocol can remain competitive. Under smooth exponential cost decline, a fixed contract with malice tax rate $\tau$ advances replacement ahead of nominal wage parity by $\log_2(1 + \tau)$ price halvings, whereas falling below $M_{\min}$ eliminates even unpaid human work. Isolating this threshold separates active opportunistic extraction, which persists at zero pay and resists unbounded bonding, from passive effort disutility in classical agency models (Table~\ref{tab:taxonomy}). However, on the machine side, replacement stalls when recurring human exception review imposes an automated cost floor $M_R = q_R u_R \ge M_{\min}$.

Translating these thresholds into calendar predictions requires matching empirical measurements to the full contract menu. In our calibrated micro-task benchmark, screening submissions at a $9.89\%$ usable yield for one second at \$8.00/hr implies an unpaid verification proxy of \$4.49 per equivalent output hour, exceeding the \$2.00/hr median wage. Because that proxy evaluates a single screening protocol across separate wage and quality samples, it bounds one operational design rather than identifying the global infimum $M_{\min}$ or the exact driver of marketplace exit.

Closing this identification gap calls for two empirical designs alongside machine-side audits. First, jointly randomizing piece rates and verification intensity under a common accuracy target would trace $C_H(w)$ directly, separating active gaming from passive shirking and competence noise. Second, tracking displaced workers and receiving-platform screening bills after a marketplace closure would test whether adverse selection induces the cascade predicted by Malice Contagion. Moreover, buyers evaluating automated substitutes require direct measurements of recurring human-review frequency $q_R$ and cross-task failure correlation $\rho_R$ across vendors. Automation does not eliminate the cost of verifying untrusted work; rather, it shifts that obligation from distributed human payrolls to centralized vendor accountability.

%% file: app_a_extensions.tex
\section{Technical Conventions, Complements, and Extensions}\label{app:extensions}

This appendix records our formal date and infeasibility conventions, states the technical complements omitted from Sections~\ref{sec:model}--\ref{sec:playbook}, and derives five auxiliary propositions (Propositions~\ref{prop:a1}--\ref{prop:a5}). To mirror the acyclic proof order of Appendix~\ref{app:proofs}, complements are grouped by environment class (Lemmas~\ref{lem:malice}--\ref{lem:contagion}, Theorems~\ref{thm:parity}--\ref{thm:contagion}, and Propositions~\ref{prop:synthetic}--\ref{prop:centralized}); computational cross-checks are summarized in Appendix~\ref{app:numerics}.

\makeatletter
\@ifundefined{appprop}{%
  \theoremstyle{plain}%
  \newtheorem{appprop}{Proposition}%
  \renewcommand{\theappprop}{A\arabic{appprop}}%
}{}
\@ifpackageloaded{cleveref}{%
  \crefname{appprop}{Proposition}{Propositions}%
  \Crefname{appprop}{Proposition}{Propositions}%
}{}
\makeatother

\subsection{Conventions and canonical verification menu}\label{app:conventions}

\paragraph*{Signed dates.}
For each cost threshold $X\in(0,\infty]$, the signed $X$-date is
\begin{equation}\label{eq:app_signed_date}
t(X)=\frac{1}{g}\ln\frac{c_0}{X}\in[-\infty,\infty),\qquad t(\infty)=-\infty.
\end{equation}
Extending Assumption~\ref{ass:robots} ($c_R(t)=c_0 e^{-gt}$, $c_0,g>0$) to $t\in\mathbb{R}$, we have $c_R(t)<X$ iff $t>t(X)$, so cost orderings reverse crossing-date orderings. Write $t_M(w)=t(C_H(w))$, $t_W(w)=t(w)$, and $t_Z=t(M_{\min})$ (when $M_{\min}>0$). Signed-date identities hold for every $c_0>0$; realized calendar dates from $t=0$ onward are $t^+(X)=\max\{0,t(X)\}$. Under stepwise Poisson releases at rate $\lambda>0$ with i.i.d.\ cost-division factors $J>1$ (Assumption~1J~\citep{liu2026bigsleep}), the same definitions apply to expected robot cost using $g_J=\lambda(1-\mathbb{E}[1/J])$.

\paragraph*{Infeasibility and deterrence.}
When design $d$ cannot certify a unit at share $p$, we set $n_d(p)=\infty$ and $C_d(w)=+\infty$ for every $w\ge 0$ (including $w=0$ and $a=0$). The minimal non-wage verification-and-damage bill at share $p$,
\begin{equation}\label{eq:app_varphi}
\varphi(p)=\inf\bigl\{r_d(p)a+e_d(p)D:\ d\text{ feasible at }p\bigr\},\qquad \inf\emptyset=+\infty,
\end{equation}
is non-decreasing in $p$ under Assumption~\ref{ass:checking}, and condition~(F) requires $\varphi(p)>0$ for every $p>0$. Under design $d$, a cheat is detected with probability $q_d\in[0,1]$, forfeiting current pay when $\kappa_d=1$ plus continuation rent $\rho w$ ($\rho\ge 0$), yielding expected deterrence $\beta_d=q_d(\kappa_d+\rho)\in[0,\bar{\beta}]$ per dollar of wage \citep{shapiro1984equilibrium,becker1974law,nagin2002monitoring}. The survival envelope $p_{\min}(w)=S(\bar{\beta}w)$ satisfies $p_d(w)\ge p_{\min}(w)$ for every $d$ and $p_{\min}(w)\to p_0=\Pr(b>0)$ as $w\downarrow 0$. If honest workers with positive effort cost exit as $w$ falls, active malice rises above $p_d(w)$, so the full-participation floor $M_{\min}$ is a conservative lower bound.

\paragraph*{Cheater types in crowd voting.}
Each task has binary truth $y\in\{0,1\}$; honest workers vote $y$, and votes are conditionally independent given $y$ except under shared synthetic models \citep{dawid1979maximum,karger2014budget,gadiraju2015understanding}:
\begin{enumerate}[label=(\alph*)]
  \item \emph{Adversarial saboteurs} coordinate on the worst-case flip and vote $1-y$ for $p<\tfrac{1}{2}$, governing Lemma~\ref{lem:condorcet} with critical share $p_c=\tfrac{1}{2}$.
  \item \emph{Uniform random spammers} flip a fair coin ($\theta=\tfrac{1}{2}$), yielding effective wrong-vote rate $p_e=p/2$, so Lemma~\ref{lem:condorcet} applies with $p_c=1$ and $k^*=\Theta(\ln(1/\delta)/(1-p)^2)$ as $p\to 1$. (More generally, \emph{noisy saboteurs} who invert a signal of $y$ to achieve symmetric accuracy $\theta\in[0,\tfrac{1}{2})$ yield $p_e=(1-\theta)p$ and $p_c=\frac{1}{2(1-\theta)}$; universal infeasibility $k^*=\infty$ for $p>p_c$ holds when saboteurs can randomize up to wrong-vote rate $\tfrac{1}{2}$.)
  \item \emph{Synthetic cheaters} copy a shared external model, inducing correlated errors (Proposition~\ref{prop:synthetic}).
\end{enumerate}

The four canonical designs satisfy Assumption~\ref{ass:checking} with $\varphi(p)\ge\min\{pD,a\}$ (so condition~(F) holds when $a,D>0$):

\begin{center}
\footnotesize
\setlength{\tabcolsep}{3.5pt}
\begin{tabular}{@{}lcccccc@{}}
\toprule
Design $d$ & Deterrence $\beta_d$ & Paid $n_d(p)$ & Checks $r_d(p)$ & Loss $e_d(p)$ & Cost $C_d(w)$ & Infeasible \\
\midrule
Trust & $q_T\rho$ & $1$ & $0$ & $p$ & $w+pD$ & never \\
Audit-unpaid & $1+\rho$ & $1$ & $\frac{1}{1-p}$ & $0$ & $w+\frac{a}{1-p}$ & $p=1$ \\
Audit-paid & $\rho$ & $\frac{1}{1-p}$ & $\frac{1}{1-p}$ & $0$ & $\frac{w+a}{1-p}$ & $p=1$ \\
Crowd($\delta$) & $q_C\rho$ & $k^*(p,\delta)$ & $k^*(p,\delta)$ & $\delta$ & $k^*(p,\delta)(w+a)+\delta D$ & $p\ge\tfrac{1}{2}$ (adv.) \\
\bottomrule
\end{tabular}
\end{center}
One-shot anonymous micro-tasks have $\rho=0$, so $\beta_C=0$ and $p_C(w)\equiv p_0$. The Crowd row budgets contractual loss allowance $\delta D$; under realized expected losses $C_C^{\rm act}(w)=\inf\{k(w+a)+e_k D:\ e_k\le\delta\}$, we have $k^*(w+a)\le C_C^{\rm act}(w)\le k^*(w+a)+\delta D$ at each feasible wage ($k^*=k^*(p_C(w),\delta)$). Hence the sufficient cliff test $a k^*(p_C(w_0),\delta)>w_0$ survives under both conventions by Theorem~\ref{thm:cliff}(b)'s wage split, whereas tests relying on $\delta D$ require the budget convention.

\subsection{Technical complements to Lemmas 1 to 3}\label{app:lemmas}

\paragraph*{Complement to Lemma~\ref{lem:malice}.}
When $\beta_d>0$, $p_d(w)=S(\beta_d w)$ is right-continuous on $[0,\infty)$ with $\lim_{w\downarrow 0}p_d(w)=p_0$ and $\lim_{w\to\infty}p_d(w)=p_\infty=\Pr(b=\infty)$; when $\beta_d=0$, $p_d(w)\equiv p_0$. Always $p_d(w)\ge p_{\min}(w)=S(\bar{\beta}w)$. In the exponential-gain pool ($1-p_0$ with $b=0$, $p_\infty$ with $b=\infty$, and $p_0-p_\infty$ drawing $b\sim\mathrm{Exp}(1/\bar{b})$), $p_d(w)=p_\infty+(p_0-p_\infty)e^{-w/\omega_d}$ with $\omega_d=\bar{b}/\beta_d$ ($\omega_d=\infty$ if $\beta_d=0$), requiring wage $w=\omega_d\ln\frac{p_0-p_\infty}{\bar{p}-p_\infty}$ to reach share $\bar{p}\in(p_\infty,p_0)$.

\paragraph*{Complement to Lemma~\ref{lem:condorcet}.}
Supplementing Parts~(1)--(4) of Lemma~\ref{lem:condorcet} for $p\in(0,\tfrac{1}{2})$, $\varepsilon=1-2p$, and $\delta\in(0,\tfrac{1}{4})$ \citep{grofman1983thirteen}: in Part~(2), every randomized rule on $k$ votes incurs worst-case error at least $\tfrac{1}{4}\exp\bigl(-k\varepsilon\ln\frac{1+\varepsilon}{1-\varepsilon}\bigr)$, yielding the intermediate Kullback--Leibler bound
\begin{equation}\label{eq:app_kstar_lower}
k^*(p,\delta)\ge\frac{\ln\frac{1}{4\delta}}{\varepsilon\ln\frac{1+\varepsilon}{1-\varepsilon}}\ge\frac{(1-\varepsilon^2)\ln\frac{1}{4\delta}}{2\varepsilon^2}=\frac{2p(1-p)\ln\frac{1}{4\delta}}{(1-2p)^2}.
\end{equation}
In Part~(3), $k^*(p,\delta)$ is non-decreasing in $p$ on $[0,\tfrac{1}{2})$, and an even panel $2m$ with fair-coin tie-breaking has the exact same error as odd panel $2m-1$, so $k^*$ is always odd. At fixed $p\in(0,\tfrac{1}{2})$, $k^*(p,\delta)\mathcal{K}/\ln(1/\delta)\to 1$ as $\delta\downarrow 0$, where $\mathcal{K}=\mathrm{KL}(\tfrac{1}{2}\,\|\,p)=-\tfrac{1}{2}\ln(1-\varepsilon^2)$. At fixed $\delta\in(0,\tfrac{1}{4})$, $\varepsilon^2 k^*(p,\delta)\to z_\delta^2$ as $p\uparrow\tfrac{1}{2}$, where $z_\delta=\Phi^{-1}(1-\delta)$ satisfies $z_\delta^2<2\ln\frac{1}{2\delta}$ (the Hoeffding bound overstates the exact normal threshold by $2\ln(1/\delta)/z_\delta^2$, or $1.70\times$ at $\delta=0.01$).

\paragraph*{Complement to Lemma~\ref{lem:contagion}.}
In~\eqref{eq:concentration}, $\pi_n\equiv\alpha$ at $\phi=1$, and for $N=2$, $\pi_1=\frac{2\alpha}{2\alpha+(1-\alpha)(1+\phi)}$. For $\alpha<\tfrac{1}{2}$ and $p_c=\tfrac{1}{2}$, feasibility collapses with at least one surviving human platform ($\hat{n}\le N-1$) if and only if
\begin{equation}\label{eq:app_forced_extinction}
\alpha\ge\frac{1+\phi(N-1)}{N+1+\phi(N-1)}.
\end{equation}

\subsection{Complements to Theorem 1 and Propositions A1 to A3}\label{app:thm1}

\paragraph*{Complement to Theorem~\ref{thm:parity}.}
In~(a), $\partial\Delta t/\partial\tau=\frac{1}{g(1+\tau)}>0$ and $\partial\Delta t/\partial g=-\frac{\ln(1+\tau)}{g^2}$ (strictly negative iff $\tau>0$); $C_H(w)=\infty$ implies $t_M(w)=-\infty$. On realized calendar dates, $t_W^+(w)-t_M^+(w)$ equals $\Delta t$ when $c_0\ge C_H(w)$, $t_W(w)$ when $w<c_0<C_H(w)$, and $0$ when $c_0\le w$. In~(b) under Assumption~1J~\citep{liu2026bigsleep}, $\mathbb{E}[c_R(t)]=c_0 e^{-g_J t}$; when $\mathbb{E}[\ln J]=\infty$, the limiting ratio $\frac{\ln(1+\tau)}{\lambda\mathbb{E}[\ln J]}$ vanishes while $\Delta t_J>0$ for $\tau>0$.

\begin{appprop}[Releases, path by path]\label{prop:a1}
Under Assumption~1J with $c_0\ge C_H(w)<\infty$ ($L_H=\ln(c_0/C_H(w))\ge 0$), define crossing times by strict inequality $c_R(t)<X$. If $J\equiv J_0>1$ is deterministic, the release count between malice parity and wage parity lies in $\{\lfloor d\rfloor,\lceil d\rceil\}$ ($d=\ln(1+\tau)/\ln J_0$), and expected calendar lead equals expected release count divided by $\lambda$. If $\ln J$ is non-lattice with $\mathbb{E}[\ln J]<\infty$, expected pathwise lead converges to $\frac{\ln(1+\tau)}{\lambda\mathbb{E}[\ln J]}$ as $c_0/C_H(w)\to\infty$. At finite $c_0/C_H(w)$, writing $S_{n-1}=\sum_{i=1}^{n-1}\ln J_i$, a single release crosses $C_H(w)$ and $w$ simultaneously with positive probability iff $\Pr\bigl(S_{n-1}\in(L_H+\ln(1+\tau)-\ln J_n,L_H]\bigr)>0$ for some $n\ge 1$ (in particular at $c_0=C_H(w)$, or at every $c_0\ge C_H(w)$ when $\ln J$ has positive density on $(0,\infty)$, if $\Pr(\ln J>\ln(1+\tau))>0$).
\end{appprop}

\begin{appprop}[Efficiency wages]\label{prop:a2}
If a firm chooses $w\ge w_0>0$ with $C_H^*=\inf_{w\ge w_0}C_H(w)<\infty$ \citep{akerlof1982labor,akerlof1990fair}, then $C_H^*\ge w_0$, replacement occurs at $t(C_H^*)$ with signed lead $\frac{1}{g}\ln(C_H^*/w_0)\ge 0$ over $t(w_0)$ (equal to the realized lead when $c_0\ge C_H^*$), and any differentiable interior minimizer $w^\circ>w_0$ satisfies $1+m'(w^\circ)+v'(w^\circ)=0$.
\end{appprop}

\begin{appprop}[Lower wages have larger malice multipliers]\label{prop:a3}
Under Assumptions~\ref{ass:malice} and~\ref{ass:checking}, $\mu(w)=C_H(w)/w$ is non-increasing on $(0,\infty)$, and strictly decreasing from $w_1$ to $w_2>w_1$ when condition~(F) holds, $C_H(w_1)<\infty$, and some design $d_1$ with $p_{d_1}(w_1)>0$ attains $C_H(w_1)$. Thus $\Delta t(w)=\frac{1}{g}\ln\mu(w)$ is non-increasing in $w$, whereas the absolute parity date $t_M(w)=t(C_H(w))$ need not be monotone (in Example~A, $C_C(0)=5.4<C_C(1)=11.2$, so $t_M(0)>t_M(1)$). Across jobs sharing a wage-parity date, a larger $\mu$ yields an earlier $t_M$.
\end{appprop}

\subsection{Complements to Theorem 2, Corollary 1, and Proposition A4}\label{app:thm2}

\paragraph*{Complement to Theorem~\ref{thm:cliff}.}
Supplementing Parts~(a)--(c) under Appendix~\ref{app:conventions}:
\begin{enumerate}[label=(\alph*)]
  \item \textup{(Envelope bound and realized date.)} Under $p_0>0$ and condition~(F),
  \begin{equation}\label{eq:app_mmin_envelope}
  M_{\min}=\inf_{w\ge 0}C_H(w)\ge\sup_{w_1>0}\min\bigl\{w_1,\varphi(p_{\min}(w_1))\bigr\}>0,
  \end{equation}
  with realized cliff date $t_Z^+=\max\{0,t_Z\}$.
  \item \textup{(Anonymous crowd details.)} For $C_C(w)=k^*(p_C(w),\delta)(w+a)+\delta D$ ($\delta\in(0,\tfrac{1}{4})$) and $M_C=\inf_{w\ge 0}C_C(w)$:
  \begin{enumerate}[label=(b\arabic*)]
    \item For every $w\ge 0$ with $p=p_C(w)\in[0,\tfrac{1}{2})$,
    \begin{equation}\label{eq:app_crowd_bounds}
    (w+a)\frac{2p(1-p)\ln\frac{1}{4\delta}}{(1-2p)^2}+\delta D\le C_C(w)\le (w+a)\Bigl(\frac{2\ln\frac{1}{\delta}}{(1-2p)^2}+2\Bigr)+\delta D,
    \end{equation}
    and $C_C(w)=\infty$ when $p_C(w)\ge\tfrac{1}{2}$.
    \item \emph{Honesty wage.} Let $w_{1/2}=\inf\{w\ge 0:p_C(w)<\tfrac{1}{2}\}$ ($\inf\emptyset=\infty$; $w_{1/2}=0$ if $p_0<\tfrac{1}{2}$). Then $C_C(w)<\infty$ requires $w\ge w_{1/2}$ (holding at $w_{1/2}$ iff $p_C(w_{1/2})<\tfrac{1}{2}$), and $M_C\ge w_{1/2}$. If $p_0\ge\tfrac{1}{2}$, $p_C$ is continuous at $w_{1/2}<\infty$, and $w_{1/2}+a>0$, then $p_C(w_{1/2})=\tfrac{1}{2}$ and $C_C(w)\to\infty$ as $w\downarrow w_{1/2}$. In the exponential pool with $\beta_C>0$ and $p_0>\tfrac{1}{2}>p_\infty$, $w_{1/2}=\omega_C\ln\frac{p_0-p_\infty}{1/2-p_\infty}$.
    \item \emph{General benchmark and realized cliff.} For any $X>0$, either $p_C(X)<\tfrac{1}{2}$ with $a\,k^*(p_C(X),\delta)+\delta D>X$, or $p_C(X)\ge\tfrac{1}{2}$ with $a+\delta D>0$, implies $M_C>X$. At $X=w_0$, realized dates satisfy $t_Z^{C+}<t_W^{C+}$ when $c_0>w_0$; a closed-form sufficient test is $p=p_C(w_0)<\tfrac{1}{2}$ and $a\frac{2p(1-p)\ln(1/(4\delta))}{(1-2p)^2}+\delta D>w_0$.
    \item \emph{Boundary cases.} If $a=0$ and $p_0<\tfrac{1}{2}$, then $M_C=\delta D$ (at $w=0$); if $p_C(\eta)\ge\tfrac{1}{2}$ for some $\eta>0$, then $M_C\ge w_{1/2}\ge\eta>0$ even at $a=D=0$.
  \end{enumerate}
  \item \textup{(Comparative statics.)} In~(c1), for $1<\mu_{Z,C}<\infty$, $\partial(t_{Z,E}-t_{Z,C})/\partial g_C=-\ln\mu_{Z,C}/g_C^2<0$, changing sign at $g_C=g_E\ln\mu_{Z,C}/\ln\mu_{Z,E}$ ($1<\mu_{Z,E}<\infty$). In~(c2), feasibility at market wage yields $\mu_{Z,E}\le 1+\tau_E$.
\end{enumerate}

\paragraph*{Complement to Corollary~\ref{cor:dates}.}
On realized dates, $t_M^+(w)\le t_Z^+$ always holds, and $t_Z^+<t_W^+(w)$ iff $M_{\min}>w$ when $c_0>w$. If $c_0\le\min\{w,M_{\min}\}$, then $t_Z^+=t_W^+(w)=0$; if $M_{\min}<c_0\le w$ (as in Fiduciary advisory Row~8 of Table~\ref{tab:sectors}, where scenario proxy $\widehat{M}=\$1.72<c_0=\$18.75\le w=\$50.51$), then $t_W^+(w)=0$ while $t_Z^+=\frac{1}{g}\ln(c_0/M_{\min})>0$.

\begin{appprop}[Exact test for a positive Malice Floor]\label{prop:a4}
Under Assumptions~\ref{ass:malice} and~\ref{ass:checking}:
\begin{enumerate}
  \item \textup{(Necessary and sufficient criterion.)} $M_{\min}>0$ iff $C_H(0)>0$ and $\liminf_{w\downarrow 0}C_H(w)>0$.
  \item \textup{(Sufficient condition.)} Immediate from Theorem~\ref{thm:cliff}(a) under $p_0>0$ and~(F).
  \item \textup{(Two-type pool.)} If $b\in\{0,\infty\}$, then $p_d(w)\equiv p_0$ for all $d$ and $M_{\min}=C_H(0)=\varphi(p_0)$, so $M_{\min}>0$ iff $\varphi(p_0)>0$ (under Crowd($\delta$) alone with $p_0\ge\tfrac{1}{2}$, $\varphi(p_0)=M_{\min}=\infty$ even at $a=0$).
  \item \textup{(Vanishing boundaries.)} $M_{\min}=0$ if $p_0=0$ or $D=0$ with Trust available, or if $a=0$, $p_0<1$, and Audit-unpaid is available.
  \item \textup{(Condition~(F) is not necessary.)} A positive floor can occur when $\varphi\equiv 0$ on feasible shares, either via infeasibility near $w=0$ (Theorem~\ref{thm:cliff}(b4)) or via redundancy diverging at least as fast as $1/w$: for Crowd($\delta$) alone with $a=D=0$ and $p_C(w)=\tfrac{1}{2}e^{-w}$, $\varphi(p)=0$ for $p<\tfrac{1}{2}$ and $w_{1/2}=0$, yet $C_C(w)\ge\frac{\ln(1/(4\delta))}{2e\,w}$ on $(0,1]$ and $M_C\ge\min\bigl\{1,\frac{\ln(1/(4\delta))}{2e}\bigr\}>0$ ($M_C=\ln 10\approx 2.30$ at $\delta=0.05$).
  \item \textup{(Critical wage response.)} Suppose Crowd($\delta$) is the only design, $a=D=0$, $\delta\in(0,1/4)$ is fixed, and $p_C(0)=1/2$. Write $\varepsilon(w)=1-2p_C(w)$ and suppose $\varepsilon(w)>0$ for all sufficiently small $w>0$, with $\varepsilon(w)\to0$ as $w\downarrow0$. Then
  \[
    M_C>0 \quad\Longleftrightarrow\quad
    \limsup_{w\downarrow0}\frac{\varepsilon(w)}{\sqrt{w}}<\infty.
  \]
  In particular, if $\varepsilon(w)\sim c_\varepsilon w^\nu$ with $c_\varepsilon,\nu>0$, then
  \[
    C_C(w)\sim \frac{z_\delta^2}{c_\varepsilon^2}w^{1-2\nu},
    \qquad z_\delta=\Phi^{-1}(1-\delta).
  \]
  Thus $M_C=0$ for $\nu<1/2$ and $M_C>0$ for $\nu\ge1/2$. At $\nu=1/2$, the limiting bill $z_\delta^2/c_\varepsilon^2$ bounds the global floor from above, since a higher wage can cost less.
\end{enumerate}
\end{appprop}

\subsection{Complements to Theorem 3 and Proposition A5}\label{app:thm3}

Under Assumption~\ref{ass:platforms}, with cutoff $n^\dagger=\min\{n\in\{0,\dots,N-1\}:\pi_n\ge p_c\}$ ($n^\dagger=N$ if none), survivor costs $K_n=K(\pi_n)$ satisfy
\begin{equation}\label{eq:app_kn_chain}
K_0\le K_1\le\dots\le K_{N-1},\qquad K_n<\infty\ \Longleftrightarrow\ n<n^\dagger,
\end{equation}
strictly increasing among finite terms when $K$ is strictly increasing on $[0,p_c)$ \citep{akerlof1970market}.

\paragraph*{Complement to Theorem~\ref{thm:contagion}.}
In~(b), strict dominance of Robot for $c_R<K_0$ rules out mixed equilibria as well. In~(d) at $K_1=\infty$, no Nash equilibrium has either platform mixing, Robot is the strict best response to any rival placing positive probability on Robot, and all-Robot is trembling-hand perfect whereas all-Human is not. In~(e), realized tipping entry is $t^+(K_{N-1})$, and for finite $K_0$, cross-platform migration advances extinction by up to $\frac{1}{g}\ln(K_{N-1}/K_0)$ (or to any date when $K_{N-1}=\infty$) compared with an isolated platform frozen at $\alpha$.

\begin{appprop}[Mixed equilibria for general $N$]\label{prop:a5}
In a symmetric mixed profile where each of $N\ge 2$ platforms plays Human with probability $\sigma\in[0,1]$, expected Human cost is $\Phi(\sigma)=\mathbb{E}[K_X]$ with $X\sim\mathrm{Bin}(N-1,1-\sigma)$.
\begin{enumerate}
  \item If $K_0<K_{N-1}<\infty$, then $\Phi$ is a continuous polynomial strictly decreasing from $\Phi(0)=K_{N-1}$ to $\Phi(1)=K_0$. Each $c_R\in(K_0,K_{N-1})$ has a unique symmetric mixed equilibrium $\sigma^*\in(0,1)$ solving $\Phi(\sigma^*)=c_R$, yielding ex-post partial automation with probability $1-(\sigma^*)^N-(1-\sigma^*)^N$ (at $N=3$, $K=(15.17,18.13,24.67)$, $c_R=20$: $\sigma^*=0.4011$, $72.1\%$). If $K_0=K_{N-1}<\infty$, mixing is an equilibrium only at $c_R=K_0$.
  \item If $K_{N-1}=\infty$, then $\Phi(\sigma)=\infty$ for all $\sigma\in[0,1)$; only pure symmetric equilibria exist, Robot is the strict best response to every completely mixed rival profile, and all-Human is not trembling-hand perfect.
\end{enumerate}
\end{appprop}

\paragraph*{Remark A5.1 (Integer panels).}
Under exact step sizing $K(\pi)=k^*(\pi,\delta)(w+a)+\delta D$, $K_n$ can exhibit flat plateaus. In Example~C ($w=1,a=0.2,\delta=0.05,D=10,\alpha=0.15,\phi=0$) at $N=5$, $\pi=(0.150,0.181,0.227,0.306,0.469)$ yields $k^*=(5,5,9,17,691)$ and $K=(6.5,6.5,11.3,20.9,829.7)$: since $K_0=K_1=6.5$, one defection does not cascade, two committed defections cascade for $c_R<11.3$, and $n=1$ is a knife-edge equilibrium only at $c_R=6.5$. At $N=2$, exact sizing yields $K=(6.5,13.7)$, $\sigma^*(10)=0.514$, risk-dominance cutoff $10.1$, and window $\log_2(13.7/6.5)=1.08$ halvings.

\paragraph*{Remark A5.2 (Platforms that differ).}
With heterogeneous schedules $K^{(i)}(\pi)$ ($i\in\{1,2\}$), (platform~1 Robot, platform~2 Human) is a strict Nash equilibrium iff $K^{(2)}(\pi_1)<c_R<K^{(1)}(\pi_0)$ (in Example~C with $a^{(1)}=2.0$, $a^{(2)}=0.05$ under Hoeffding sizing: $(28.00,37.18)$). When $K^{(2)}(\pi_1)\ge K^{(1)}(\pi_0)$, no asymmetric strict equilibrium exists, and exit by the higher-cost platform triggers immediate contagion for $c_R<K^{(2)}(\pi_1)$.

\paragraph*{Remark A5.3 (Wages held fixed).}
Theorem~\ref{thm:contagion} holds $w$ fixed. For $\phi>0$, honest supply per surviving platform equals $\frac{1-\alpha}{N}\bigl(1+\frac{\phi n}{N-n}\bigr)$ and rises with $n$; if endogenous wage cuts lowered $K_n$ more than the jump in $\pi_n$, stable interior configurations could emerge (see Section~\ref{subsec:limits}).

\subsection{Complements to Proposition 1 (Synthetic Crowdsourcing Paradox)}\label{app:synthetic}

In the model of Section~\ref{sec:spiral} \citep{gilardi2023chatgpt,veselovsky2023artificial,veselovsky2025prevalence,zhang2024generative}, each synthetic worker submits $Y_j=G_j(A_j)$, where garbling channel $G_j$ is conditionally independent of $y$ given $A_j$ ($G_j=\mathrm{id}$ for ungarbled pasting), and per-period participation requires $w\ge c_{\rm bot}+u_0$ (exact for $\rho=0$ where expected synthetic pay is $(1-q_B)w\le w$, and imposed per period in stationary repeated contracts).

\paragraph*{Complement to Proposition~\ref{prop:synthetic}.}
\begin{enumerate}[label=(\alph*)]
  \item When $q_B=0$, $s=\Pr(e_i>c_{\rm bot})\to 1$ as $c_{\rm bot}\downarrow 0$; when $q_B(1+\rho)=\beta_d$, total non-compliance simplifies to $p_d(w,t)=\Pr(\max\{b_i,e_i-c_{\rm bot}(t)\}>\beta_d w)$.
  \item At $s=1$, crowd cost $k(c_{\rm bot}+u_0+a)$ strictly exceeds direct API cost $k c_{\rm AI}$ when $a>0$, $u_0>0$, or $c_{\rm bot}>c_{\rm AI}$.
  \item Under ungarbled deterministic pasting of $A$ with independent synthetic probability $s$ on odd panel $k=2m+1$, the majority-vote increment satisfies
  \begin{equation}\label{eq:app_pk_increment}
  P_{k+2}(s)-P_k(s)=\binom{k}{m}\bigl(s(1-s)\bigr)^{m+1}(2s-1).
  \end{equation}
  Five clauses complete the Part~(c) taxonomy:
  \begin{enumerate}[label=(c\arabic*)]
    \item Extending Proposition~\ref{prop:synthetic}(c), majority error $(1-\eta_B)P_k(s)$ strictly increases in odd $k$ for $s\in(\tfrac{1}{2},1)$, stays constant at $\tfrac{1}{2}(1-\eta_B)$ when $s=\tfrac{1}{2}$, and decreases to $0$ when $s<\tfrac{1}{2}$.
    \item For $s\in(\tfrac{1}{2},1)$ under majority voting, targets $\delta<s(1-\eta_B)$ are infeasible at every $k$; targets $\delta\in[s(1-\eta_B),1-\eta_B)$ hold iff odd $k\le\bar{k}(\delta)=\max\{k\text{ odd}:(1-\eta_B)P_k(s)\le\delta\}<\infty$; and targets $\delta\ge 1-\eta_B$ hold for all $k$.
    \item For $s\in(\tfrac{1}{2},1)$ at $\epsilon_H=0$, the Bayes-optimal rule outputs the unanimous label on unanimous panels and the minority label on split panels, achieving error $(1-\eta_B)\bigl[s^k+\Pr(1\le\mathrm{Bin}(k,s)\le m)\bigr]\to 0$ as $k\to\infty$.
    \item At $s=1$ without garbling, every decision rule has error at least $1-\eta_B$ for all $k$.
    \item Under conditionally independent synthetic errors given $y$, each vote errs independently with probability $p_e=s(1-\eta_B)<\tfrac{1}{2}$, so majority error vanishes with $k^*=\Theta\bigl(\ln(1/\delta)/(1-2s(1-\eta_B))^2\bigr)$ for $s\in(0,1]$ ($k^*=1$ at $s=0$) by Lemma~\ref{lem:condorcet}.
  \end{enumerate}
\end{enumerate}

For the Section~\ref{sec:spiral} benchmark ($s=0.6,\eta_B=0.8$), the noise-free minority-on-split rule in~(c3) reaches $0.00418$ at $k=101$ strictly because $\epsilon_H=0$. Under any positive honest error $\epsilon_H>0$, isolated honest slips trigger split panels that invert the output toward the bot's mistake, reaching $27.0\%$ error ($0.2697$ exact) at $k=101$ when $\epsilon_H=1\%$. By contrast, under any honest error rate $\epsilon_H\in[0,1)$, majority-vote error still fails to vanish as $k\to\infty$, converging to $1-\eta_B>0$; for every $\epsilon_H\in[0,\tfrac{1}{2})$, majority-vote error rises strictly for all sufficiently large odd $k$, even when small panels briefly reduce honest noise.

\subsection{Complements to Proposition 2 (Collateralized Employment and Honesty Bonds)}\label{app:bond}

In the single-submission audit contract $(w,B,q)$ of Section~\ref{subsec:contagion} \citep{becker1974law,lazear1981agency,dickens1989employee}, audited cheaters forfeit $w$, $\rho w$, and $B$ and the task is reassigned, while unaudited units are delivered (incurring $D$ if bad). Thus a solvent worker is honest iff $b\le q[(1+\rho)w+B]$; write $\hat{b}=\operatorname{ess\,sup}\{b:b<\infty\}$.

\paragraph*{Complement to Proposition~\ref{prop:bond}.}
\begin{enumerate}[label=(\alph*)]
  \item \textup{(General minimum collateral.)} For $p_\infty=0$, $0<\hat{b}<\infty$, and $c_R>w_P$, full honesty ($q[(1+\rho)w+B]\ge\hat{b}$) costs $w+qa$, and the minimum escrowed bond matching $c_R$ is
  \begin{equation}\label{eq:app_bstar_general}
  B^*(c_R)=\min_{w\in[w_P,c_R)}\Bigl[\hat{b}\max\Bigl\{1,\frac{a}{c_R-w}\Bigr\}-(1+\rho)w\Bigr]^+,
  \end{equation}
  where $[x]^+=\max\{0,x\}$. A minimizer is $w^\circ=\max\bigl\{w_P,c_R-\sqrt{a\hat{b}/(1+\rho)}\bigr\}$ when $\hat{b}<(1+\rho)a$, and $w^\circ=\max\{w_P,c_R-a\}$ otherwise. In the deep-cliff setting ($w_P=0$, $c_R\le\min\bigl\{a,\sqrt{a\hat{b}/(1+\rho)}\bigr\}$), $w^\circ=0$, $q=c_R/a$, and
  \begin{equation}\label{eq:app_bstar_deep}
  B^*(c_R)=\frac{a\hat{b}}{c_R}.
  \end{equation}
  If $\hat{b}=0$, then $B^*(c_R)=0$.
  \item \textup{(Unlimited liability.)} Full-honesty contracts survive for every $c_R>w_P$ only when $L=\infty$.
  \item \textup{(Renewal cost and no-harvesting rules.)} Under judgment-proof share $p_\infty>0$, impose either \textup{(H1)} forfeited bonds are burned or transferred to a third party rather than counted as firm revenue, or \textup{(H2)} all non-judgment-proof workers ($b<\infty$) are deterred. At active cheating share $p\ge p_\infty$, expected unit cost is
  \begin{equation}\label{eq:app_bond_recursion}
  C=w+\frac{qa+(1-q)pD}{1-qp}\qquad (C=\infty\text{ if }qp=1),
  \end{equation}
  satisfying the universal floor
  \begin{equation}\label{eq:app_bond_floor}
  C\ge w_P+\min\{a,p_\infty D\}.
  \end{equation}
\end{enumerate}

Multi-submission majority panels sit outside this class (governed by Theorem~\ref{thm:cliff}(b)). Dropping both~(H1) and~(H2) permits bond harvesting: at $p_\infty=0.5,p_0=1.0$ (deterrable share $0.5$ with $b=200$), $D=100$, and $a=10$, the contract $(w,q,B)=(0,0.5,390)$ yields net cost $-85$ when confiscated bonds count as revenue, versus $110\ge 10$ under~(H1).

\subsection{Complements to Proposition 3 (Centralized Vendor Malice vs.\ Distributed Worker Malice)}\label{app:centralized}

In Section~\ref{subsec:contagion}'s task-allocation problem \citep{weston2024crowdstrike,metr2025reward,elish2019moral}, the principal faces damage-inclusive expected per-task costs $c_R < C_H$ and chooses robot share $x\in[0,1]$ (retaining human-in-the-loop share $1-x$) to minimize $\mathbb{E}[\text{total cost}]+\frac{\gamma}{2}\mathrm{Var}[\text{total cost}]$ (optimal integer allocation lies within one task of $Tx^*$). Define the variance-gap thresholds
\begin{equation}\label{eq:app_deltas}
\Delta^*=\sigma_R^2\bigl(1+(T-1)\rho_R\bigr)-\sigma_H^2,\qquad \Delta_{\rm HITL}=\sigma_R^2\bigl(1+(2T-1)\rho_R\bigr)-\sigma_H^2=\Delta^*+T\rho_R\sigma_R^2.
\end{equation}

\paragraph*{Complement to Proposition~\ref{prop:centralized}.}
For $c_R<C_H$ and $\rho_R\in(0,1]$, Parts~(a)--(d) expand Section~\ref{subsec:contagion} (which combines (a)--(c) into Part~(a) and states (d) as Part~(b)):
\begin{enumerate}[label=(\alph*)]
  \item \textup{(All-robot vs.\ all-human.)} $x=1$ beats $x=0$ iff $\frac{\gamma}{2}\Delta^*<C_H-c_R$: for all $\gamma\ge 0$ when $\Delta^*\le 0$, and iff $\gamma<\gamma^*=\frac{2(C_H-c_R)}{\Delta^*}$ when $\Delta^*>0$.
  \item \textup{(Optimal HITL share and cap.)} If $\gamma\sigma_R^2=0$, $x^*=1$; otherwise,
  \begin{equation}\label{eq:app_xstar}
  x^*=\operatorname{clip}_{[0,1]}\left(\frac{C_H-c_R-\frac{\gamma}{2}\bigl(\sigma_R^2(1-\rho_R)-\sigma_H^2\bigr)}{\gamma T\sigma_R^2\rho_R}\right).
  \end{equation}
  When $\Delta_{\rm HITL}\le 0$, $x^*=1$ for all $\gamma\ge 0$; when $\Delta_{\rm HITL}>0$, humans are retained ($x^*<1$) iff $\gamma>\gamma_{\rm HITL}=\frac{2(C_H-c_R)}{\Delta_{\rm HITL}}>0$. Thus $0<\gamma_{\rm HITL}<\gamma^*$ when $\Delta^*>0$, while $\gamma^*=\infty$ with finite $\gamma_{\rm HITL}$ when $\Delta^*\le 0<\Delta_{\rm HITL}$. Single-vendor volume satisfies the scale-free cap
  \begin{equation}\label{eq:app_task_cap}
  Tx^*\le\frac{\bigl[C_H-c_R-\frac{\gamma}{2}\bigl(\sigma_R^2(1-\rho_R)-\sigma_H^2\bigr)\bigr]^+}{\gamma\sigma_R^2\rho_R}.
  \end{equation}
  \item \textup{(Vendor plurality.)} Splitting $n_R$ tasks equally across $V$ independent vendors ($n_R/V\in\mathbb{N}$) yields variance $n_R\sigma_R^2(1-\rho_R)+n_R^2\sigma_R^2\rho_R/V$ (so $\mathrm{Var}(\bar{L}_T^R)=\sigma_R^2(\frac{\rho_R}{V}+\frac{1-\rho_R}{T})\to\sigma_R^2\rho_R/V$), replacing $\rho_R$ with $\rho_R/V$ in the quadratic term and multiplying~\eqref{eq:app_task_cap} by $V$.
  \item \textup{(Systemic tail risk.)} Under a common outage of probability $\psi\in(0,1)$, any tail-averse principal with confidence level $\zeta\ge 1-\psi$ prices single-vendor robots at the full disaster loss $D$ per task.
\end{enumerate}

\begin{figure}[ht!]
  \centering
  \includegraphics[width=\linewidth]{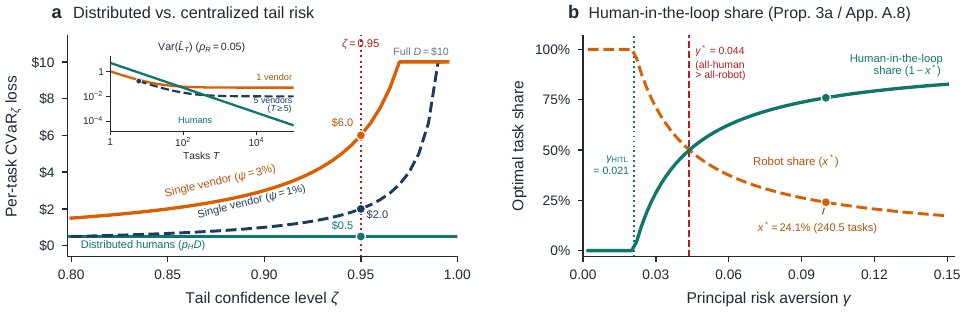}
  \caption{\textbf{Correlated machine bugs cap single-vendor automation.} Illustrative per-task tail risk and optimal human-in-the-loop (HITL) retention in Example~E across 1,000 tasks. (a)~Conditional Value-at-Risk of per-task loss for a single robot vendor under 1\% and 3\% systemic outage rates compared with independent human workers, with mean per-task loss variance $\mathrm{Var}(\bar{L}_T)$ by vendor count shown in the inset. (b)~Optimal robot task share and HITL task share as principal risk aversion increases.}
  \label{fig:centralized}
\end{figure}

Figure~\ref{fig:centralized} plots Proposition~\ref{prop:centralized} on Illustrative Example~E ($T=1{,}000$, $D=\$10$, $p_H=0.05$, $p_R=0.01$, $\rho_R=0.05$, $C_H=\$2$, $c_R=\$1$). In Panel~(a), human $\mathrm{CVaR}_\zeta$ converges to $p_H D=\$0.50$, whereas a single vendor with $\psi=3\%$ reaches $\mathrm{CVaR}_{0.95}=\$6.00$ and hits $\$10$ for $\zeta\ge 0.97$ (inset: five vendors cut $\sigma_R^2\rho_R/V$ fivefold). In Panel~(b), humans re-enter above $\gamma_{\rm HITL}=0.021$, all-human outperforms all-robot above $\gamma^*=0.044$, and at $\gamma=0.10$ the vendor is capped at $240.5$ tasks ($24.1\%$).

%% file: app_b_proofs.tex
\section{Proofs}\label{app:proofs}

\providecommand{\qedherebox}{\unskip\nobreak\hfill\penalty50\hskip1em\null\nobreak\hfill$\square$}

This appendix gives complete, self-contained proofs of Lemmas~\ref{lem:malice}--\ref{lem:contagion}, Theorems~\ref{thm:parity}--\ref{thm:contagion}, Corollary~\ref{cor:dates}, Propositions~\ref{prop:synthetic}--\ref{prop:centralized}, Propositions~\ref{prop:a1}--\ref{prop:a5}, and Remarks~A5.1 and~A5.2.

\subsection{Proof of Lemma 1}\label{app:b1}

\noindent\textbf{Proof of Lemma~\ref{lem:malice}.}
Fix verification design $d$ with detection probability $q_d\in[0,1]$, wage-withholding indicator $\kappa_d\in\{0,1\}$, and continuation-rent multiplier $\rho\ge 0$, so $\beta_d=q_d(\kappa_d+\rho)\in[0,\bar{\beta}]$. An honest worker receives current wage $w$ plus continuation value $\rho w$, for total payoff $(1+\rho)w$. A worker with private gain $b\in[0,\infty]$ who cheats obtains $b$, retains the current wage with probability $1-q_d\kappa_d$, and retains the continuation rent with probability $1-q_d$. The expected payoff is
\[
b+(1-q_d\kappa_d)w+(1-q_d)\rho w=(1+\rho)w+b-q_d(\kappa_d+\rho)w=(1+\rho)w+b-\beta_d w.
\]
Under tie-breaking in favor of honesty, cheating strictly dominates honesty if and only if $b>\beta_d w$. Integrating over the population distribution of $b$ gives $p_d(w)=\Pr(b>\beta_d w)=S(\beta_d w)$.

If $\beta_d=0$, then $p_d(w)=S(0)=\Pr(b>0)=p_0$ for all $w\ge 0$. Suppose $\beta_d>0$. For $0\le w_1\le w_2$, the event inclusion $\{b>\beta_d w_2\}\subseteq\{b>\beta_d w_1\}$ implies $p_d(w_2)\le p_d(w_1)$, so $p_d$ is non-increasing. For any decreasing sequence $w_n\downarrow w\ge 0$, the events $E_n=\{b>\beta_d w_n\}$ increase to $\bigcup_{n=1}^\infty E_n=\{b>\beta_d w\}$, so continuity of probability from below yields $\lim_{n\to\infty}p_d(w_n)=p_d(w)$, establishing right-continuity on $[0,\infty)$ and $\lim_{w\downarrow 0}p_d(w)=p_d(0)=p_0$. For any increasing sequence $w_n\uparrow\infty$, the events $F_n=\{b>\beta_d w_n\}$ decrease to $\bigcap_{n=1}^\infty F_n=\{b=\infty\}$, so continuity of probability from above yields $\lim_{w\to\infty}p_d(w)=\Pr(b=\infty)=p_\infty$. Because $\beta_d\le\bar{\beta}$ and $S$ is non-increasing, $p_d(w)=S(\beta_d w)\ge S(\bar{\beta}w)=p_{\min}(w)$ for all $w\ge 0$, and right-continuity of $S$ at $0$ gives $\lim_{w\downarrow 0}p_{\min}(w)=p_0$.

In the canonical exponential-gain pool, for every $x\ge 0$,
\[
S(x)=\Pr(b=\infty)+\Pr(0<b<\infty)\Pr\bigl(\mathrm{Exp}(1/\bar{b})>x\bigr)=p_\infty+(p_0-p_\infty)e^{-x/\bar{b}}.
\]
Substituting $x=\beta_d w$ gives $p_d(w)=p_\infty+(p_0-p_\infty)e^{-w/\omega_d}$ with $\omega_d=\bar{b}/\beta_d$. For $\beta_d>0$ and $\bar{p}\in(p_\infty,p_0)$, solving $p_\infty+(p_0-p_\infty)e^{-w/\omega_d}=\bar{p}$ gives $e^{-w/\omega_d}=\frac{\bar{p}-p_\infty}{p_0-p_\infty}\in(0,1)$, or $w=\omega_d\ln\frac{p_0-p_\infty}{\bar{p}-p_\infty}$.\qedherebox

\subsection{Proof of Lemma 2}\label{app:b2}

\noindent\textbf{Proof of Lemma~\ref{lem:condorcet}.}
Let $y\in\{0,1\}$ denote the true label and let $X=\sum_{j=1}^k\mathbf{1}\{V_j\neq y\}$ count incorrect votes among the $k$ panelists. When $p\in[0,\tfrac{1}{2})$ and an adversarial voter flips label $y$ with conditional probability $q_{y,j}\in[0,1]$, each wrong-vote indicator is stochastically dominated by $\mathrm{Bern}(p)$, so deterministic flipping ($q_{y,j}\equiv 1$, yielding $X\sim\mathrm{Bin}(k,p)$ under both labels) maximizes majority-vote error while supplying a valid worst-case distribution for minimax lower bounds. Write $\varepsilon=1-2p\in(0,1]$.

\emph{Part~1 (Upper bound and $p=0$).} At $p=0$, $X=0$ almost surely for $k=1$, so a single vote has zero error and $k^*(0,\delta)=1$. For $p\in(0,\tfrac{1}{2})$ and odd $k=2m+1$, majority voting errs if and only if $X\ge m+1=\frac{k+1}{2}$, which implies
\[
\frac{X}{k}-p\ge\frac{k+1}{2k}-p>\frac{1}{2}-p=\frac{\varepsilon}{2}.
\]
By Hoeffding's inequality for $k$ independent $[0,1]$-valued Bernoulli variables,
\[
\Pr\Bigl(X\ge\frac{k+1}{2}\Bigr)\le\Pr\Bigl(\frac{X}{k}-p\ge\frac{\varepsilon}{2}\Bigr)\le\exp\Bigl(-2k\Bigl(\frac{\varepsilon}{2}\Bigr)^2\Bigr)=e^{-k\varepsilon^2/2}.
\]
Setting $e^{-k\varepsilon^2/2}\le\delta$ is equivalent to $k\ge\frac{2\ln(1/\delta)}{\varepsilon^2}$. Because any real interval $[z,z+2]$ with $z>0$ contains at least one odd integer, the smallest odd integer at least $\frac{2\ln(1/\delta)}{\varepsilon^2}$ is at most $\frac{2\ln(1/\delta)}{\varepsilon^2}+2$.

\emph{Part~2 (Bretagnolle--Huber and KL lower bounds).} Fix $p\in(0,\tfrac{1}{2})$, so $\varepsilon\in(0,1)$, $1-p=\frac{1+\varepsilon}{2}$, and $p=\frac{1-\varepsilon}{2}$. Let $P_1$ and $P_0$ denote the distributions of the vote vector $V=(V_1,\dots,V_k)\in\{0,1\}^k$ under true labels $y=1$ and $y=0$. Under $P_1$, $V_j\sim\mathrm{Bern}(1-p)$ i.i.d.; under $P_0$, $V_j\sim\mathrm{Bern}(p)$ i.i.d. The single-vote Kullback--Leibler divergence is
\[
\mathrm{KL}\bigl(\mathrm{Bern}(1-p)\,\|\,\mathrm{Bern}(p)\bigr)=(1-p)\ln\frac{1-p}{p}+p\ln\frac{p}{1-p}=(1-2p)\ln\frac{1-p}{p}=\varepsilon\ln\frac{1+\varepsilon}{1-\varepsilon}<\infty.
\]
Any randomized decision rule is a measurable function of $(V,U)$ where $U\sim\mathrm{Unif}[0,1]$ is independent of $V$. On the product space $\{0,1\}^k\times[0,1]$, additivity of Kullback--Leibler divergence over independent coordinates gives
\[
\mathrm{KL}\bigl(P_1\otimes\mathrm{Unif}\,\|\,P_0\otimes\mathrm{Unif}\bigr)=k\,\mathrm{KL}\bigl(\mathrm{Bern}(1-p)\,\|\,\mathrm{Bern}(p)\bigr)+0=k\varepsilon\ln\frac{1+\varepsilon}{1-\varepsilon}.
\]
Let $A\subseteq\{0,1\}^k\times[0,1]$ be the measurable event on which the rule outputs label~$0$, and write $\tilde{P}_y=P_y\otimes\mathrm{Unif}$ with densities $f_1,f_0$ relative to $\nu=\tilde{P}_1+\tilde{P}_0$. On $A$, $f_1\ge\min\{f_1,f_0\}$, and on $A^c$, $f_0\ge\min\{f_1,f_0\}$, so
\[
\tilde{P}_1(A)+\tilde{P}_0(A^c)=\int_A f_1\,d\nu+\int_{A^c}f_0\,d\nu\ge\int\min\{f_1,f_0\}\,d\nu.
\]
Using $\min\{f_1,f_0\}\max\{f_1,f_0\}=f_1 f_0$, $\int\max\{f_1,f_0\}\,d\nu\le\int(f_1+f_0)\,d\nu=2$, Cauchy--Schwarz, and Jensen's inequality on $\ln$,
\[
\Bigl(\int\sqrt{f_1 f_0}\,d\nu\Bigr)^2\le\Bigl(\int\min\{f_1,f_0\}\,d\nu\Bigr)\Bigl(\int\max\{f_1,f_0\}\,d\nu\Bigr)\le 2\int\min\{f_1,f_0\}\,d\nu,
\]
and
\[
\ln\int\sqrt{f_1 f_0}\,d\nu=\ln\int f_1\sqrt{\frac{f_0}{f_1}}\,d\nu\ge\int f_1\ln\sqrt{\frac{f_0}{f_1}}\,d\nu=-\frac{1}{2}\mathrm{KL}(\tilde{P}_1\,\|\,\tilde{P}_0).
\]
Combining these two inequalities gives $\tilde{P}_1(A)+\tilde{P}_0(A^c)\ge\tfrac{1}{2}\exp(-\mathrm{KL}(\tilde{P}_1\,\|\,\tilde{P}_0))$. Because the larger of $\tilde{P}_1(A)$ and $\tilde{P}_0(A^c)$ is at least half their sum in the Bretagnolle--Huber reduction, every rule on $k$ votes incurs worst-case error at least $\tfrac{1}{4}\exp\bigl(-k\varepsilon\ln\frac{1+\varepsilon}{1-\varepsilon}\bigr)$. Requiring worst-case error at most $\delta\in(0,\tfrac{1}{4})$ forces $k\varepsilon\ln\frac{1+\varepsilon}{1-\varepsilon}\ge\ln\frac{1}{4\delta}>0$. Expanding $\ln\frac{1+\varepsilon}{1-\varepsilon}$ in power series on $\varepsilon\in(0,1)$,
\[
\varepsilon\ln\frac{1+\varepsilon}{1-\varepsilon}=2\sum_{j=0}^\infty\frac{\varepsilon^{2j+2}}{2j+1}\le 2\sum_{j=0}^\infty\varepsilon^{2j+2}=\frac{2\varepsilon^2}{1-\varepsilon^2}.
\]
Because $1-\varepsilon^2=1-(1-2p)^2=4p(1-p)$, dividing $\ln\frac{1}{4\delta}$ by $\frac{2\varepsilon^2}{1-\varepsilon^2}$ gives~\eqref{eq:app_kstar_lower}.

\emph{Part~3 (Minimax optimality, monotonicity, and asymptotics).} Fix $p\in(0,\tfrac{1}{2})$.
\emph{Optimality and even panels:} Under an equal prior $\Pr(y=1)=\Pr(y=0)=\tfrac{1}{2}$, a vote realization with $X'$ zeros and $k-X'$ ones has likelihood ratio
\[
\frac{P_1(V)}{P_0(V)}=\frac{(1-p)^{k-X'}p^{X'}}{p^{k-X'}(1-p)^{X'}}=\Bigl(\frac{1-p}{p}\Bigr)^{k-2X'}.
\]
Because $\frac{1-p}{p}>1$, the Bayes rule minimizing average error outputs~$1$ when $X'<k/2$, outputs~$0$ when $X'>k/2$, and breaks ties arbitrarily when $X'=k/2$. Fair coin tie-breaking makes the conditional errors under $y=1$ and $y=0$ equal; a Bayes rule under a uniform prior with equalized conditional risks is minimax optimal across all randomized rules. Now let $k=2m$ be even, and let $U\sim\mathrm{Bin}(2m-1,p)$ count wrong votes among the first $2m-1$ panelists. Under fair tie-breaking, an even panel of $2m$ errs if $U\ge m+1$, if $U=m$ and the $2m$-th vote is wrong (probability $p$), if $U=m$, the $2m$-th vote is right (probability $1-p$) and the tie-break coin loses (probability $\tfrac{1}{2}$), or if $U=m-1$, the $2m$-th vote is wrong (probability $p$) and the coin loses (probability $\tfrac{1}{2}$):
\[
\mathrm{err}(2m)=\Pr(U\ge m+1)+\Bigl(p+\frac{1-p}{2}\Bigr)\Pr(U=m)+\frac{p}{2}\Pr(U=m-1).
\]
Meanwhile $\mathrm{err}(2m-1)=\Pr(U\ge m+1)+\Pr(U=m)$, so
\[
\mathrm{err}(2m)-\mathrm{err}(2m-1)=\frac{1}{2}\bigl[p\Pr(U=m-1)-(1-p)\Pr(U=m)\bigr].
\]
Using $\binom{2m-1}{m-1}=\binom{2m-1}{m}$, we have
\[
p\Pr(U=m-1)=\binom{2m-1}{m-1}p^m(1-p)^m=\binom{2m-1}{m}p^m(1-p)^m=(1-p)\Pr(U=m),
\]
so $\mathrm{err}(2m)=\mathrm{err}(2m-1)$ identically without division by $p$ or $1-p$. Hence an even panel never improves on the preceding odd panel, and $k^*(p,\delta)$ is always odd.

\emph{Monotonicity:} Coupling $U_1,\dots,U_k\stackrel{\rm i.i.d.}{\sim}\mathrm{Unif}[0,1]$ via $W_j(p)=\mathbf{1}\{U_j\le p\}$ gives $\sum_{j=1}^k W_j(p_1)\le\sum_{j=1}^k W_j(p_2)$ pointwise whenever $0\le p_1\le p_2<\tfrac{1}{2}$, so $\mathrm{err}_k(p_1)\le\mathrm{err}_k(p_2)$ for every odd $k$, whence $k^*(p_1,\delta)\le k^*(p_2,\delta)$.

\emph{Small-$\delta$ KL limit:} Fix $p\in(0,\tfrac{1}{2})$ and let $k=2m-1$ be odd. For $\lambda=\ln\frac{1-p}{p}>0$, we have $e^{-\lambda/2}=\sqrt{\frac{p}{1-p}}$ and $pe^\lambda+1-p=2(1-p)$, so Markov's inequality on $e^{\lambda X}$ gives
\[
\mathrm{err}(k)=\Pr(X\ge k/2)\le e^{-\lambda k/2}\bigl(pe^\lambda+1-p\bigr)^k=\bigl(2\sqrt{p(1-p)}\bigr)^k=e^{-k\mathcal{K}},
\]
where $\mathcal{K}=-\tfrac{1}{2}\ln(4p(1-p))=-\tfrac{1}{2}\ln(1-\varepsilon^2)=\mathrm{KL}(\tfrac{1}{2}\,\|\,p)>0$. Thus $k^*(p,\delta)\le\frac{\ln(1/\delta)}{\mathcal{K}}+2$. Conversely, for $k=2m-1$ (so $m=\frac{k+1}{2}$ and $k-m=\frac{k-1}{2}$),
\[
\mathrm{err}(k)\ge\Pr(X=m)=\binom{k}{m}p^{(k+1)/2}(1-p)^{(k-1)/2}.
\]
Because $\binom{k}{m}=\binom{k}{k-m}$ is the largest among the $k+1$ binomial coefficients summing to $2^k$, $\binom{k}{m}\ge\frac{2^k}{k+1}$, and therefore
\[
\mathrm{err}(k)\ge\frac{2^k}{k+1}\bigl(p(1-p)\bigr)^{k/2}\sqrt{\frac{p}{1-p}}=\frac{1}{k+1}\sqrt{\frac{p}{1-p}}\,e^{-k\mathcal{K}}.
\]
Evaluating at $k=k^*(p,\delta)$ where $\mathrm{err}(k^*)\le\delta$ yields $k^*\mathcal{K}+\ln(k^*+1)+\tfrac{1}{2}\ln\frac{1-p}{p}\ge\ln\frac{1}{\delta}$. Dividing both the upper and lower bounds by $\ln(1/\delta)$ and letting $\delta\downarrow 0$ (which sends $k^*\to\infty$ while $\ln(k^*+1)/k^*\to 0$) gives $k^*(p,\delta)\mathcal{K}/\ln(1/\delta)\to 1$.

\emph{Normal limit as $p\uparrow\tfrac{1}{2}$:} Fix $\delta\in(0,\tfrac{1}{4})$. By Part~2, $k^*(p,\delta)\to\infty$ as $\varepsilon=1-2p\downarrow 0$. For odd $k$ and $p\in[\tfrac{1}{4},\tfrac{1}{2})$, majority errs if and only if $Z_k=\frac{X-kp}{\sqrt{kp(1-p)}}\ge t_k$, where
\[
t_k=\frac{\frac{k+1}{2}-kp}{\sqrt{kp(1-p)}}=\frac{1+k\varepsilon}{\sqrt{k(1-\varepsilon^2)}}.
\]
By the Berry--Esseen theorem for i.i.d.\ Bernoulli summands, writing $\bar{\Phi}(x)=1-\Phi(x)$, we have
\[
\sup_{x\in\mathbb{R}}\bigl|\Pr(Z_k\ge x)-\bar{\Phi}(x)\bigr|\le\frac{C_{\rm BE}(p^2+(1-p)^2)}{\sqrt{kp(1-p)}}\le\frac{2C_{\rm BE}}{\sqrt{3k/4}}
\]
uniformly on $p\in[\tfrac{1}{4},\tfrac{1}{2})$. For $p$ near $\tfrac{1}{2}$ where $k^*=k^*(p,\delta)\ge 3$, minimality of $k^*$ implies $\mathrm{err}(k^*)\le\delta<\mathrm{err}(k^*-2)$, so
\[
\bar{\Phi}(t_{k^*})-O\bigl((k^*)^{-1/2}\bigr)\le\delta<\bar{\Phi}(t_{k^*-2})+O\bigl((k^*)^{-1/2}\bigr).
\]
This implies $\limsup_{\varepsilon\downarrow 0}t_{k^*-2}\le z_\delta$, so $\varepsilon\sqrt{k^*}$ remains bounded as $\varepsilon\downarrow 0$. Consequently,
\[
t_{k^*}-t_{k^*-2}=\frac{1}{\sqrt{1-\varepsilon^2}}\Bigl[\varepsilon\bigl(\sqrt{k^*}-\sqrt{k^*-2}\bigr)+\frac{1}{\sqrt{k^*}}-\frac{1}{\sqrt{k^*-2}}\Bigr]\to 0
\]
as $\varepsilon\downarrow 0$ and $k^*\to\infty$. Continuity and strict monotonicity of $\bar{\Phi}$ force $t_{k^*}\to z_\delta=\Phi^{-1}(1-\delta)$. Since $1-\varepsilon^2\to 1$ and $1/\sqrt{k^*}\to 0$, $t_{k^*}=\varepsilon\sqrt{k^*}(1+o(1))+o(1)\to z_\delta$. Hence $\varepsilon^2 k^*(p,\delta)\to z_\delta^2$. Finally, because $\delta\in(0,\tfrac{1}{4})$, $z_\delta>\Phi^{-1}(3/4)>0$. Substituting $x=z_\delta+u$ ($u\ge 0$) in the Gaussian tail integral gives the strict inequality
\[
\delta=\bar{\Phi}(z_\delta)=\frac{e^{-z_\delta^2/2}}{\sqrt{2\pi}}\int_0^\infty e^{-z_\delta u-u^2/2}\,du<\frac{e^{-z_\delta^2/2}}{\sqrt{2\pi}}\int_0^\infty e^{-u^2/2}\,du=\frac{1}{2}e^{-z_\delta^2/2},
\]
because $e^{-z_\delta u}<1$ for all $u>0$. Taking logarithms yields $z_\delta^2<2\ln\frac{1}{2\delta}$.

\emph{Part~4 (Infeasibility for $p \ge \tfrac{1}{2}$).} Let $p\in[\tfrac{1}{2},1]$ and set $r=\frac{1-p}{p}\in[0,1]$. Suppose saboteurs always vote~$0$ when $y=1$, and independently vote~$1$ with probability $r$ (and~$0$ with probability $1-r$) when $y=0$. Honest workers (share $1-p$) vote $y$. Under $y=1$, each vote equals~$1$ independently with probability $1-p$; under $y=0$, each vote equals~$1$ independently with probability $0\cdot(1-p)+r\cdot p=1-p$. Hence $P_1=P_0$ identically for every $k\ge 1$. For any randomized rule with decision-0 event $A$, $\tilde{P}_1(A)+\tilde{P}_0(A^c)=\tilde{P}_1(A)+1-\tilde{P}_1(A)=1$, so $\max\{\tilde{P}_1(A),\tilde{P}_0(A^c)\}\ge\tfrac{1}{2}>\delta$, proving $k^*(p,\delta)=\infty$.\qedherebox

\subsection{Proof of Lemma 3}\label{app:b3}

\noindent\textbf{Proof of Lemma~\ref{lem:contagion}.}
Normalize total worker mass to~$1$, consisting of cheater mass $\alpha\in(0,1)$ and honest mass $1-\alpha$. Initially each of the $N$ symmetric platforms serves honest mass $(1-\alpha)/N$ and cheater mass $\alpha/N$. When $n\in\{0,\dots,N-1\}$ platforms switch to robots, the $N-n$ remaining human platforms retain their incumbent honest mass $(1-\alpha)\frac{N-n}{N}$ and absorb a fraction $\phi\in[0,1)$ of the honest mass $(1-\alpha)\frac{n}{N}$ displaced from the $n$ automated platforms, for a combined honest mass of
\[
(1-\alpha)\frac{N-n+\phi n}{N}=(1-\alpha)\frac{N-(1-\phi)n}{N}.
\]
Because cheaters have $b=\infty$ and migrate in full to platforms still hiring humans, total cheater mass across the $N-n$ surviving human platforms is $\alpha$. By symmetry, each surviving human platform receives $1/(N-n)$ of both masses, and uniform random intake gives malice share
\[
\pi_n=\frac{\alpha/(N-n)}{\alpha/(N-n)+\frac{1-\alpha}{N}\frac{N-(1-\phi)n}{N-n}}=\frac{\alpha N}{\alpha N+(1-\alpha)(N-(1-\phi)n)},
\]
which is~\eqref{eq:concentration}. At $n=0$, $\pi_0=\frac{\alpha N}{\alpha N+(1-\alpha)N}=\alpha$. Because $\alpha\in(0,1)$ and $1-\phi>0$, the term $(1-\alpha)(N-(1-\phi)n)$ strictly decreases with $n$ (and stays constant when $\phi=1$), so $\pi_n$ strictly increases in $n$. Setting $N=2$ and $n=1$ gives $\pi_1=\frac{2\alpha}{2\alpha+(1-\alpha)(1+\phi)}$.

Next, $\pi_n\ge\tfrac{1}{2}$ holds if and only if $2\alpha N\ge\alpha N+(1-\alpha)(N-(1-\phi)n)$, which rearranges to $(1-\alpha)(1-\phi)n\ge N(1-2\alpha)$, or $n\ge\hat{n}=\frac{N(1-2\alpha)}{(1-\alpha)(1-\phi)}$. For $\alpha<\tfrac{1}{2}$, at least one surviving human platform crosses $\tfrac{1}{2}$ if and only if $\hat{n}\le N-1$. Writing $A=(N-1)(1-\phi)>0$,
\[
\frac{N(1-2\alpha)}{(1-\alpha)(1-\phi)}\le N-1\iff N-2\alpha N\le A-A\alpha\iff N-A\le(2N-A)\alpha.
\]
Substituting $N-A=N-(N-1)+(N-1)\phi=1+\phi(N-1)$ and $2N-A=N+(N-A)=N+1+\phi(N-1)>0$ yields~\eqref{eq:app_forced_extinction}.\qedherebox

\subsection{Proofs of Theorem 1 and Propositions A1 to A3}\label{app:b4}

\noindent\textbf{Proof of Theorem~\ref{thm:parity}.}
\emph{Part~(a).} Fix $w>0$. If $C_H(w)=\infty$, Convention~\eqref{eq:app_signed_date} gives $t_M(w)=t(\infty)=-\infty$, while $c_R(t)<\infty=C_H(w)$ holds for all $t\in\mathbb{R}$. Now suppose $C_H(w)<\infty$. Since $C_H(w)=w+m(w)+v(w)=w(1+\tau)$ with $\tau\ge 0$, for every $c_0>0$ we have
\[
\Delta t=t_W(w)-t_M(w)=\frac{1}{g}\ln\frac{c_0}{w}-\frac{1}{g}\ln\frac{c_0}{w(1+\tau)}=\frac{1}{g}\ln(1+\tau)=h\log_2(1+\tau),
\]
using $h=\ln 2/g$ and $\ln(1+\tau)=\ln 2\cdot\log_2(1+\tau)$. Differentiating gives $\frac{\partial\Delta t}{\partial\tau}=\frac{1}{g(1+\tau)}>0$ and $\frac{\partial\Delta t}{\partial g}=-\frac{\ln(1+\tau)}{g^2}$, which is strictly negative for $\tau>0$ and zero at $\tau=0$. For realized calendar dates $t^+(X)=\max\{0,t(X)\}$, note $C_H(w)\ge w>0$:
\begin{enumerate}[label=(\roman*)]
  \item If $c_0\ge C_H(w)$, then $t_W(w)\ge t_M(w)\ge 0$, so $t_W^+(w)-t_M^+(w)=t_W(w)-t_M(w)=\Delta t$.
  \item If $w<c_0<C_H(w)$, then $t_M(w)<0<t_W(w)$, so $t_M^+(w)=0$ and $t_W^+(w)-t_M^+(w)=t_W(w)$.
  \item If $c_0\le w$, then $t_M(w)\le t_W(w)\le 0$, so $t_W^+(w)=t_M^+(w)=0$ and the realized difference is $0$.
\end{enumerate}

\emph{Part~(b).} Under Assumption~1J, $c_R(t)=c_0\prod_{i=1}^{\mathcal{N}(t)}J_i^{-1}$, where $\mathcal{N}(t)\sim\mathrm{Pois}(\lambda t)$ is independent of the i.i.d.\ sequence $(J_i)_{i\ge 1}$ with $J_i>1$ almost surely. Because $J_i^{-1}\in(0,1)$ almost surely, $\mathbb{E}[1/J]\in(0,1)$ is finite, and conditioning on $\mathcal{N}(t)$ gives
\[
\mathbb{E}[c_R(t)]=c_0\sum_{n=0}^\infty e^{-\lambda t}\frac{(\lambda t)^n}{n!}\bigl(\mathbb{E}[1/J]\bigr)^n=c_0\exp\bigl(-\lambda(1-\mathbb{E}[1/J])t\bigr)=c_0 e^{-g_J t},
\]
with $g_J=\lambda(1-\mathbb{E}[1/J])\in(0,\lambda)$. Applying Part~(a) to the expected-cost trajectory $c_0 e^{-g_J t}$ gives $\Delta t_J=\frac{\ln(1+\tau)}{g_J}$. Finally, define $\xi(x)=\ln x-(1-1/x)$ on $x\ge 1$: $\xi(1)=0$ and $\xi'(x)=\frac{1}{x}-\frac{1}{x^2}=\frac{x-1}{x^2}>0$ for all $x>1$. Since $\Pr(J>1)=1$, $1-1/J<\ln J$ holds almost surely. If $\mathbb{E}[\ln J]<\infty$, integrating preserves strict inequality, $1-\mathbb{E}[1/J]<\mathbb{E}[\ln J]$, so $g_J<\lambda\mathbb{E}[\ln J]$ and $\frac{\ln(1+\tau)}{g_J}>\frac{\ln(1+\tau)}{\lambda\mathbb{E}[\ln J]}$ whenever $\tau>0$; if $\mathbb{E}[\ln J]=\infty$, the right side vanishes while $\Delta t_J>0$ for $\tau>0$.\qedherebox

\medskip
\noindent\textbf{Proof of Proposition~\ref{prop:a1}.}
Let $\ell_i=\ln J_i>0$ almost surely, $S_0=0$, and $S_n=\sum_{i=1}^n\ell_i$. For any log-threshold $L\ge 0$, $c_R(t)=c_0 e^{-S_{\mathcal{N}(t)}}<c_0 e^{-L}$ holds if and only if $S_{\mathcal{N}(t)}>L$, which first occurs at release count $N_L=\min\{n\ge 1:S_n>L\}$. Let $(E_i)_{i\ge 1}$ denote the i.i.d.\ $\mathrm{Exp}(\lambda)$ inter-arrival times of $\mathcal{N}(t)$, independent of $(\ell_i)_{i\ge 1}$. The strict crossing time is $\mathcal{T}_L=\sum_{i=1}^{N_L}E_i=\sum_{i=1}^\infty E_i\mathbf{1}\{N_L\ge i\}$. Because $E_i\ge 0$ and $\{N_L\ge i\}=\{S_{i-1}\le L\}$ depends only on $(\ell_j)$ and is independent of $E_i$, Tonelli's theorem gives
\[
\mathbb{E}[\mathcal{T}_L]=\sum_{i=1}^\infty\mathbb{E}\bigl[E_i\mathbf{1}\{N_L\ge i\}\bigr]=\sum_{i=1}^\infty\frac{1}{\lambda}\Pr(N_L\ge i)=\frac{\mathbb{E}[N_L]}{\lambda}.
\]
Set $L_H=\ln(c_0/C_H(w))\ge 0$ and $L_W=\ln(c_0/w)=L_H+\ln(1+\tau)\ge L_H$. Since $N_{L_W}\ge N_{L_H}$ pointwise, $\mathcal{T}_{L_W}\ge\mathcal{T}_{L_H}$ path by path. In addition, $\mathbb{E}[N_L]=\sum_{n=0}^\infty\Pr(S_n\le L)=U(L)$, the renewal function, which is finite for every $L\ge 0$ because $\Pr(\ell_1>0)=1$; hence $\mathbb{E}[\mathcal{T}_{L_W}-\mathcal{T}_{L_H}]=\frac{\mathbb{E}[N_{L_W}-N_{L_H}]}{\lambda}$.

If $J_i\equiv J_0>1$ is deterministic with $\ell=\ln J_0>0$, then $n\ell>L$ if and only if $n\ge\lfloor L/\ell\rfloor+1$, so $N_L=\lfloor L/\ell\rfloor+1$. Putting $y=L_H/\ell\ge 0$ and $d=\ln(1+\tau)/\ell\ge 0$, write $y=\lfloor y\rfloor+f_y$ and $d=\lfloor d\rfloor+f_d$ with $f_y,f_d\in[0,1)$. Then $N_{L_W}-N_{L_H}=\lfloor y+d\rfloor-\lfloor y\rfloor=\lfloor d\rfloor+\lfloor f_y+f_d\rfloor$. If $d\in\mathbb{Z}$, then $f_d=0$ and $\lfloor f_y\rfloor=0$, so the difference is $d=\lfloor d\rfloor=\lceil d\rceil$; if $d\notin\mathbb{Z}$, then $f_y+f_d\in[0,2)$, so $\lfloor f_y+f_d\rfloor\in\{0,1\}$ and $N_{L_W}-N_{L_H}\in\{\lfloor d\rfloor,\lceil d\rceil\}$.

When $\ell_1$ is non-lattice with finite mean $\bar{\ell}=\mathbb{E}[\ln J]\in(0,\infty)$, Blackwell's renewal theorem yields $\lim_{L\to\infty}[U(L+\Delta)-U(L)]=\Delta/\bar{\ell}$ for every $\Delta\ge 0$. Taking $L=L_H\to\infty$ (as $c_0/C_H(w)\to\infty$) and $\Delta=\ln(1+\tau)$ gives $\lim_{c_0/C_H(w)\to\infty}\mathbb{E}[\mathcal{T}_{L_W}-\mathcal{T}_{L_H}]=\frac{\ln(1+\tau)}{\lambda\mathbb{E}[\ln J]}$.

Finally, $\mathcal{T}_{L_W}=\mathcal{T}_{L_H}$ holds if and only if $N_{L_W}=N_{L_H}$, which is the disjoint union over $n\ge 1$ of the events $\{S_{n-1}\le L_H\text{ and }S_{n-1}+\ell_n>L_H+\ln(1+\tau)\}=\{S_{n-1}\in(L_H+\ln(1+\tau)-\ell_n,L_H]\}$. Hence $\Pr(\mathcal{T}_{L_W}=\mathcal{T}_{L_H})>0$ if and only if at least one term has positive probability; in particular, at $L_H=0$ ($c_0=C_H(w)$), the $n=1$ event reduces to $\{\ell_1>\ln(1+\tau)\}$, which has positive probability whenever $\Pr(\ln J>\ln(1+\tau))>0$ (and if $\ln J$ has positive density on $(0,\infty)$, the $n=1$ event $\{\ell_1>L_H+\ln(1+\tau)\}$ has positive probability for every finite $L_H\ge 0$).\qedherebox

\medskip
\noindent\textbf{Proof of Proposition~\ref{prop:a2}.}
For every $w\ge w_0$ and every feasible design $d$, Assumption~\ref{ass:checking} gives $n_d(p_d(w))\ge 1$, $r_d\ge 0$, and $e_d\ge 0$, so $C_d(w)\ge w\ge w_0$ (and $C_d(w)=+\infty\ge w_0$ if infeasible). Taking the infimum over $d$ and then over $w\ge w_0$ yields $C_H^*\ge w_0>0$. Because $C_H^*<\infty$, a human contract is weakly preferred if and only if $c_R(t)\ge C_H^*$, so replacement occurs at signed date $t(C_H^*)$, preceding $t(w_0)$ by $t(w_0)-t(C_H^*)=\frac{1}{g}\ln\frac{C_H^*}{w_0}\ge 0$. When $c_0\ge C_H^*\ge w_0$, both $t(C_H^*)$ and $t(w_0)$ are non-negative, so the realized advance equals the signed advance. At any interior minimizer $w^\circ>w_0$ where $m$ and $v$ are differentiable, Fermat's theorem on $C_H(w)=w+m(w)+v(w)$ gives $1+m'(w^\circ)+v'(w^\circ)=0$.\qedherebox

\medskip
\noindent\textbf{Proof of Proposition~\ref{prop:a3}.}
For any design $d$ and any $w>0$, either $d$ is infeasible at $p_d(w)$ (so $C_d(w)/w=+\infty$) or
\[
\frac{C_d(w)}{w}=n_d\bigl(p_d(w)\bigr)+\frac{r_d(p_d(w))a+e_d(p_d(w))D}{w}.
\]
Let $0<w_1<w_2$. By Lemma~\ref{lem:malice}, $p_d(w_2)\le p_d(w_1)$. By Assumption~\ref{ass:checking} and Convention~\eqref{eq:app_varphi}, if $d$ is infeasible at $p_d(w_2)$ it is also infeasible at $p_d(w_1)$; if $d$ is feasible at $p_d(w_1)$ it remains feasible at $p_d(w_2)$ with $n_d(p_d(w_2))\le n_d(p_d(w_1))$ and $0\le r_d(p_d(w_2))a+e_d(p_d(w_2))D\le r_d(p_d(w_1))a+e_d(p_d(w_1))D$. Since $1/w_2<1/w_1$, we have $C_d(w_2)/w_2\le C_d(w_1)/w_1$ for every $d$. Taking the infimum over $d$ gives $\mu(w_2)=\inf_d[C_d(w_2)/w_2]\le\inf_d[C_d(w_1)/w_1]=\mu(w_1)$.

For strict inequality, suppose condition~(F) holds, $C_H(w_1)<\infty$, and design $d_1$ attains $C_H(w_1)$ with $p_{d_1}(w_1)>0$. Then $d_1$ is feasible at $p_{d_1}(w_1)$, and $N_1=r_{d_1}(p_{d_1}(w_1))a+e_{d_1}(p_{d_1}(w_1))D\ge\varphi(p_{d_1}(w_1))>0$ by~(F), with $N_1<\infty$. Because $w_1<w_2$ and $N_1>0$, $N_1/w_1>N_1/w_2$, whence
\[
\begin{aligned}
\mu(w_1)=n_{d_1}\bigl(p_{d_1}(w_1)\bigr)+\frac{N_1}{w_1}&>n_{d_1}\bigl(p_{d_1}(w_1)\bigr)+\frac{N_1}{w_2} \\
&\ge n_{d_1}\bigl(p_{d_1}(w_2)\bigr)+\frac{r_{d_1}(p_{d_1}(w_2))a+e_{d_1}(p_{d_1}(w_2))D}{w_2}=\frac{C_{d_1}(w_2)}{w_2}\ge\mu(w_2).
\end{aligned}
\]
By Theorem~\ref{thm:parity}(a), $\Delta t(w)=\frac{1}{g}\ln\mu(w)$ inherits the monotonicity of $\mu(w)$. Non-monotonicity of $t_M(w)=\frac{1}{g}\ln\frac{c_0}{C_H(w)}$ follows from Example~A, where $C_C(0)=5.4<11.2=C_C(1)$ implies $t_M(0)>t_M(1)$. For two jobs sharing $t_W$, $t_M=t_W-\frac{1}{g}\ln\mu$ decreases strictly in $\mu$.\qedherebox

\subsection{Proofs of Theorem 2, Corollary 1, and Proposition A4}\label{app:b5}

\noindent\textbf{Proof of Theorem~\ref{thm:cliff}.}
\emph{Part~(a).} For any wage $w\ge 0$ and any design $d$ feasible at $p_d(w)$, Assumption~\ref{ass:checking}, $n_d\ge 1$, Lemma~\ref{lem:malice} ($p_d(w)\ge p_{\min}(w)$), and monotonicity of $\varphi$ in~\eqref{eq:app_varphi} yield
\[
C_d(w)=n_d\bigl(p_d(w)\bigr)w+r_d\bigl(p_d(w)\bigr)a+e_d\bigl(p_d(w)\bigr)D\ge w+\varphi\bigl(p_d(w)\bigr)\ge w+\varphi\bigl(p_{\min}(w)\bigr),
\]
while infeasible designs have $C_d(w)=+\infty$. Taking the infimum over $d$ gives $C_H(w)\ge w+\varphi(p_{\min}(w))$ for all $w\ge 0$. Fix any $w_1>0$. For $w\ge w_1$, $C_H(w)\ge w\ge w_1$; for $0\le w<w_1$, monotonicity of $p_{\min}$ and $\varphi$ gives $C_H(w)\ge\varphi(p_{\min}(w))\ge\varphi(p_{\min}(w_1))$. Hence $C_H(w)\ge\min\{w_1,\varphi(p_{\min}(w_1))\}$ for all $w\ge 0$, so $M_{\min}\ge\sup_{w_1>0}\min\{w_1,\varphi(p_{\min}(w_1))\}$. Because $\lim_{w\downarrow 0}p_{\min}(w)=p_0>0$, there exists $w_1>0$ such that $p_{\min}(w_1)>0$; condition~(F) then gives $\varphi(p_{\min}(w_1))>0$, proving $\min\{w_1,\varphi(p_{\min}(w_1))\}>0$ and $M_{\min}>0$. Whenever $c_R<M_{\min}$, $C_H(w)\ge M_{\min}>c_R$ for all $w\ge 0$. Under Assumption~\ref{ass:robots}, $c_R(t)<M_{\min}$ holds if and only if $t>t_Z=t(M_{\min})$, with realized date $t_Z^+=\max\{0,t_Z\}$.

\emph{Part~(b1).} If $p=p_C(w)\in(0,\tfrac{1}{2})$, multiplying the two-sided bounds on $k^*(p,\delta)$ in Lemma~\ref{lem:condorcet} (Parts~1 and~2) by $w+a\ge 0$ and adding $\delta D$ yields~\eqref{eq:app_crowd_bounds}; at $p=0$, the left bound evaluates to $\delta D\le w+a+\delta D=C_C(w)$ since $k^*(0,\delta)=1$, and the right bound evaluates to $(w+a)(2\ln(1/\delta)+2)+\delta D\ge w+a+\delta D=C_C(w)$ because $w+a\ge 0$ and $\delta<\tfrac{1}{4}$ implies $2\ln(1/\delta)+2>1$. For $p_C(w)\ge\tfrac{1}{2}$, Lemma~\ref{lem:condorcet}(4) gives $k^*(p_C(w),\delta)=\infty$, so $C_C(w)=\infty$ by the infeasibility convention.

\emph{Part~(b2).} Recall $w_{1/2}=\inf\{w\ge 0:p_C(w)<\tfrac{1}{2}\}$. If $p_0=p_C(0)<\tfrac{1}{2}$, then $0$ belongs to $\{w\ge 0:p_C(w)<\tfrac{1}{2}\}$, so $w_{1/2}=0$ and $C_C(0)<\infty$. For any $w\in[0,w_{1/2})$, definition of the infimum implies $p_C(w)\ge\tfrac{1}{2}$, so $C_C(w)=\infty$. For any $w>w_{1/2}$ (when $w_{1/2}<\infty$), there exists $w'\in[w_{1/2},w)$ with $p_C(w')<\tfrac{1}{2}$; because $p_C$ is non-increasing (Lemma~\ref{lem:malice}), $p_C(w)\le p_C(w')<\tfrac{1}{2}$, so $C_C(w)<\infty$. At $w=w_{1/2}<\infty$ itself, $C_C(w_{1/2})<\infty$ holds if and only if $p_C(w_{1/2})<\tfrac{1}{2}$; choosing $w_n\downarrow w_{1/2}$ with $p_C(w_n)<\tfrac{1}{2}$ and invoking right-continuity of $p_C$ gives $p_C(w_{1/2})=\lim_{n\to\infty}p_C(w_n)\le\tfrac{1}{2}$ (so when $p_0\ge\tfrac{1}{2}$, $p_C(w_{1/2})<\tfrac{1}{2}$ requires $w_{1/2}>0$ and a downward jump of $p_C$ at $w_{1/2}$). For every $w$ where $C_C(w)<\infty$, we have $w\ge w_{1/2}$ and $k^*(p_C(w),\delta)\ge 1$, so $C_C(w)\ge k^*(p_C(w),\delta)w\ge w\ge w_{1/2}$; taking the infimum over $w\ge 0$ gives $M_C\ge w_{1/2}$ (trivially $\infty\ge\infty$ when $w_{1/2}=\infty$).

Now assume $p_0\ge\tfrac{1}{2}$, $p_C$ is continuous at $w_{1/2}<\infty$, and $w_{1/2}+a>0$. We first verify $p_C(w_{1/2})=\tfrac{1}{2}$: if $w_{1/2}=0$, then $\tfrac{1}{2}\le p_0=p_C(0)=p_C(w_{1/2})\le\tfrac{1}{2}$; if $w_{1/2}>0$, then $p_C(w)\ge\tfrac{1}{2}$ for all $w\in[0,w_{1/2})$, so continuity at $w_{1/2}$ gives $p_C(w_{1/2})=\lim_{w\uparrow w_{1/2}}p_C(w)\ge\tfrac{1}{2}$, which combined with $p_C(w_{1/2})\le\tfrac{1}{2}$ gives $p_C(w_{1/2})=\tfrac{1}{2}$. Therefore, as $w\downarrow w_{1/2}$, we have $p_C(w)<\tfrac{1}{2}$ and $p_C(w)\uparrow\tfrac{1}{2}$. For $w>w_{1/2}$ sufficiently close to $w_{1/2}$ that $p_C(w)\in(\tfrac{1}{4},\tfrac{1}{2})$, Lemma~\ref{lem:condorcet}(2) yields
\[
C_C(w)\ge(w+a)k^*\bigl(p_C(w),\delta\bigr)\ge(w_{1/2}+a)\frac{2p_C(w)\bigl(1-p_C(w)\bigr)\ln\frac{1}{4\delta}}{\bigl(1-2p_C(w)\bigr)^2}.
\]
As $w\downarrow w_{1/2}$, $2p_C(w)(1-p_C(w))\to\tfrac{1}{2}$, $(w_{1/2}+a)\ln\frac{1}{4\delta}>0$ (since $\delta<\tfrac{1}{4}$), and $(1-2p_C(w))^2\to 0^+$, so $C_C(w)\to\infty$. In the canonical exponential pool with $\beta_C>0$ and $p_0>\tfrac{1}{2}>p_\infty$, $p_C(w)=p_\infty+(p_0-p_\infty)e^{-w/\omega_C}$ is continuous and strictly decreasing, so solving $p_C(w_{1/2})=\tfrac{1}{2}$ gives $w_{1/2}=\omega_C\ln\frac{p_0-p_\infty}{1/2-p_\infty}$.

\emph{Part~(b3).} Fix $X>0$. In the first case ($p_C(X)<\tfrac{1}{2}$ and $a\,k^*(p_C(X),\delta)+\delta D>X$), positivity of $X$ implies $a+\delta D>0$; in the second case ($p_C(X)\ge\tfrac{1}{2}$), $a+\delta D>0$ holds by hypothesis. Split $w\ge 0$ at $X$:
\begin{itemize}
  \item For $w\ge X$, either $C_C(w)=\infty>X+a+\delta D$ or $k^*(p_C(w),\delta)\ge 1$, giving $C_C(w)\ge w+a+\delta D\ge X+a+\delta D$.
  \item For $0\le w<X$, Lemma~\ref{lem:malice} gives $p_C(w)\ge p_C(X)$. If $p_C(X)\ge\tfrac{1}{2}$, then $p_C(w)\ge\tfrac{1}{2}$ and $C_C(w)=\infty$; if $p_C(X)<\tfrac{1}{2}$, monotonicity of $k^*$ (Lemma~\ref{lem:condorcet}(3)) gives $C_C(w)\ge a\,k^*(p_C(w),\delta)+\delta D\ge a\,k^*(p_C(X),\delta)+\delta D$.
\end{itemize}
Taking the infimum over $w\ge 0$ yields $M_C\ge\min\{X+a+\delta D,\,a\,k^*(p_C(X),\delta)+\delta D\}>X$ in the first case and $M_C\ge X+a+\delta D>X$ in the second. Setting $X=w_0$, strict monotonicity of $t(\cdot)$ on $(0,\infty]$ turns $M_C>w_0$ into $t_Z^C=t(M_C)<t(w_0)=t_W^C$ for every $c_0>0$, and when $c_0>w_0$, $t_W^C>0$ implies $t_Z^{C+}=\max\{0,t_Z^C\}<t_W^C=t_W^{C+}$. Replacing $k^*(p_C(w_0),\delta)$ by its lower bound~\eqref{eq:app_kstar_lower} yields the closed-form sufficient test.

\emph{Part~(b4).} If $a=0$ and $p_0<\tfrac{1}{2}$, then $p_C(w)\le p_0<\tfrac{1}{2}$ for all $w\ge 0$, so $k^*(p_C(w),\delta)<\infty$ everywhere, $C_C(w)=k^*(p_C(w),\delta)w+\delta D\ge\delta D$, and $C_C(0)=k^*(p_0,\delta)\cdot 0+\delta D=\delta D$, giving $M_C=\delta D$. If $p_C(\eta)\ge\tfrac{1}{2}$ for some $\eta>0$, monotonicity of $p_C$ implies $p_C(w)\ge\tfrac{1}{2}$ for all $w\in[0,\eta]$, so $w_{1/2}\ge\eta$ and Part~(b2) gives $M_C\ge w_{1/2}\ge\eta>0$ even at $a=D=0$.

\emph{Part~(c).} For any $M_j\in(0,\infty)$ and $c_{0,j},w_{0,j}>0$,
\[
t_{Z,j}=\frac{1}{g_j}\ln\frac{c_{0,j}}{M_j}=\frac{1}{g_j}\ln\frac{c_{0,j}}{w_{0,j}}-\frac{1}{g_j}\ln\frac{M_j}{w_{0,j}}=t_{W,j}-\frac{1}{g_j}\ln\mu_{Z,j},
\]
and when $M_j=\infty$, $\mu_{Z,j}=\infty$ and both sides equal $-\infty$.
In~(c1), setting $t_{W,C}=t_{W,E}$ and subtracting gives $t_{Z,E}-t_{Z,C}=\frac{\ln\mu_{Z,C}}{g_C}-\frac{\ln\mu_{Z,E}}{g_E}$. When $1<\mu_{Z,C}<\infty$, $\ln\mu_{Z,C}\in(0,\infty)$, so $\frac{\partial(t_{Z,E}-t_{Z,C})}{\partial g_C}=-\frac{\ln\mu_{Z,C}}{g_C^2}<0$, and for $1<\mu_{Z,E}<\infty$ the lead changes sign at $g_C=g_E\frac{\ln\mu_{Z,C}}{\ln\mu_{Z,E}}$.
In~(c2), substituting $c_{0,j}/w_{0,j}=R$ gives $t_{Z,j}=\frac{1}{g_j}\ln\frac{R}{\mu_{Z,j}}$. Assume $\mu_{Z,C}>\mu_{Z,E}$, $g_C\ge g_E>0$, and $R\ge\mu_{Z,E}$. If $\mu_{Z,E}\le R<\mu_{Z,C}$, then $t_{Z,C}<0\le t_{Z,E}$. If $R\ge\mu_{Z,C}$, then $\ln\frac{R}{\mu_{Z,C}}\ge 0$, so $g_C\ge g_E$ and $\mu_{Z,C}>\mu_{Z,E}$ yield
\[
t_{Z,C}=\frac{1}{g_C}\ln\frac{R}{\mu_{Z,C}}\le\frac{1}{g_E}\ln\frac{R}{\mu_{Z,C}}<\frac{1}{g_E}\ln\frac{R}{\mu_{Z,E}}=t_{Z,E}.
\]
When $R>\mu_{Z,C}$ and $\mu_{Z,C}<\infty$, $\frac{\partial(t_{Z,E}-t_{Z,C})}{\partial g_C}=\frac{\ln(R/\mu_{Z,C})}{g_C^2}>0$. Finally, $M_E=\inf_{w\ge 0}C_E(w)\le C_E(w_{0,E})=w_{0,E}(1+\tau_E)$ implies $\mu_{Z,E}\le 1+\tau_E$.\qedherebox

\medskip
\noindent\textbf{Proof of Corollary~\ref{cor:dates}.}
Assume $M_{\min}>0$. Because $M_{\min}=\inf_{w'\ge 0}C_H(w')\le C_H(w)$ and $X\mapsto t(X)$ is strictly decreasing on $(0,\infty]$, we have $t_M(w)=t(C_H(w))\le t(M_{\min})=t_Z$, with equality if and only if $C_H(w)=M_{\min}$, and $t_Z=t(M_{\min})<t(w)=t_W(w)$ if and only if $M_{\min}>w$. Applying the non-decreasing map $x\mapsto\max\{0,x\}$ preserves $t_M^+(w)\le t_Z^+$. When $c_0>w$, $t_W(w)=\frac{1}{g}\ln\frac{c_0}{w}>0$, so $t_W^+(w)=t_W(w)>0$: if $M_{\min}>w$, then $t_Z<t_W(w)$ and $0<t_W(w)$ yield $t_Z^+=\max\{0,t_Z\}<t_W(w)=t_W^+(w)$; conversely, if $M_{\min}\le w$, then $t_Z\ge t_W(w)>0$, so $t_Z^+=t_Z\ge t_W^+(w)$. When $c_0\le w$, we have $t_W(w)\le 0$ and hence $t_W^+(w)=0$: if $c_0\le\min\{w,M_{\min}\}$, then $t_Z=\frac{1}{g}\ln\frac{c_0}{M_{\min}}\le 0$ so $t_Z^+=t_W^+(w)=0$; if instead $M_{\min}<c_0\le w$, then $t_Z=\frac{1}{g}\ln\frac{c_0}{M_{\min}}>0$, so $t_W^+(w)=0<t_Z^+$.\qedherebox

\medskip
\noindent\textbf{Proof of Proposition~\ref{prop:a4}.}
\emph{Part~1.} If $M_{\min}>0$, then $C_H(0)\ge M_{\min}>0$ and $\liminf_{w\downarrow 0}C_H(w)\ge M_{\min}>0$. Conversely, suppose $C_H(0)>0$ and $L_0=\liminf_{w\downarrow 0}C_H(w)>0$. Choose $c\in(0,L_0)$ (for instance $c=\min\{1,L_0/2\}$); by definition of the limit inferior, there exists $\eta>0$ such that $C_H(w)\ge c$ for all $w\in(0,\eta)$. For $w\ge\eta$, Assumption~\ref{ass:checking} gives $C_H(w)\ge w\ge\eta$. Hence $C_H(w)\ge\min\{C_H(0),c,\eta\}>0$ for every $w\ge 0$, so $M_{\min}\ge\min\{C_H(0),c,\eta\}>0$.

\emph{Part~2.} Immediate from Theorem~\ref{thm:cliff}(a).

\emph{Part~3.} When $b\in\{0,\infty\}$, $S(x)=\Pr(b=\infty)=p_0$ for all $x\ge 0$, so $p_d(w)=S(\beta_d w)=p_0$ for every design $d$ and every $w\ge 0$. For each $d$ feasible at $p_0$, $w\mapsto n_d(p_0)w+r_d(p_0)a+e_d(p_0)D$ is non-decreasing on $[0,\infty)$ (and infeasible designs equal $+\infty$ everywhere), so $C_H(w)$ is non-decreasing on $[0,\infty)$ and attains its minimum at $w=0$:
\[
M_{\min}=C_H(0)=\inf\bigl\{r_d(p_0)a+e_d(p_0)D:\ d\text{ feasible at }p_0\bigr\}=\varphi(p_0).
\]

\emph{Part~4.} Note $M_{\min}\ge 0$ always. If $p_0=0$ and Trust is available, then $p_T(w)\le p_0=0$ gives $C_T(0)=0+0\cdot D=0$, so $M_{\min}=0$. If $a=0$, $p_0<1$, and Audit-unpaid is available, then Audit-unpaid is feasible at $p(0)=p_0<1$ with $C_{\text{Audit-unpaid}}(0)=0+\frac{0}{1-p_0}=0$, so $M_{\min}=0$. If $D=0$ and Trust is available, then $C_T(0)=0+p_0\cdot 0=0$, so $M_{\min}=0$.

\emph{Part~5.} Take Crowd($\delta$) alone with $a=D=0$ and $p_C(w)=\tfrac{1}{2}e^{-w}$. For every $p\in[0,\tfrac{1}{2})$, Crowd($\delta$) is feasible and $r_C(p)a+e_C(p)D=0$, so $\varphi(p)=0$ on $[0,\tfrac{1}{2})$. At $w=0$, $p_C(0)=\tfrac{1}{2}$ makes Crowd($\delta$) infeasible, so $C_C(0)=\infty$ while $w_{1/2}=\inf\{w\ge 0:\tfrac{1}{2}e^{-w}<\tfrac{1}{2}\}=0$. For $w\in(0,1]$, $1-2p_C(w)=1-e^{-w}\le w$, $p_C(w)\ge\tfrac{1}{2}e^{-1}$, and $1-p_C(w)>1-\tfrac{1}{2}=\tfrac{1}{2}$, so $2p_C(w)(1-p_C(w))\ge\frac{1}{2e}$. By Lemma~\ref{lem:condorcet}(2), for every $w\in(0,1]$,
\[
C_C(w)=w\,k^*\bigl(p_C(w),\delta\bigr)\ge w\cdot\frac{2p_C(w)(1-p_C(w))\ln\frac{1}{4\delta}}{(1-2p_C(w))^2}\ge w\cdot\frac{\ln\frac{1}{4\delta}}{2e\,w^2}=\frac{\ln\frac{1}{4\delta}}{2e\,w}\ge\frac{\ln\frac{1}{4\delta}}{2e}.
\]
For $w>1$, $C_C(w)\ge w>1$. Hence $M_C=\inf_{w\ge 0}C_C(w)\ge\min\bigl\{1,\frac{\ln(1/(4\delta))}{2e}\bigr\}>0$.

\emph{Part~6.} At zero pay the panel is infeasible, so $C_C(0)=\infty$. For small positive wages, the fixed-$\delta$ limit in Lemma~\ref{lem:condorcet} yields
\[
  C_C(w)=w\,k^*(p_C(w),\delta)
        =\frac{w}{\varepsilon(w)^2}\bigl(z_\delta^2+o(1)\bigr).
\]
If $\varepsilon(w)/\sqrt{w}$ is eventually bounded above by $K>0$, then $C_C(w)\ge z_\delta^2/(2K^2)$ for all sufficiently small positive wages. Away from zero, $C_C(w)\ge w$ supplies the remaining uniform bound. Conversely, an infinite upper limit produces a sequence $w_n\downarrow0$ along which $\varepsilon(w_n)/\sqrt{w_n}\to\infty$, so $C_C(w_n)\to0$. Substituting $\varepsilon(w)\sim c_\varepsilon w^\nu$ yields $C_C(w)\sim (z_\delta^2/c_\varepsilon^2)w^{1-2\nu}$, establishing the three limiting cases $\nu<1/2$, $\nu=1/2$, and $\nu>1/2$. The example in Part~5 has $1-e^{-w}\sim w$, so its cost diverges as $z_\delta^2/w$ as pay vanishes.\qedherebox

\subsection{Proofs of Theorem 3, Proposition A5, and Remarks A5.1 and A5.2}\label{app:b6}

\noindent\textbf{Proof of Theorem~\ref{thm:contagion}.}
By symmetry, any pure-strategy profile is summarized by the count $n\in\{0,\dots,N\}$ of platforms choosing Robot. Each Robot platform incurs cost $c_R\in(0,\infty)$; when $n<N$, each Human platform faces malice share $\pi_n$ from Lemma~\ref{lem:contagion} and incurs cost $K_n=K(\pi_n)$. Because $\pi_n$ strictly increases in $n$ and $K$ is non-decreasing with $K(\pi)<\infty$ for $\pi<p_c$ and $K(\pi)=\infty$ for $\pi\ge p_c$, the chain~\eqref{eq:app_kn_chain} holds.

\emph{Part~(a).} At $n=0$ (all-Human), each platform pays $K_0$, and deviating to Robot pays $c_R$, so $n=0$ is a Nash equilibrium if and only if $c_R\ge K_0$. At $n=N$ (all-Robot), each platform pays $c_R$, and a unilateral deviation to Human leaves $N-1$ Robot rivals and pays $K_{N-1}$, so $n=N$ is a Nash equilibrium if and only if $c_R\le K_{N-1}$. For an interior profile $0<n<N$, a Human platform pays $K_n$ and has no profitable deviation to Robot if and only if $K_n\le c_R$; a Robot platform pays $c_R$ and deviating to Human leaves $n-1$ Robot rivals at cost $K_{n-1}$, so it has no profitable deviation if and only if $c_R\le K_{n-1}$. Thus $0<n<N$ is a Nash equilibrium if and only if $K_n\le c_R\le K_{n-1}$. Because $K_{n-1}\le K_n$ by~\eqref{eq:app_kn_chain} and $c_R<\infty$, this holds if and only if $c_R=K_{n-1}=K_n<\infty$.

\emph{Part~(b).} If $c_R<K_0$, then $c_R<K_0\le K_m$ for every $m\in\{0,\dots,N-1\}$, so Robot yields strictly lower cost than Human against every pure profile of rivals, and by linearity of expectation against every mixed profile of rivals; hence Robot is strictly dominant and all-Robot is the unique Nash equilibrium. If $c_R>K_{N-1}$ (which requires $K_{N-1}<\infty$), then $c_R>K_{N-1}\ge K_m$ for every $m$, so Human is strictly dominant and all-Human is the unique Nash equilibrium. On $[K_0,K_{N-1}]$, both $c_R\ge K_0$ and $c_R\le K_{N-1}$ hold, so Part~(a) makes both all-Human and all-Robot pure Nash equilibria.

\emph{Part~(c).} Suppose automation is irreversible (or the initial $n_0\in\{1,\dots,N-1\}$ adopters are committed) and $c_R<K_{n_0}$. Because automated platforms do not revert to Human, the count of automated platforms is non-decreasing. At any stage with $j\in\{n_0,\dots,N-1\}$ automated platforms, each remaining Human platform faces cost $K_j\ge K_{n_0}>c_R$, so its unique strict best response is to switch to Robot. By finite induction on $j=n_0,n_0+1,\dots,N-1$, sequential best-response updates by remaining Human platforms reach $n=N$, which is a Nash equilibrium because $c_R<K_{n_0}\le K_{N-1}$ (without irreversibility or commitment, an early adopter revising before any Human rival responds on $(K_{n_0-1},K_{n_0})$ would revert to Human). Setting $n_0=1$ together with $c_R\ge K_0$ gives the single-defection cascade region $[K_0,K_1)$. If $n_0\ge n^\dagger$, then $K_{n_0}=\infty>c_R$ for every finite $c_R$.

\emph{Part~(d).} Let $N=2$. First suppose $K_0<K_1<\infty$ and $c_R\in(K_0,K_1)$. Against a rival playing Human with probability $\sigma\in[0,1]$ and Robot with probability $1-\sigma$, playing Human costs $\sigma K_0+(1-\sigma)K_1$ while Robot costs $c_R$. Indifference requires $\sigma K_0+(1-\sigma)K_1=c_R$, which has the unique root $\sigma^*=\frac{K_1-c_R}{K_1-K_0}\in(0,1)$. No asymmetric mixed equilibrium can exist on $(K_0,K_1)$: if platform~$j$ played pure Human ($\sigma_j=1$), platform~$i$'s strict best response would be Human ($K_0<c_R$); if platform~$j$ played pure Robot ($\sigma_j=0$), platform~$i$'s strict best response would be Robot ($c_R<K_1$). Under the Harsanyi--Selten risk-dominance criterion for symmetric $2\times 2$ coordination games, all-Robot risk-dominates all-Human if and only if the unilateral deviation loss from all-Robot exceeds that from all-Human: $K_1-c_R>c_R-K_0$, or $c_R<\tfrac{1}{2}(K_0+K_1)$.

Now suppose $K_1=\infty$. Under our extended-real cost convention, if a rival plays Robot with any positive probability $1-\sigma>0$ ($\sigma<1$), expected cost of Human is $\sigma K_0+(1-\sigma)\cdot\infty=\infty>c_R$, so Robot is the unique strict best response for every $\sigma\in[0,1)$. Suppose toward a contradiction that some Nash equilibrium $(\sigma_1,\sigma_2)$ has at least one mixing player, say $\sigma_1\in(0,1)$. For player~$1$ to be willing to mix, Human cannot cost $\infty$, which forces $\sigma_2=1$ (pure Human) and $c_R=K_0$. Because $1-\sigma_1>0$, player~$2$ faces positive automation probability from player~$1$, so player~$2$'s expected cost from Human is $\infty>c_R$, contradicting $\sigma_2=1$. Thus no mixed equilibrium exists. On $[K_0,\infty)$, the deviation product from all-Robot is $(K_1-c_R)^2=\infty>(c_R-K_0)^2$, so all-Robot risk-dominates all-Human at every finite $c_R\ge K_0$. Along any sequence of completely mixed trembles $\sigma_j^{(k)}\in(0,1)$ converging to~$1$, player~$i$'s unique best response is Robot, so all-Human is not trembling-hand perfect, whereas along any completely mixed sequence converging to~$0$, Robot remains the strict best response, so all-Robot is trembling-hand perfect.

\emph{Part~(e).} Under Assumption~\ref{ass:robots}, $c_R(t)\le K_{N-1}$ holds if and only if $t\ge t(K_{N-1})$, and $c_R(t)\ge K_0$ holds if and only if $t\le t(K_0)$. When $K_{N-1}<\infty$, the window length is $t(K_0)-t(K_{N-1})=\frac{1}{g}\ln\frac{c_0}{K_0}-\frac{1}{g}\ln\frac{c_0}{K_{N-1}}=\frac{1}{g}\ln\frac{K_{N-1}}{K_0}$, with realized entry $t^+(K_{N-1})=\max\{0,t(K_{N-1})\}$. When $K_{N-1}=\infty$, $t(K_{N-1})=-\infty$ and $c_R(t)<\infty$ at every $t\in\mathbb{R}$. If $K_0=\infty$, Human is infeasible even with no automated rivals. Otherwise an isolated platform without cheater inflows keeps malice share $\alpha$ and cost $K_0$, automating at $t(K_0)$.\qedherebox

\medskip
\noindent\textbf{Proof of Proposition~\ref{prop:a5}.}
Write $u=1-\sigma\in[0,1]$ for the individual automation probability, and set $g(u)=\Phi(1-u)=\sum_{m=0}^{N-1}\binom{N-1}{m}u^m(1-u)^{N-1-m}K_m$.

\emph{Part~1.} Suppose $K_{N-1}<\infty$. Then $g(u)$ is a polynomial on $[0,1]$ with $g(0)=\Phi(1)=K_0$ and $g(1)=\Phi(0)=K_{N-1}$. Differentiating term by term on $u\in(0,1)$ and re-indexing the first sum by $r=m-1$,
\begin{align*}
g'(u)&=\sum_{m=1}^{N-1}\binom{N-1}{m}m u^{m-1}(1-u)^{N-1-m}K_m-\sum_{m=0}^{N-2}\binom{N-1}{m}(N-1-m)u^m(1-u)^{N-2-m}K_m \\
&=(N-1)\sum_{r=0}^{N-2}\binom{N-2}{r}u^r(1-u)^{N-2-r}K_{r+1}-(N-1)\sum_{m=0}^{N-2}\binom{N-2}{m}u^m(1-u)^{N-2-m}K_m \\
&=(N-1)\sum_{m=0}^{N-2}\binom{N-2}{m}u^m(1-u)^{N-2-m}(K_{m+1}-K_m),
\end{align*}
where we used $m\binom{N-1}{m}=(N-1)\binom{N-2}{m-1}$ and $(N-1-m)\binom{N-1}{m}=(N-1)\binom{N-2}{m}$. Because $K_{m+1}-K_m\ge 0$ for every $m$, and $K_0<K_{N-1}$ implies $K_{m_0+1}-K_{m_0}>0$ for at least one $m_0\in\{0,\dots,N-2\}$, while $u^m(1-u)^{N-2-m}>0$ on $u\in(0,1)$, we have $g'(u)>0$ for all $u\in(0,1)$. Hence $\Phi(\sigma)=g(1-\sigma)$ is continuous on $[0,1]$ and strictly decreasing from $\Phi(0)=K_{N-1}$ to $\Phi(1)=K_0$. By the intermediate value theorem and strict monotonicity, for each $c_R\in(K_0,K_{N-1})$ there exists a unique $\sigma^*\in(0,1)$ solving $\Phi(\sigma^*)=c_R$, which makes every platform indifferent between Human and Robot. Under independent mixing with probability $\sigma^*$, all-Human has probability $(\sigma^*)^N$ and all-Robot has probability $(1-\sigma^*)^N$, so ex-post partial automation ($1\le n\le N-1$) occurs with probability $1-(\sigma^*)^N-(1-\sigma^*)^N$. If $K_0=K_{N-1}<\infty$, then $K_m=K_0$ for all $m$, so $\Phi(\sigma)\equiv K_0$.

\emph{Part~2.} If $K_{N-1}=\infty$, then for every $\sigma\in[0,1)$, $\Pr(X=N-1)=(1-\sigma)^{N-1}>0$, so $\Phi(\sigma)\ge(1-\sigma)^{N-1}K_{N-1}=\infty>c_R$, making Robot the strict best response. Under any completely mixed profile $(\sigma_j)_{j\neq i}$ with $\sigma_j\in(0,1)$, all $N-1$ rivals play Robot simultaneously with probability $\prod_{j\neq i}(1-\sigma_j)>0$, so Human has expected cost $\infty>c_R$; hence Robot is the strict best response and all-Human is not trembling-hand perfect.\qedherebox

\medskip
\noindent\textbf{Proof of Remarks~A5.1 and~A5.2.}
Remark~A5.1 evaluates~\eqref{eq:concentration} and $k^*(\pi_n,0.05)$ directly at $\alpha=0.15,\phi=0,w=1,a=0.2,D=10$. For Remark~A5.2 with $N=2$, under the pure profile (platform~$1$ Robot, platform~$2$ Human), platform~$1$ pays $c_R$ and deviating to Human yields profile (Human, Human) with malice share $\pi_0$ and cost $K^{(1)}(\pi_0)$; platform~$2$ pays $K^{(2)}(\pi_1)$ and deviating to Robot pays $c_R$. Both equilibrium inequalities hold strictly if and only if $c_R<K^{(1)}(\pi_0)$ and $K^{(2)}(\pi_1)<c_R$, that is, $K^{(2)}(\pi_1)<c_R<K^{(1)}(\pi_0)$.\qedherebox

\subsection{Proof of Proposition 1 (Synthetic Crowdsourcing Paradox)}\label{app:b8}

\noindent\textbf{Proof of Proposition~\ref{prop:synthetic}.}
\emph{Part~(a).} Honest work gives utility $(1+\rho)w-e_i$; submitting synthetic output costs $c_{\rm bot}$ and forfeits $(1+\rho)w$ with probability $q_B$, giving expected utility $(1-q_B)(1+\rho)w-c_{\rm bot}$. Synthetic submission strictly beats honest effort if and only if $e_i-c_{\rm bot}>q_B(1+\rho)w$, which has probability $s(w)=\Pr(e_i-c_{\rm bot}>q_B(1+\rho)w)$, non-increasing in $w$ and in $c_{\rm bot}$. When $q_B=0$, $s=\Pr(e_i>c_{\rm bot})\uparrow\Pr(e_i>0)=1$ as $c_{\rm bot}\downarrow 0$ by continuity of probability from below. In the general setting where worker~$i$ can either shirk for gain $b_i$ (deterred by $\beta_d w$) or submit synthetic output for net effort saving $e_i-c_{\rm bot}(t)$ (deterred by $q_B(1+\rho)w$), non-compliance beats honesty under design~$d$ on the union event $E_d(w,t)=\{b_i>\beta_d w\}\cup\{e_i-c_{\rm bot}(t)>q_B(1+\rho)w\}$ (reducing to $\{\max\{b_i,e_i-c_{\rm bot}(t)\}>\beta_d w\}$ when $q_B(1+\rho)=\beta_d$). As $c_{\rm bot}(t)$ decreases over $t\ge 0$, the event $E_d(w,t)$ expands monotonically ($E_d(w,0)\subseteq E_d(w,t)$), so $p_d(w,t)$ is non-decreasing in $t\ge 0$; by Assumption~\ref{ass:checking}, $C_d(w,t)$ and $C_H(w,t)=\inf_d C_d(w,t)$ satisfy $C_H(w,t)\ge C_H(w,0)$ for all $t\ge 0$, so $\{t\ge 0:c_R(t)<C_H(w,t)\}\supseteq\{t\ge 0:c_R(t)<C_H(w,0)\}$ and both realized crossing dates occur weakly earlier.

\emph{Part~(b).} When $s=1$, the crowd panel outputs $Y=(G_1(A_1),\dots,G_k(A_k))$ where $A=(A_1,\dots,A_k)$ is the vector of $k$ direct model draws and $(G_1,\dots,G_k)$ acts conditionally independently of the true label $y$ given $A$. Hence $y\to A\to Y$ forms a Markov chain, so $A$ Blackwell-dominates $Y$: for any (possibly randomized) aggregation rule $\psi(Y)$, the firm can apply the exact same conditional law $\psi(G(A))$ to $A$ and match its risk under both labels (if $A$ is deterministic given the item, $A_1=\dots=A_k$ and a single API call at cost $c_{\rm AI}\le k c_{\rm AI}$ already suffices). Meanwhile, per-period participation $w\ge c_{\rm bot}+u_0$ implies crowd cost $k(w+a)\ge k(c_{\rm bot}+u_0+a)=k c_{\rm AI}+k(c_{\rm bot}-c_{\rm AI}+u_0+a)\ge k c_{\rm AI}$, with strict inequality whenever $a>0$, $u_0>0$, or $c_{\rm bot}>c_{\rm AI}$.

\emph{Part~(c).} Let $X\sim\mathrm{Bin}(k,s)$ count synthetic panelists among the odd panel $k=2m+1$, independent of whether the shared deterministic model answer $A$ is correct.

\emph{(c1)} When $A=y$ (probability $\eta_B$), both honest panelists (voting $y$) and synthetic panelists (pasting $A=y$) vote $y$, so majority voting has zero error. When $A=1-y$ (probability $1-\eta_B$), honest panelists vote $y$ and synthetic panelists vote $1-y$, so majority voting errs if and only if $X\ge m+1$. By independence of $A$ and $X$, exact majority error is $(1-\eta_B)\Pr(X\ge m+1)=(1-\eta_B)P_k(s)$. To derive~\eqref{eq:app_pk_increment}, decompose $X_{k+2}=X+Z_1+Z_2$ with $Z_1,Z_2\stackrel{\rm i.i.d.}{\sim}\mathrm{Bern}(s)$ independent of $X\sim\mathrm{Bin}(2m+1,s)$. Majority on $k+2=2m+3$ votes errs when $X+Z_1+Z_2\ge m+2$, which occurs if $X\ge m+2$, or $X=m+1$ and $Z_1+Z_2\ge 1$ (probability $1-(1-s)^2$), or $X=m$ and $Z_1=Z_2=1$ (probability $s^2$):
\[
P_{k+2}(s)=\Pr(X\ge m+2)+\bigl(1-(1-s)^2\bigr)\Pr(X=m+1)+s^2\Pr(X=m).
\]
Subtracting $P_k(s)=\Pr(X\ge m+2)+\Pr(X=m+1)$ gives
\[
P_{k+2}(s)-P_k(s)=s^2\Pr(X=m)-(1-s)^2\Pr(X=m+1).
\]
Since $k=2m+1$ implies $\binom{k}{m}=\binom{2m+1}{m}=\binom{2m+1}{m+1}=\binom{k}{m+1}$,
\[
P_{k+2}(s)-P_k(s)=\binom{k}{m}s^{m+2}(1-s)^{m+1}-\binom{k}{m}s^{m+1}(1-s)^{m+2}=\binom{k}{m}\bigl(s(1-s)\bigr)^{m+1}(2s-1).
\]
Thus $(1-\eta_B)P_k(s)$ strictly increases in odd $k$ for $s\in(\tfrac{1}{2},1)$, equals $\tfrac{1}{2}(1-\eta_B)$ for all odd $k$ when $s=\tfrac{1}{2}$ (since $1-X\sim\mathrm{Bin}(2m+1,\tfrac{1}{2})$ gives $P_k(\tfrac{1}{2})=\tfrac{1}{2}$), and strictly decreases when $s\in(0,\tfrac{1}{2})$. By the weak law of large numbers, $X/k\stackrel{p}{\to}s$, so $P_k(s)=\Pr(X/k\ge\frac{m+1}{2m+1})\to 1$ for $s>\tfrac{1}{2}$ and $\to 0$ for $s<\tfrac{1}{2}$.

\emph{(c2)} For $s\in(\tfrac{1}{2},1)$, the sequence $e_k=(1-\eta_B)P_k(s)$ over odd $k\ge 1$ is strictly increasing with minimum $e_1=s(1-\eta_B)$ and supremum $\lim_{k\to\infty}e_k=1-\eta_B$ (never attained at finite $k$ since $P_k(s)<1$ for $s<1$). Hence $e_k\le\delta$ has no odd solution if $\delta<s(1-\eta_B)$, holds for every odd $k$ if $\delta\ge 1-\eta_B$, and holds on a finite prefix $\{1,3,\dots,\bar{k}(\delta)\}$ when $\delta\in[s(1-\eta_B),1-\eta_B)$.

\emph{(c3)} Fix $s\in(\tfrac{1}{2},1)$, $\epsilon_H=0$, and a uniform prior on $y\in\{0,1\}$. Observe a vote vector $V\in\{0,1\}^k$ containing $j$ votes for label~$x$ and $k-j$ votes for~$1-x$.
\begin{itemize}
  \item \emph{Split panel ($1\le j\le k-1$):} Because all honest workers agree on $y$ ($\epsilon_H=0$) and both labels appear in $V$, the model answer $A$ must equal $1-y$ (error event, prior probability $1-\eta_B$). Under $y=1-x$ (so synthetic votes equal $x$ and $X=j$), the conditional probability of the exact vector $V$ is $(1-\eta_B)s^j(1-s)^{k-j}$; under $y=x$ (so synthetic votes equal $1-x$ and $X=k-j$), it is $(1-\eta_B)s^{k-j}(1-s)^j$. Their likelihood ratio is
  \[
  \frac{\Pr(V,y=1-x)}{\Pr(V,y=x)}=\Bigl(\frac{s}{1-s}\Bigr)^{2j-k}.
  \]
  Since $\frac{s}{1-s}>1$ for $s>\tfrac{1}{2}$, the posterior strictly favors $y=1-x$ (the minority vote) whenever $j>k/2$, and strictly favors $y=x$ (again the minority vote) whenever $j<k/2$.
  \item \emph{Unanimous panel ($j=k$, all votes equal $x$):} Under $y=x$, unanimity occurs either when $A=x$ (probability $\eta_B$) or when $A=1-x$ and $X=0$ (probability $(1-\eta_B)(1-s)^k$); under $y=1-x$, unanimity at $x$ occurs only when $A=x$ and $X=k$ (probability $(1-\eta_B)s^k$). Because $\eta_B>\tfrac{1}{2}>1-\eta_B\ge(1-\eta_B)s^k$, we have $\eta_B+(1-\eta_B)(1-s)^k>(1-\eta_B)s^k$, so the Bayes rule outputs the unanimous label $x$.
\end{itemize}
Under either true label $y$, this rule is completely symmetric and errs only when $A=1-y$ (probability $1-\eta_B$) and either $X=k$ (all panelists synthetic, so unanimity outputs $1-y$) or $1\le X\le m$ (synthetic panelists are a non-empty minority, so the minority-on-split rule outputs $1-y$). Hence its exact error under both labels is $(1-\eta_B)[s^k+\Pr(1\le X\le m)]$. Because $s\in(\tfrac{1}{2},1)$, $s^k\to 0$ and $\Pr(X\le m)=\Pr(X/k\le\frac{m}{2m+1})\to 0$ by Hoeffding's inequality as $k\to\infty$, so the Bayes error vanishes as $k\to\infty$.

\emph{(c4)} When $s=1$ with no garbling, $V=(A,\dots,A)$ is a deterministic function of $A$. Under a uniform prior on $y$, $\Pr(y=A\mid A)=\eta_B$ and $\Pr(y=1-A\mid A)=1-\eta_B$, so the minimum achievable average error across all randomized functions of $V$ is $\mathbb{E}[\min\{\eta_B,1-\eta_B\}]=1-\eta_B$ (as $\eta_B>\tfrac{1}{2}$), forcing worst-case label error at least $1-\eta_B$.

\emph{(c5)} If synthetic panelists draw conditionally independent model calls given $y$, each vote errs independently with probability $p_e=0\cdot(1-s)+(1-\eta_B)s=s(1-\eta_B)$. Because $s\le 1$ and $\eta_B>\tfrac{1}{2}$, $p_e<\tfrac{1}{2}$, so the vote distribution is identical to Lemma~\ref{lem:condorcet} at wrong-vote rate $p_e<\tfrac{1}{2}$, giving majority error $\to 0$ and $k^*=\Theta\bigl(\ln(1/\delta)/(1-2s(1-\eta_B))^2\bigr)$ for $s\in(0,1]$ (while $p_e=0$ at $s=0$ gives $k^*=1$).\qedherebox

\subsection{Proof of Proposition 2 (Collateralized Employment and Honesty Bonds)}\label{app:b9}

\noindent\textbf{Proof of Proposition~\ref{prop:bond}.}
\emph{Part~(a).} Suppose $p_\infty=0$ and $0<\hat{b}<\infty$. Full honesty across the worker pool holds if and only if $q[(1+\rho)w+B]\ge\hat{b}$, in which case no unit is ever rejected or delivered bad, so expected cost per delivered unit is $w+qa$. Feasibility against $c_R>w_P$ requires $w+qa\le c_R$ and $q\in(0,1]$. If $w\ge c_R$, then $w+qa>c_R$ since $q,a>0$, which is infeasible; hence $w\in[w_P,c_R)$ and $q\le\min\bigl\{1,\frac{c_R-w}{a}\bigr\}$. Because $B\ge\frac{\hat{b}}{q}-(1+\rho)w$ decreases in $q$ and $B\ge 0$, at fixed $w\in[w_P,c_R)$ it is optimal to set $q$ to its upper bound $\min\bigl\{1,\frac{c_R-w}{a}\bigr\}$. The required bond is
\[
B(w)=\Bigl[\hat{b}\max\Bigl\{1,\frac{a}{c_R-w}\Bigr\}-(1+\rho)w\Bigr]^+,
\]
which establishes~\eqref{eq:app_bstar_general}. Define the unclipped continuous function $H(w)=\hat{b}\max\bigl\{1,\frac{a}{c_R-w}\bigr\}-(1+\rho)w$ on $(-\infty,c_R)$:
\begin{itemize}
  \item On $(-\infty,c_R-a]$, $\frac{a}{c_R-w}\le 1$, so $H(w)=\hat{b}-(1+\rho)w$, which is strictly decreasing with slope $-(1+\rho)<0$.
  \item On $[c_R-a,c_R)$, $\frac{a}{c_R-w}\ge 1$, so $H(w)=h(w)=\frac{a\hat{b}}{c_R-w}-(1+\rho)w$, with derivatives
  \[
  h'(w)=\frac{a\hat{b}}{(c_R-w)^2}-(1+\rho),\qquad h''(w)=\frac{2a\hat{b}}{(c_R-w)^3}>0.
  \]
\end{itemize}
Thus $H$ is convex on $(-\infty,c_R)$ and $\lim_{w\uparrow c_R}H(w)=+\infty$. On $(-\infty,c_R)$, $h'(w)=0$ at $w_{\rm int}=c_R-\sqrt{\frac{a\hat{b}}{1+\rho}}$. That stationary point lies in $(c_R-a,c_R)$ if and only if $\sqrt{\frac{a\hat{b}}{1+\rho}}<a$, i.e., $\hat{b}<(1+\rho)a$, in which case $H$ strictly decreases up to $w_{\rm int}$ and strictly increases thereafter; if instead $\hat{b}\ge(1+\rho)a$, then $h'(c_R-a)=\frac{\hat{b}}{a}-(1+\rho)\ge 0$, so $H$ strictly decreases on $(-\infty,c_R-a]$ and strictly increases on $[c_R-a,c_R)$, attaining its unconstrained minimum at $c_R-a$. Restricting the convex function $H$ to $[w_P,c_R)$ moves the minimizer to $w^\circ=\max\{w_P,w_{\rm int}\}$ when $\hat{b}<(1+\rho)a$ and $w^\circ=\max\{w_P,c_R-a\}$ when $\hat{b}\ge(1+\rho)a$, and applying the non-decreasing map $x\mapsto[x]^+$ preserves $w^\circ$ as a minimizer of $B(w)$.

In the deep-cliff regime where $w_P=0$ and $c_R\le\min\bigl\{a,\sqrt{a\hat{b}/(1+\rho)}\bigr\}$, we have $c_R-a\le 0$ and $c_R-\sqrt{a\hat{b}/(1+\rho)}\le 0$, so in both parameter cases $w^\circ=0$, $q=\min\{1,c_R/a\}=c_R/a$, and $B^*(c_R)=\bigl[\hat{b}\frac{a}{c_R}-0\bigr]^+=\frac{a\hat{b}}{c_R}$, proving~\eqref{eq:app_bstar_deep}. When $\hat{b}=0$, every worker with $b<\infty$ has $b=0$ and is honest at $B=0$.

\emph{Part~(b).} A full-honesty contract costing at most $c_R$ with $B\le L$ exists if and only if $B^*(c_R)\le L$; substituting~\eqref{eq:app_bstar_deep} gives $\frac{a\hat{b}}{c_R}\le L$, or $c_R\ge\frac{a\hat{b}}{L}$. If $L=\infty$, then for every $c_R>w_P$, choosing $w=w_P$ and $q=\min\bigl\{1,\frac{c_R-w_P}{a}\bigr\}>0$ with finite bond $B=\hat{b}/q$ yields full honesty at cost $w_P+qa\le c_R$.

\emph{Part~(c).} Let $p\in[0,1]$ be the active cheating share among participating workers under contract $(w,B,q)$. Because judgment-proof applicants have $b=\infty>q[(1+\rho)w+B]$ and zero recoverable collateral (entering either because $B$ is an uncollateralized ex-post fine or by posting reversible stolen payment credentials that yield zero net recovery upon audit), they always participate and cheat, so $p\ge p_\infty>0$ (if honest workers drop out, $p$ only increases). Each attempt draws an independent worker from the participant pool:
\begin{enumerate}[label=(\roman*)]
  \item With probability $qp$, the worker cheats and is audited: the firm pays audit cost $a$, withholds $w$, collects zero net revenue from the bond (under~(H1) forfeited bonds do not accrue to the firm; under~(H2) all active cheaters are judgment-proof and yield zero recoverable collateral), and restarts the task from scratch.
  \item With probability $q(1-p)$, the worker is honest and audited: the unit is delivered at cost $w+a$.
  \item With probability $(1-q)p$, the worker cheats and is not audited: the bad unit is delivered at cost $w+D$.
  \item With probability $(1-q)(1-p)$, the worker is honest and not audited: the good unit is delivered at cost $w$.
\end{enumerate}
If $qp=1$ (i.e., $q=1$ and $p=1$), every attempt fails inspection and no unit is ever delivered, so $C=\infty$. If $qp<1$, the number of attempts $M$ until delivery is geometric with success probability $1-qp>0$ and finite mean $\mathbb{E}[M]=\frac{1}{1-qp}$. Conditioning on the first attempt gives
\[
C=qp(a+C)+q(1-p)(w+a)+(1-q)p(w+D)+(1-q)(1-p)w=qpC+qa+(1-qp)w+(1-q)pD.
\]
Subtracting $qpC$ and dividing by $1-qp\in(0,1]$ yields~\eqref{eq:app_bond_recursion}:
\[
C=w+\frac{qa+(1-q)pD}{1-qp}.
\]
Because $0<1-qp\le 1$, $w\ge w_P$, $1-q\ge 0$, $p\ge p_\infty$, and $q\in(0,1]$,
\[
\begin{aligned}
C\ge w+qa+(1-q)pD&\ge w_P+qa+(1-q)p_\infty D \\
&\ge w_P+q\min\{a,p_\infty D\}+(1-q)\min\{a,p_\infty D\}=w_P+\min\{a,p_\infty D\},
\end{aligned}
\]
proving~\eqref{eq:app_bond_floor}.\qedherebox

\subsection{Proof of Proposition 3 (Centralized Vendor Malice vs.\ Distributed Worker Malice)}\label{app:b10}

\noindent\textbf{Proof of Proposition~\ref{prop:centralized}.}
Parts~(a)--(d) below follow the four-part expansion in Appendix~\ref{app:centralized}, where Parts~(a)--(c) prove Proposition~\ref{prop:centralized}(a) and Part~(d) proves Proposition~\ref{prop:centralized}(b). Let $L_1^R,\dots,L_{n_R}^R$ denote indicator-scaled robot failure losses on $n_R$ automated tasks, each with marginal variance $\mathrm{Var}(L_t^R)=D^2 p_R(1-p_R)=\sigma_R^2$ and pairwise covariance $\mathrm{Cov}(L_t^R,L_u^R)=\rho_R\sigma_R^2$ for $t\neq u$. For any integer $n_R\in\{0,\dots,T\}$,
\[
\mathrm{Var}\Bigl(\sum_{t=1}^{n_R}L_t^R\Bigr)=n_R\sigma_R^2+n_R(n_R-1)\rho_R\sigma_R^2=n_R\sigma_R^2(1-\rho_R)+n_R^2\sigma_R^2\rho_R.
\]
The $T-n_R$ independent human tasks have total loss variance $(T-n_R)\sigma_H^2$ and zero covariance with robot failures. Under the continuous relaxation $n_R=xT$ ($x\in[0,1]$), dividing $\mathbb{E}[\text{total cost}]+\frac{\gamma}{2}\mathrm{Var}[\text{total cost}]$ by $T>0$ gives the per-task objective
\[
f(x)=x c_R+(1-x)C_H+\frac{\gamma}{2}\Bigl[x^2 T\sigma_R^2\rho_R+x\sigma_R^2(1-\rho_R)+(1-x)\sigma_H^2\Bigr].
\]

\emph{Part~(a).} Evaluating at the endpoints $x=1$ and $x=0$,
\[
f(1)-f(0)=c_R-C_H+\frac{\gamma}{2}\Bigl[\sigma_R^2\bigl(1+(T-1)\rho_R\bigr)-\sigma_H^2\Bigr]=-(C_H-c_R)+\frac{\gamma}{2}\Delta^*.
\]
Using~\eqref{eq:app_deltas}, $f(1)<f(0)$ holds if and only if $\frac{\gamma}{2}\Delta^*<C_H-c_R$. Because $C_H-c_R>0$ and $\gamma\ge 0$, this inequality holds for every $\gamma\ge 0$ when $\Delta^*\le 0$, and holds if and only if $\gamma<\gamma^*=\frac{2(C_H-c_R)}{\Delta^*}$ when $\Delta^*>0$. Average per-task loss $\bar{L}_T=\frac{1}{T}\sum_{t=1}^T L_t$ has variance $\frac{T\sigma_H^2}{T^2}=\frac{\sigma_H^2}{T}\to 0$ at $x=0$, and $\frac{T\sigma_R^2(1-\rho_R)+T^2\sigma_R^2\rho_R}{T^2}=\sigma_R^2\bigl(\rho_R+\frac{1-\rho_R}{T}\bigr)\to\sigma_R^2\rho_R$ at $x=1$.

\emph{Part~(b).} If $\gamma\sigma_R^2=0$, then either $\gamma=0$ (so $f(x)=C_H-(C_H-c_R)x$) or $\gamma>0$ and $\sigma_R^2=0$ (so $f(x)=(C_H+\frac{\gamma}{2}\sigma_H^2)-(C_H-c_R+\frac{\gamma}{2}\sigma_H^2)x$); in both cases $f$ is affine with strictly negative slope, uniquely minimized on $[0,1]$ at $x^*=1$.

Now assume $\gamma\sigma_R^2>0$. Since $T\ge 1$ and $\rho_R>0$, $f''(x)=\gamma T\sigma_R^2\rho_R>0$, so $f$ is strictly convex quadratic on $\mathbb{R}$ with first derivative
\[
f'(x)=-(C_H-c_R)+\frac{\gamma}{2}\Bigl[2xT\sigma_R^2\rho_R+\sigma_R^2(1-\rho_R)-\sigma_H^2\Bigr].
\]
Setting $f'(x_u)=0$ yields the unique unconstrained minimizer
\[
x_u=\frac{C_H-c_R-\frac{\gamma}{2}\bigl(\sigma_R^2(1-\rho_R)-\sigma_H^2\bigr)}{\gamma T\sigma_R^2\rho_R},
\]
and strict convexity of a quadratic on $[0,1]$ gives $x^*=\operatorname{clip}_{[0,1]}(x_u)$, proving~\eqref{eq:app_xstar}. In turn, $x^*<1$ holds if and only if $x_u<1$, which by strict convexity is equivalent to $f'(1)>0$. Computing $f'(1)$ directly,
\[
f'(1)=-(C_H-c_R)+\frac{\gamma}{2}\Bigl[\sigma_R^2\bigl(1+(2T-1)\rho_R\bigr)-\sigma_H^2\Bigr]=-(C_H-c_R)+\frac{\gamma}{2}\Delta_{\rm HITL}.
\]
If $\Delta_{\rm HITL}\le 0$, then $\frac{\gamma}{2}\Delta_{\rm HITL}\le 0<C_H-c_R$ for every $\gamma\ge 0$, so $f'(1)<0$ and $x^*=1$ unconditionally. If $\Delta_{\rm HITL}>0$, then $f'(1)>0$ holds if and only if $\gamma>\gamma_{\rm HITL}=\frac{2(C_H-c_R)}{\Delta_{\rm HITL}}>0$. Because $\Delta_{\rm HITL}-\Delta^*=T\rho_R\sigma_R^2>0$, $\Delta^*>0$ implies $0<\Delta^*<\Delta_{\rm HITL}$, whence $0<\gamma_{\rm HITL}<\gamma^*$; when $\Delta^*\le 0<\Delta_{\rm HITL}$, Part~(a) gives all-robot strict preference over all-human for every $\gamma\ge 0$ ($\gamma^*=\infty$) while interior human retention begins at finite $\gamma_{\rm HITL}>0$. Finally, because $\operatorname{clip}_{[0,1]}(x_u)\le\max\{0,x_u\}=[x_u]^+$, multiplying by $T$ cancels $T$ in the denominator of $x_u$:
\[
Tx^*\le T[x_u]^+=\frac{\bigl[C_H-c_R-\frac{\gamma}{2}\bigl(\sigma_R^2(1-\rho_R)-\sigma_H^2\bigr)\bigr]^+}{\gamma\sigma_R^2\rho_R},
\]
which is~\eqref{eq:app_task_cap}. (Because $F(n_R)=T f(n_R/T)$ is a convex univariate quadratic on $[0,T]$, its minimizer over integers $\{0,\dots,T\}$ is either $\lfloor Tx^*\rfloor$ or $\lceil Tx^*\rceil$, within one task of $Tx^*$.)

\emph{Part~(c).} Partition $n_R$ robot tasks into $V$ equal blocks of integer size $m_V=n_R/V\in\mathbb{N}$, assigned to $V$ mutually independent vendors. Within each vendor block $v\in\{1,\dots,V\}$, exchangeability gives loss variance $m_V\sigma_R^2(1-\rho_R)+m_V^2\sigma_R^2\rho_R$. Summing over the $V$ independent blocks gives
\[
\mathrm{Var}\Bigl(\sum_{v=1}^V L^{(v)}\Bigr)=V\Bigl[\frac{n_R}{V}\sigma_R^2(1-\rho_R)+\frac{n_R^2}{V^2}\sigma_R^2\rho_R\Bigr]=n_R\sigma_R^2(1-\rho_R)+n_R^2\sigma_R^2\frac{\rho_R}{V}.
\]
At $n_R=T$ with $T/V\in\mathbb{N}$, dividing by $T^2$ gives $\mathrm{Var}(\bar{L}_T^R)=\sigma_R^2\bigl(\frac{\rho_R}{V}+\frac{1-\rho_R}{T}\bigr)\to\sigma_R^2\rho_R/V$. Thus $f(x)$ takes the identical form as in Part~(b) with $\rho_R/V$ replacing $\rho_R$ in the quadratic term $x^2 T\sigma_R^2(\rho_R/V)$, multiplying the denominator of~\eqref{eq:app_task_cap} by $1/V$ and scaling the single-system cap by $V$.

\emph{Part~(d).} Recall the Rockafellar--Uryasev representation for any integrable loss $Z$ and confidence level $\zeta\in(0,1)$:
\[
\mathrm{CVaR}_\zeta(Z)=\frac{1}{1-\zeta}\int_\zeta^1 F_Z^{-1}(u)\,du=\inf_{q\in\mathbb{R}}\Bigl\{q+\frac{1}{1-\zeta}\mathbb{E}\bigl[(Z-q)^+\bigr]\Bigr\},
\]
where $F_Z^{-1}(u)=\inf\{z\in\mathbb{R}:\Pr(Z\le z)\ge u\}$. Under a systemic single-vendor outage of probability $\psi\in(0,1)$, average per-task robot loss $\bar{L}_T^R$ equals $0$ with probability $1-\psi$ and $D$ with probability $\psi$ for every $T\ge 1$. Hence $F_{\bar{L}_T^R}^{-1}(u)=0$ for $u\in(0,1-\psi]$ and $F_{\bar{L}_T^R}^{-1}(u)=D$ for $u\in(1-\psi,1)$:
\begin{itemize}
  \item If $\zeta\ge 1-\psi$ (so $1-\zeta\le\psi$), $F_{\bar{L}_T^R}^{-1}(u)=D$ on $(\zeta,1)$, giving $\mathrm{CVaR}_\zeta(\bar{L}_T^R)=\frac{1}{1-\zeta}(1-\zeta)D=D$.
  \item If $\zeta<1-\psi$ (so $1-\zeta>\psi$), $F_{\bar{L}_T^R}^{-1}(u)=0$ on $(\zeta,1-\psi]$ and $D$ on $(1-\psi,1)$, giving $\mathrm{CVaR}_\zeta(\bar{L}_T^R)=\frac{\psi D}{1-\zeta}$.
\end{itemize}
Combining both cases yields $\mathrm{CVaR}_\zeta(\bar{L}_T^R)=D\min\bigl\{1,\frac{\psi}{1-\zeta}\bigr\}$. For independent human tasks, the average loss $\bar{L}_T^H=\frac{D}{T}\sum_{t=1}^T\mathbf{1}\{\text{task }t\text{ fails}\}$ satisfies $\mathbb{E}\bigl[|\bar{L}_T^H-p_H D|\bigr]\le\sqrt{\mathrm{Var}(\bar{L}_T^H)}=\frac{\sigma_H}{\sqrt{T}}\to 0$ as $T\to\infty$. Using $|(X-q)^+-(Y-q)^+|\le|X-Y|$ in the variational representation, for any integrable $X,Y$ and every $q\in\mathbb{R}$,
\[
\Bigl[q+\frac{1}{1-\zeta}\mathbb{E}\bigl[(X-q)^+\bigr]\Bigr]-\Bigl[q+\frac{1}{1-\zeta}\mathbb{E}\bigl[(Y-q)^+\bigr]\Bigr]\le\frac{\mathbb{E}|X-Y|}{1-\zeta},
\]
so taking infima over $q$ and interchanging $X$ and $Y$ gives $|\mathrm{CVaR}_\zeta(X)-\mathrm{CVaR}_\zeta(Y)|\le\frac{\mathbb{E}|X-Y|}{1-\zeta}$. Because $\mathrm{CVaR}_\zeta(p_H D)=p_H D$, it follows that $\bigl|\mathrm{CVaR}_\zeta(\bar{L}_T^H)-p_H D\bigr|\le\frac{\sigma_H}{(1-\zeta)\sqrt{T}}\to 0$ as $T\to\infty$.\qedherebox

%% file: app_c_numerics.tex
\section{Reproducibility and Numerical Verification}\label{app:numerics}

The replication pipeline executes deterministically under fixed pseudo-random seed \texttt{20261227} (Python~3.11, NumPy~2.2.6, SciPy~1.16.0) and stores its machine-checked outputs in \texttt{data/\allowbreak model\_outputs.json}. Running from the \texttt{paper/} directory, six commands reproduce every numerical check, empirical calibration, simulation trajectory, and figure in the manuscript:
\begin{quote}\small
\texttt{python3 code/verify\_theorems.py}\\
\texttt{python3 code/calibrate\_sectors.py}\\
\texttt{python3 code/simulate\_crowdsourcing\_spiral.py}\\
\texttt{python3 code/plot\_figs\_1\_3.py}\\
\texttt{python3 code/plot\_figs\_4\_6.py}\\
\texttt{python3 code/plot\_figs\_7\_8.py}
\end{quote}

The verification script \texttt{code/verify\_theorems.py} runs $18$ deterministic checks (\texttt{NV-1} through \texttt{NV-18}) that pass with zero violations, independently cross-checking the finite-parameter identities, bounds, equilibria, and illustrative examples of Sections~\ref{sec:model}--\ref{sec:playbook} and Appendix~\ref{app:extensions}:

\begin{center}
\footnotesize
\setlength{\tabcolsep}{4.5pt}
\begin{tabularx}{\textwidth}{@{}>{\raggedright\arraybackslash}p{1.25in}>{\raggedright\arraybackslash}p{1.75in}>{\raggedright\arraybackslash}X@{}}
\toprule
Check group & Formal results covered & Verification methods \\
\midrule
\texttt{NV-1}, \texttt{NV-2}, \texttt{NV-6}, \texttt{NV-7}, \texttt{NV-16} &
Lemma~\ref{lem:malice}, Theorem~\ref{thm:parity}, Corollary~\ref{cor:dates}, Propositions~\ref{prop:a1} and~\ref{prop:a3} &
Monte Carlo worker-pool draws, finite-difference lead sensitivities, signed-versus-realized date tests, and Poisson renewal-path simulations (deterministic-$J$ counts, Blackwell limit, and simultaneous crossings) \\
\texttt{NV-3}--\texttt{NV-5}, \texttt{NV-8}, \texttt{NV-9}, \texttt{NV-17} &
Lemma~\ref{lem:condorcet}, Theorem~\ref{thm:cliff}, Proposition~\ref{prop:a4}(1--5) &
Exact minimal odd panel bisection via \texttt{scipy.stats.binom.sf}, Chernoff and Berry--Esseen rate checks, saboteur mimicry tests, dense wage-grid optimization for Examples~A--B, vanishing-floor boundaries, and extinction-order checks \\
\texttt{NV-10}, \texttt{NV-11}, \texttt{NV-18} &
Lemma~\ref{lem:contagion}, Theorem~\ref{thm:contagion}, Proposition~\ref{prop:a5}, Remarks~A5.1--A5.2 &
Discrete $10^6$-worker migration simulations, exhaustive Nash and cascade enumeration across exact-$k^*$ plateau and Hoeffding games (Example~C), general-$N$ mixed roots, and asymmetric-platform equilibria \\
\texttt{NV-12}--\texttt{NV-15} &
Propositions~\ref{prop:synthetic}--\ref{prop:centralized} &
Panel Monte Carlo and exact $2^k$ Bayes enumeration, dense grid checks of $B^*(c_R)$ (Example~D) and Bellman renewal cost, Beta--Binomial equicorrelated variance draws, and empirical $\mathrm{CVaR}_\zeta$ convergence (Example~E) \\
\bottomrule
\end{tabularx}
\end{center}

Asymptotic boundary criteria such as Proposition~\ref{prop:a4}(6) and the machine-review stall thresholds of Section~\ref{sec:model} are established analytically in Appendix~\ref{app:proofs}. Empirical bootstrap confidence intervals and the $\pm 30\%$ sector sensitivity design executed by \texttt{code/calibrate\_sectors.py} are documented alongside the full calibration tables in Appendix~\ref{app:sensitivity}, while \texttt{code/simulate\_crowdsourcing\_spiral.py} generates the analytical and calibrated curves plotted in Figures~\ref{fig:cliff}--\ref{fig:centralized}.

%% file: app_d_data.tex
\section{Data Details and Full Tables}\label{app:data}

Table~\ref{tab:data_inventory} summarizes the public data files, empirical audits, regulatory filings, and cost benchmarks assembled in \texttt{data/robot\_cost\_trends.csv} ($68$ records), \texttt{data/sector\_malice\_tax.csv} ($9$ calibrated rows), and verified bibliography entries in \texttt{refs.bib}.

\begin{table}[ht!]
\centering
\caption{\textbf{Public data sources and empirical records.} Time span gives observation or projection windows in \texttt{data/robot\_cost\_trends.csv} and \texttt{data/sector\_malice\_tax.csv}.}
\label{tab:data_inventory}
\footnotesize
\setlength{\tabcolsep}{4.0pt}
\begin{tabular}{@{}>{\raggedright\arraybackslash}p{1.38in}>{\raggedright\arraybackslash}p{1.82in}>{\raggedright\arraybackslash}p{1.02in}>{\raggedright\arraybackslash}p{0.88in}>{\raggedright\arraybackslash}p{0.84in}@{}}
\toprule
Source family & Empirical series & Sample size & Time span & Role in paper \\
\midrule
OpenAI, Anthropic, Google, and DeepSeek API schedules & Official token list prices mapped to a fixed 500-in + 10-out classification bundle & 21 model releases; 8 record-floor releases (7 drops) & Nov 2022--Oct 2026 & Table~\ref{tab:rates}, Fig.~\ref{fig:teaser}b, Fig.~\ref{fig:costs}a, Fig.~\ref{fig:worked} \\
Epoch AI fixed-capability MMLU series & Blended price per million tokens matching GPT-4-0314 MMLU score \citep{epochai2025inference} & 2 endpoint records (208.3x drop) & Mar 2023--Feb 2025 & Table~\ref{tab:rates}, Table~\ref{tab:full_cost_series} \\
Crowdsourcing quality and LLM-copying audits & Usable response yields, bot rejection shares, covert LLM paste rates, usable unit prices & 11 peer-reviewed audits + closure notice & 2015--Sep 2026 & Sec.~\ref{sec:stories}, Fig.~\ref{fig:teaser}b, Fig.~\ref{fig:cases}a, Fig.~\ref{fig:worked}, Rows~1--3 \\
Delivery, warehouse, industrial, and humanoid disclosures & Robot unit prices, RaaS leases, BOM curves, drone YoY drops, consumer delivery fees & 34 hardware and service records & 1990--2035 (obs.\ to 2026) & Sec.~\ref{sec:stories}--\ref{sec:data}, Fig.~\ref{fig:costs}b, Table~\ref{tab:rates}, Table~\ref{tab:full_cost_series} \\
Fiduciary robo-advisory fee schedules & Annual \% of AUM advisory fees converted to client-hour equivalents on a \$250k portfolio & 4 wealth-advisory fee benchmarks & 2011--2025 & Fig.~\ref{fig:teaser}b, Fig.~\ref{fig:costs}b, Table~\ref{tab:rates}, Row~8 \\
U.S.\ BLS OEWS (May 2025) and JOLTS Table~20 & National median hourly wages and monthly total separation rates by occupation & 6 occupational medians; 3 industry rates & 2024--May 2025 & Fig.~\ref{fig:teaser}b, Table~\ref{tab:sectors} Rows~4--9, Table~\ref{tab:sensitivity} \\
Retail shrink, grocery, and closed-CFC audits & Checkout-lane scan shrink, store-wide inventory shrink, basket size, robotic CFC food waste & 5 industry and computer-vision audits & 2018--2025 & Sec.~\ref{sec:stories}, Fig.~\ref{fig:teaser}b, Fig.~\ref{fig:cases}b, Rows~6 and~9 \\
Court filings, surety rules, and vendor outages & Federal fraud indictments, 49~CFR broker bond, PRC Art.~9, reward hacking, CrowdStrike outage & 14 legal and incident dossiers & 2007--Feb 2026 & Sec.~\ref{sec:stories}, Sec.~\ref{sec:playbook}, Table~\ref{tab:stories}, Table~\ref{tab:case_sources} \\
\bottomrule
\end{tabular}
\end{table}

\paragraph*{Raw files, watch windows, and floor accounting.}
All raw benchmarks come from public publications, SEC Form~8-K investor disclosures, federal court dockets, and vendor pricing documentation archived in \texttt{data/} and cross-indexed by \texttt{source\_key} to \texttt{refs.bib}. Following the end-of-watch censoring convention of \citet{liu2026bigsleep}, stepwise Poisson release rates $\lambda$ track the API record floor and \texttt{gpt-3.5-turbo} series through the close of our observation window rather than truncating at the final observed cut: watching \texttt{gpt-3.5-turbo} from March~1, 2023 through October~7, 2026 (\texttt{claude-haiku-5.5} release, $43.24$ months) yields $21.62$ months per cut and $g_J=0.0208/\text{mo}$ (whereas truncating at January~25, 2024 would overstate $g_J$ fourfold at $0.0831/\text{mo}$), and watching the 8-record API floor through October~7, 2026 ($46.29$ months) gives $6.61$ months per drop and $g_J=0.0751/\text{mo}$ (extending to December~27, 2026 gives $48.95$ months, $6.99$ months per drop, and $g_J=0.0710/\text{mo}$). By contrast, the \texttt{GPT-4-class lineage} (2023--2025) row in Table~\ref{tab:full_cost_series} reports its active pre-GPT-5 release span through April~14, 2025 ($25.03$ months, $6.26$ months per drop, $g_J=0.0995/\text{mo}$; watching that lineage flat through October~7, 2026 yields $42.80$ months, $10.70$ months per drop, and $g_J=0.0582/\text{mo}$). Scale AI's self-serve annotation software overage fees ($\$50/1{,}000$ for client-supplied labor~\citep{scale2023pricing}) are excluded from human labor benchmarks, and unverified third-party delivery cost guesses are excluded in favor of SEC Form~8-K baseline and target disclosures \citep{serverobotics2025,serverobotics2025sec}. In Table~\ref{tab:sectors} and Table~\ref{tab:sensitivity}, Row~1 ($\$4.49/\text{hr}$) and Row~2 ($\$2.88/\text{hr}$) report screening scenarios $\widehat M$ (omitting Row~2's $\$3.92/\text{hr}$ residual post-screening study distortion).

\paragraph*{Figure~\ref{fig:teaser} and Figure~\ref{fig:worked} step-by-step accounting.}
Figure~\ref{fig:teaser} pairs the model's exact wage-versus-cost mechanism with unified hourly costs across all nine calibrated sectors. In Figure~\ref{fig:teaser}a, the continuous moral-hazard curve (\texttt{smooth\_u\_moral\_hazard\_curve} in \texttt{data/model\_outputs.json}) traces $C_H(w)=w+m(w)+v(w)$ from $C_H(0)=4.87$ through its minimum $M_{\min}=2.48$ at efficiency wage $w^\circ=0.81$ and $C_H(2.00)=3.15$, with illustrative robot cost $c_R=1.15<M_{\min}$ entering the Zero-Wage Cliff zone. Figure~\ref{fig:teaser}b plots every row of \texttt{data/sector\_malice\_tax.csv} on a single linear U.S.-dollar hourly scale ($w_H$, all-in human cost $C_H=w_H+m_H+v_H$, scenario proxy $\widehat M$, and matched automated substitutes $c_R$: $\$0.006/\text{hr}$ on Row~1, $\$0.014/\text{hr}$ on Row~2, $\$0.30/\text{hr}$ on Row~3, $\$4.88/\text{hr}$ on Row~4, and $\$18.75/\text{hr}$ on Row~8), placing Row~6 staffed cashiering ($\$19.83/\text{hr}$) directly above Row~9 unpaid self-checkout ($\$21.12/\text{hr}$ at $w_H=\$0$).

For the dedicated 2022--2026 labeling pipeline in Figure~\ref{fig:worked}, \citet{gilardi2023chatgpt} report direct GPT-3.5 text annotation below $\$0.003$ per item ($\$3.00$ per $1{,}000$) at roughly $30\times$ lower cost than Mechanical Turk ($\$90.00$ nominal requester piece rate per $1{,}000$ raw submissions; $\$60$ to $\$90$ across preprint and published ratios, distinct from Row~1's $\$2.00/\text{hr}$ realized worker wage \citep{hara2018datadriven}), while \citet{oconnell2025caution} measure a $9.89\%$ usable yield on Mechanical Turk ($90.11\%$ failed checks) versus $43.34\%$ on Prolific. Recovering $1{,}000$ usable Mechanical Turk answers therefore requires $1{,}000/0.0989=10{,}111.22$ paid submissions costing $\$90.00/0.0989=\$910.01$ ($\$90.00$ nominal pay plus $\$820.01$ wasted on failed responses). At $w=0$, screening those $10{,}111.22$ raw submissions for $1$~second each at Prolific's $\$8.00/\text{hr}$ ethical minimum \citep{prolific2025pricing} ($\$8.00/3{,}600=\$0.002222$ per check) costs $10{,}111.22\times\$0.002222=\$22.47$ ($7.49\times$ the $\$3.00$ 2023 LLM benchmark and $774.8\times$ the $\$0.029$ August~2025 \texttt{gpt-5-nano} price \citep{openai2025pricing}; dividing $\$22.47$ by $5$~hours at $200\text{ tasks/hr}$ matches Row~1's $\widehat M=\$4.494/\text{hr}$). Figure~\ref{fig:worked}a interpolates from assumed November~2022 baseline yields of $35\%$ on Mechanical Turk ($\$257.14/1{,}000$) and $70\%$ on Prolific ($\$81.60/1{,}000$ on the $\$57.12$ derived corporate floor) to the observed June~2025 yields ($9.89\%$ and $43.34\%$, or $\$910.01$ and $\$131.80$ per $1{,}000$), holding both series flat from June~2025 through the September~30, 2026 Mechanical Turk closure.

\subsection{Full sector calibration and sensitivity bounds}\label{app:sensitivity}

Table~\ref{tab:sensitivity} decomposes human cost across all nine calibrated rows in \texttt{data/\allowbreak sector\_malice\_tax.csv}, separating wage-dependent checking cost $v_{\rm dep}$ from wage-independent fixed checking cost $v_{\rm fix}$ ($v_H=v_{\rm dep}+v_{\rm fix}$, $T_H=m_H+v_H$, $C_H=w_H+T_H$), and reports rounded values of $\tau$ and $\widehat M$, smooth and stepwise leads, and $\pm 30\%$ sensitivity bounds from \texttt{data/\allowbreak model\_outputs.json}.

\paragraph*{Bootstrap intervals and sensitivity grid.}
For Table~\ref{tab:rates} and Table~\ref{tab:full_cost_series}, \texttt{code/calibrate\_sectors.py} draws $10{,}000$ non-parametric bootstrap replicates under seed \texttt{20261227}. Multi-point OLS lineages ($n\ge 5$) resample timestamp-cost pairs with replacement (rejecting degenerate zero-variance draws) to form percentile $95\%$ intervals for $g$, halving time $h=\ln 2/g$, and annual decline $1-e^{-12g}$. Stepwise series independently resample observed inter-drop intervals and kept-price fractions $1/J_i$ to form $95\%$ intervals for mean inter-drop months, mean kept percentage, and $g_J=\lambda(1-\mathbb{E}[1/J])$. Pooled domain summaries apply cluster-level bootstrap resampling across the five cognitive lineages and nine physical or robo-advisory series. For Table~\ref{tab:sectors} and Table~\ref{tab:sensitivity}, each paid sector is evaluated over a $3\times 3$ perturbation grid scaling total malice tax $T_H$ by $\{0.70,1.00,1.30\}$ (at fixed wage $w_H$, scaling $\tau$ by $\pm 30\%$) and exponential decline rate $g$ by $\{0.70,1.00,1.30\}$, reporting one-way tax bounds, one-way pace bounds, and the joint envelope $[\Delta t(0.7\tau,1.3g),\Delta t(1.3\tau,0.7g)]$.

\begin{table}[ht!]
\centering
\caption{\textbf{Full nine-sector malice decomposition and $\pm 30\%$ lead-time sensitivity.} Hourly costs in U.S.\ dollars ($v_H=v_{\rm dep}+v_{\rm fix}$). Tax-only and rate-only columns perturb $T_H$ or $g$ by $\pm 30\%$; Joint varies both over $\{0.7,1.3\}^2$. Rows~1 and~2 report screening costs at fixed yields; Rows~3--8 report static proxies $m_H(w_H)+v_{\rm fix}(w_H)$; Rows~1--3 evaluate $\Delta t_J$ at the API-floor stepwise rate $g_J=0.0751/\text{mo}$.}
\label{tab:sensitivity}
\resizebox{\linewidth}{!}{%
\scriptsize
\setlength{\tabcolsep}{2.6pt}
\begin{tabular}{@{}clcccccccccccccc@{}}
\toprule
\# & Sector & $w_H$ & $m_H$ & $v_{\rm dep}$ & $v_{\rm fix}$ & $T_H$ & $C_H$ & $\tau$ & $\widehat M$ & $g$/yr & $\Delta t$ (yr/mo) & Tax $\pm 30\%$ & Rate $\pm 30\%$ & Joint (yr) & $\Delta t_J$ \\
\midrule
1 & Anonymous micro-tasks & 2.00 & 0.67 & 4.00 & 1.33 & 6.00 & 8.00 & 3.000 & 4.49 & 2.056 & 0.67 / 8.1 & 0.55--0.77 & 0.52--0.96 & 0.42--1.10 & 18.5 mo \\
2 & Online survey panels & 8.00 & 3.92 & 3.42 & 2.45 & 9.79 & 17.79 & 1.224 & 2.88 & 2.056 & 0.39 / 4.7 & 0.30--0.46 & 0.30--0.56 & 0.23--0.66 & 10.6 mo \\
3 & AI data annotation & 25.00 & 3.75 & 11.50 & 1.00 & 16.25 & 41.25 & 0.650 & 4.75 & 2.008 & 0.25 / 3.0 & 0.19--0.30 & 0.19--0.36 & 0.14--0.44 & 6.7 mo \\
4 & Food \& parcel delivery & 18.85 & 1.80 & 0.00 & 4.05 & 5.85 & 24.70 & 0.310 & 5.85 & 0.511 & 0.53 / 6.3 & 0.38--0.66 & 0.41--0.76 & 0.30--0.95 & \textendash \\
5 & Warehouse picking & 17.95 & 1.80 & 1.35 & 2.41 & 5.56 & 23.51 & 0.310 & 4.21 & 0.104 & 2.60 / 31.3 & 1.89--3.27 & 2.00--3.72 & 1.46--4.67 & \textendash \\
6 & Retail cashiering (staffed) & 15.81 & 1.10 & 1.19 & 1.73 & 4.02 & 19.83 & 0.254 & 2.83 & 0.104 & 2.19 / 26.2 & 1.58--2.76 & 1.68--3.12 & 1.22--3.94 & \textendash \\
7 & Heavy trucking & 28.19 & 1.12 & 0.00 & 4.84 & 5.96 & 34.15 & 0.211 & 5.96 & 0.104 & 1.85 / 22.2 & 1.33--2.34 & 1.42--2.65 & 1.02--3.35 & \textendash \\
8 & Fiduciary advisory & 50.51 & 0.25 & 0.00 & 1.47 & 1.72 & 52.23 & 0.034 & 1.72 & 0.046 & 0.72 / 8.6 & 0.51--0.93 & 0.55--1.03 & 0.39--1.33 & \textendash \\
\midrule
9 & Unpaid self-checkout & 0.00 & 17.17 & 0.00 & 3.95 & 21.12 & 21.12 & \textendash & 21.12 & \textendash & \textendash & \textendash & \textendash & \textendash & \textendash \\
\bottomrule
\end{tabular}}
\end{table}

Methodological accounting notes and structural cross-checks in \texttt{data/model\_outputs.json} clarify four boundary choices. The stored field \texttt{malice\_floor\_usd\_hr} records $\widehat M$. A fixed protocol's screening bill can understate that protocol's full cost and still overstate the minimum across designs. For a feasible protocol $d$ at zero pay with screening bill $S_d$ and residual losses $L_d$, both $M_{\min}\le S_d+L_d$ and $S_d\le S_d+L_d$ hold. Neither inequality orders $S_d$ and $M_{\min}$. To establish a cliff before wage parity, one needs a common lower bound strictly above the market wage across all admissible contracts.

First, Row~1 prices paid production $C_H(\$2.00)=\$8.00/\text{hr}$ ($\tau=3.00$, smooth lead $8.1\text{ mo}$) under standard $k=3$ anonymous majority voting (\emph{Crowd($k=3$)}) where individual submissions lack pre-known ground truth, whereas $\widehat M=\$4.49/\text{hr}$ prices screening via $1$-second gold-question checks; if \emph{Audit-unpaid} were feasible on every production task at $w_H=\$2.00/\text{hr}$, Assumption~\ref{ass:checking}'s infimum would cap paid cost at $\$2.00+\$4.49=\$6.49/\text{hr}$ ($\tau\le 2.25$, smooth lead $\Delta t\le 6.9\text{ mo}$), without establishing $M_{\min}>w_H$. In Row~1, evaluating random-spammer error $p_e=p/2=0.1975$ at midpoint non-compliance $p=0.395$ gives $k^*(0.1975,0.05)=7$ (and $k^*(0.45055,0.05)=275$ at the $90.11\%$ failure rate, or $277$ at rounded $p_e=0.4506$), while adversarial saboteurs require $k^*(0.395,0.01)=121$ ($k^*(0.395,0.05)=61$). Second, Rows~3--8 set $\widehat M=m_H(w_H)+v_{\rm fix}(w_H)$ holding fraud loss and fixed monitoring frozen at observed market wages rather than extrapolating Lemma~\ref{lem:malice}'s endogenous moral-hazard surge at $w\to 0$ (Rows~6 and~9 change both the worker population and the verification protocol); for Row~3, replacing the API-floor stepwise rate $g_J=0.0751/\text{mo}$ ($\Delta t_J=6.7\text{ mo}$) with the GPT-4-class stepwise rate gives $5.0\text{ mo}$ over 2023--2025 or $8.6\text{ mo}$ when watched through October~2026. Third, if Row~2 survey platforms pay rejected respondents ($p=0.49,w_H=\$8.00,a=\$1.25$) under Audit-paid $(w_H+a)/(1-p)$, replacement wages add $pw_H/(1-p)=\$7.69/\text{hr}$, raising checking cost to $v_H=\$10.14/\text{hr}$ and total cost to $\$18.14/\text{hr}$. Fourth, comparing Row~6 staffed cashiers ($\$15.81/\text{hr}$ wage, $0.21\%$ active-lane scan shrink) against Row~9 unpaid self-checkout ($3.50\%$ scan shrink \citep{grabango2023sco}) at FMI's $\$49.06$ average supermarket basket \citep{fmi2025facts} places the pure scan-shrink break-even at $\$15.81/(0.0350-0.0021)=\$480.55/\text{hr}$, or $9.80$ baskets per hour (including Row~6's $\$2.92/\text{hr}$ checking and Row~9's $\$3.95/\text{hr}$ attendant share shifts break-even to $9.16$ baskets per hour); at $10$ baskets per hour ($\$490.60/\text{hr}$), unpaid self-checkout costs $\$21.12/\text{hr}$ against $\$19.76/\text{hr}$ on an active-lane scan-shrink basis ($\$15.81$ wage plus $\$1.03$ lane scan shrink plus $\$2.92$ checking, versus $\$19.83/\text{hr}$ in Row~6's store-wide employee-shrink benchmark).

\paragraph*{Narrow subjective-malice stratification (Rows~5--8).}
To separate narrow subjective-malice costs from general-agency and accident-safety overhead (Table~\ref{tab:taxonomy}), Table~\ref{tab:narrow_malice} recomputes Rows~5--8 using only sub-components already documented in \texttt{data/sector\_malice\_tax.csv}. It strips JOLTS onboarding and vetting turnover friction from warehousing and cashiering, and removes 100\% of commercial motor insurance and errors-and-omissions coverage from heavy trucking and fiduciary advisory as conservative pure-malice lower bounds.

\begin{table}[ht!]
\centering
\caption{\textbf{Narrow subjective-malice sensitivity for bundled physical and advisory rows (Rows~5--8).} Hourly costs in U.S.\ dollars. Broad columns reproduce Table~\ref{tab:sectors} and Table~\ref{tab:sensitivity}; narrow columns strip bundled JOLTS onboarding/vetting (Rows~5--6) or 100\% of general commercial/E\&O insurance (Rows~7--8) from $v_H$ and $\widehat M$, holding wages $w_H$, direct malice losses $m_H$, and decline rates $g$ fixed.}
\label{tab:narrow_malice}
\resizebox{\linewidth}{!}{%
\scriptsize
\setlength{\tabcolsep}{3.5pt}
\renewcommand{\arraystretch}{1.12}
\begin{tabular}{@{}cl rrrr l rrrr@{}}
\toprule
& & \multicolumn{4}{c}{Broad benchmark (Table~\ref{tab:sectors})} & & \multicolumn{4}{c}{Narrow malice bound} \\
\cmidrule(lr){3-6}\cmidrule(l){8-11}
\# & Sector ($w_H$) & $T_H$ & $\tau$ & $\widehat M$ & $\Delta t$ (mo) & Excluded general-agency / insurance item (\$/hr) & $T_{\rm nar}$ & $\tau_{\rm nar}$ & $\widehat M_{\rm nar}$ & $\Delta t_{\rm nar}$ (mo) \\
\midrule
5 & Warehouse picking (\$17.95) & 5.56 & 0.310 & 4.21 & 31.3 & JOLTS onboarding/vetting (1.06) & 4.50 & 0.251 & 3.15 & 25.9 \\
6 & Retail cashiering, staffed (\$15.81) & 4.02 & 0.254 & 2.83 & 26.2 & JOLTS onboarding (0.54) & 3.48 & 0.220 & 2.29 & 23.0 \\
7 & Heavy trucking (\$28.19) & 5.96 & 0.211 & 5.96 & 22.2 & ATRI commercial insurance (4.84) & 1.12 & 0.040 & 1.12 & 4.5 \\
8 & Fiduciary advisory (\$50.51) & 1.72 & 0.034 & 1.72 & 8.6 & E\&O insurance (1.47) & 0.25 & 0.005 & 0.25 & 1.3 \\
\bottomrule
\end{tabular}}

\vspace{3pt}
\begin{minipage}{\linewidth}
\footnotesize
Notes. Sub-component breakdowns come directly from \texttt{data/sector\_malice\_tax.csv}. Row~5 retains $m_H=\$1.80$, wage-scaled time-off-task oversight $v_{\rm dep}=\$1.35$, and fixed WMS/scanner/cycle-count QA ($\$1.35$), yielding $v_{\rm nar}=\$2.70$ and $\widehat M_{\rm nar}=\$1.80+\$1.35=\$3.15$. Row~6 retains $m_H=\$1.10$, POS oversight $v_{\rm dep}=\$1.19$, and fixed EAS/camera/LP tech ($\$1.19$), yielding $v_{\rm nar}=\$2.38$ and $\widehat M_{\rm nar}=\$1.10+\$1.19=\$2.29$. Rows~7 and~8 set $v_{\rm nar}=\$0.00$ as pure theft/fraud lower bounds; attributing $25\%$ of Row~7's commercial insurance ($\$1.21/\text{hr}$) to theft and moral hazard yields $T_H=\widehat M=\$2.33/\text{hr}$, $\tau=0.083$, and $\Delta t=9.2\text{ mo}$. Narrow leads evaluate $\ln(1+\tau_{\rm nar})/g\times 12$ at the exact rates in \texttt{data/model\_outputs.json}: $g=0.103584/\text{yr}$ (ARK 2015--2025, Rows~5--7) and $g=0.046463/\text{yr}$ (robo-advisory 2014--2025, Row~8). Rows~1--3 and Row~9 exclude turnover and accident insurance directly; Row~4 pairs direct non-delivery and fraud losses ($\$1.80/\text{hr}$) with a single bundled anti-fraud, daily biometric KYC, support, and commercial auto-insurance line ($\$4.05/\text{hr}$) that public sources do not disaggregate. Among Rows~5--8, both $\tau_{\rm nar}$ and $\Delta t_{\rm nar}$ preserve the order $5>6>7>8$; across all eight paid rows, $\tau_{\rm nar}$ stays strictly descending ($1>2>3>4>5>6>7>8$), while $\Delta t_{\rm nar}$ drops Row~7 below Rows~1, 4, and~2 and Row~8 below Row~3.
\end{minipage}
\end{table}

\subsection{Complete cognitive API and physical robot cost series}\label{app:cost_series}

Table~\ref{tab:full_cost_series} reports all $18$ individual cost decline trajectories and two pooled domain cluster bootstraps from \texttt{data/\allowbreak robot\_cost\_trends.csv} ($68$ rows). Every $n=2$ series is an exact endpoint log-ratio rather than an OLS regression. Across the eight record-setting API floor releases from \texttt{text-davinci-003} ($\$10.20/1{,}000$ on November~28, 2022) through the March~2023, June~2023, and January~2024 \texttt{gpt-3.5-turbo} cuts ($\$1.02$, $\$0.77$, $\$0.265$), \texttt{claude-3-haiku} ($\$0.1375$), \texttt{gpt-4o-mini} ($\$0.081$), the August~2024 \texttt{gemini-1.5-flash} cut ($\$0.0405$), to \texttt{gpt-5-nano} ($\$0.029$ on August~7, 2025), unit classification price fell $351.7$-fold in $32.30$ months \citep{openai2025pricing,anthropic2026pricing,google2025gemini,deepseek2024v3}. Non-fixed-capability hardware tiers in \texttt{data/robot\_cost\_trends.csv} (such as Unitree H1 at $\$90{,}000$, G1 at $\$16{,}000$, and R1 at $\$5{,}900$ across $47\text{ kg}$ to $25\text{ kg}$ frames \citep{unitree2025pricing}, Locus assistive AMR RaaS at $\$3.85$ to $\$11.56/\text{hr}$ \citep{warehousefieldbook2025}, and Aurora autonomous freight guidance at $\$0.85/\text{mi}$ or $\$38.82/\text{hr}$ \citep{aurora2025daas}) are archived as point benchmarks and never mixed into fixed-capability decline slopes.

\begin{table}[ht!]
\centering
\caption{\textbf{Complete cognitive API, physical robotics, and robo-advisory cost decline series.} Parentheses show $95\%$ bootstrap intervals ($10{,}000$ replicates). All $n=2$ rows are two-point endpoint log-ratios.}
\label{tab:full_cost_series}
\resizebox{\linewidth}{!}{%
\scriptsize
\setlength{\tabcolsep}{3.0pt}
\begin{tabular}{@{}llccccccc@{}}
\toprule
Series / domain & Data type & $n$ & $g$ (/mo) [95\% CI] & Decline/yr & Halving time [95\% CI] & Mo./drop & Kept & $g_J$ (/mo) \\
\midrule
API record floor (2022--2025) & observed & 8 & 0.1713 (0.1151--0.2578) & 87.20\% & 4.05 mo (2.69--6.02) & 6.61 & 50.3\% & 0.0751 \\
All cognitive API models (2022--2026) & observed & 21 & 0.1150 (0.0650--0.1748) & 74.84\% & 6.03 mo (3.97--10.66) & \textendash & \textendash & \textendash \\
Epoch AI MMLU GPT-4 eq.\ (2023--2025) & observed (2-pt) & 2 & 0.2342 & 93.98\% & 2.96 mo & \textendash & \textendash & \textendash \\
GPT-4-class lineage (2023--2025) & observed & 5 & 0.1674 (0.1254--0.2271) & 86.58\% & 4.14 mo (3.05--5.53) & 6.26 & 37.7\% & 0.0995 \\
GPT-3.5-turbo cuts (watched to Oct 2026) & observed & 3 & 0.1274 & 78.33\% & 5.44 mo & 21.62 & 55.0\% & 0.0208 \\
Claude Haiku 3 to 5.5 (2024--2026) & observed (2-pt) & 2 & 0.0297 & 30.01\% & 23.31 mo & \textendash & \textendash & \textendash \\
Pooled cognitive mean (5 lineages) & cluster boot. & 5 & 0.1460 (0.0856--0.1995) & 82.66\% & 4.75 mo & \textendash & \textendash & \textendash \\
\midrule
Meituan drone operating cost (YoY) & observed (2-pt) & 2 & 0.0426--0.0578 & 40.0--50.0\% & 12.0--16.3 mo & \textendash & \textendash & \textendash \\
Goldman Sachs humanoid BOM (1-yr upper) & proj.\ (2-pt) & 2 & 0.0426 & 40.02\% & 16.27 mo (1.36 yr) & \textendash & \textendash & \textendash \\
Agility Digit operating target (2024--2029) & obs.\ to proj. & 2 & 0.0247 & 25.65\% & 28.07 mo (2.34 yr) & \textendash & \textendash & \textendash \\
BofA humanoid BOM (2025--2030) & proj.\ (2-pt) & 2 & 0.0120 & 13.45\% & 57.58 mo (4.80 yr) & \textendash & \textendash & \textendash \\
BCG spot-welder \$/hr (2015--2025) & obs.\ to proj. & 2 & 0.0116 & 12.94\% & 60.01 mo (5.00 yr) & \textendash & \textendash & \textendash \\
ARK industrial robot unit (2015--2025) & obs.\ to proj. & 2 & 0.0086 & 9.84\% & 80.29 mo (6.69 yr) & \textendash & \textendash & \textendash \\
BofA humanoid BOM (2025--2035) & proj.\ (2-pt) & 2 & 0.0083 & 9.43\% & 83.97 mo (7.00 yr) & \textendash & \textendash & \textendash \\
ARK industrial robot unit (2005--2015) & observed (2-pt) & 2 & 0.0077 & 8.82\% & 90.04 mo (7.50 yr) & \textendash & \textendash & \textendash \\
Fiduciary robo-advisor \% AUM (2014--2025) & observed (2-pt) & 2 & 0.0039 & 4.54\% & 179.12 mo (14.93 yr) & \textendash & \textendash & \textendash \\
BCG spot-welder cell TCO (2005--2014) & observed (2-pt) & 2 & 0.0029 & 3.43\% & 238.65 mo (19.89 yr) & \textendash & \textendash & \textendash \\
McKinsey robot ASP index (1990--2017) & observed (2-pt) & 2 & $\ge$0.0021 & $\ge$2.53\% & $\le$324.01 mo (27.00 yr) & \textendash & \textendash & \textendash \\
BCG spot-welder cell TCO (2014--2025) & obs.\ to proj. & 2 & 0.0019 & 2.30\% & 357.96 mo (29.83 yr) & \textendash & \textendash & \textendash \\
Pooled physical \& advisory median (9 series) & cluster boot. & 9 & 0.0086 (mean 0.0061--0.0259) & 9.84\% & 80.29 mo (6.69 yr) & \textendash & \textendash & \textendash \\
\bottomrule
\end{tabular}}
\end{table}

\subsection{Detailed case-study dossier sources}\label{app:cases}

Table~\ref{tab:case_sources} documents the primary empirical metrics, model mappings, verification notes, and bibliographic sources behind the six headline cases of Table~\ref{tab:stories} and the supporting dossiers in Sections~\ref{sec:stories}, \ref{sec:spiral}, and~\ref{sec:playbook}.

\begin{table}[ht!]
\centering
\caption{\textbf{Primary sources and verification notes for all case dossiers.} Each row links documented empirical metrics to the formal model and verified bibliography entries.}
\label{tab:case_sources}
\scriptsize
\setlength{\tabcolsep}{3.5pt}
\begin{tabular}{@{}>{\raggedright\arraybackslash}p{1.18in}>{\raggedright\arraybackslash}p{1.72in}>{\raggedright\arraybackslash}p{1.05in}>{\raggedright\arraybackslash}p{2.22in}@{}}
\toprule
Case and domain & Documented metrics & Model mechanism & Primary sources and verification notes \\
\midrule
1.\ Crowdsourcing text and surveys & 2.6\% valid MTurk responses (14/529); 9.89\% MTurk vs.\ 43.34\% Prolific usable yield; \$1.90--\$8.17 usable survey cost; 33\%--46\% MTurk and 30\%--34\% Prolific LLM use; Sep 30, 2026 MTurk closure & Lemma~\ref{lem:condorcet} ($p_e=p/2$), Theorem~\ref{thm:cliff}(b), Proposition~\ref{prop:synthetic} & Peer-reviewed crowd and LLM-use audits plus platform closure notices \citep{webb2022too,oconnell2025caution,douglas2023data,veselovsky2023artificial,veselovsky2025prevalence,zhang2024generative,gilardi2023chatgpt,hara2018datadriven,mturk2026shutdown,kauffman2026mturk} \\
2.\ Gig food and parcel delivery & \$2.59M DoorDash phantom-order restitution; \$1M+ account-takeover theft; 1\%--3\% dispute loss; Just Eat daily facial checks; Starship $>$10M, Coco \$1.95, Meituan $>$900k drone orders & Theorem~\ref{thm:parity}, Proposition~\ref{prop:bond}(c) & DOJ sentencings, UK Home Office, SEC Form~8-K, and operator disclosures \citep{doj2026doordashphantom,doj2024doordashtakeover,korefi2025delivery,ukhomeoffice2025delivery,starship2025,starship2026tenmillion,coco2025,serverobotics2025,serverobotics2025sec,meituan2025autonomous,meituan2026drone}; lifetime self-report survey \citep{usfoods2019delivery} excluded from per-order loss \\
3.\ Retail shrink and unpaid self-checkout & \$112.1B U.S.\ shrink (1.60\% sales, 29\% employee theft); 3.50\% SCO vs.\ 0.21\% cashier scan shrink (16.7x); 12,000 Dollar General stores; Ocado CFC 0.40\% food waste & Lemma~\ref{lem:malice} at $w=0$, Theorem~\ref{thm:cliff}(a), Row~9 ($w_H=0$) & NRF, Grabango CV, ECR, FMI, and Ocado disclosures \citep{nrf2023nrss,grabango2023sco,beck2018sco,fmi2025facts,retaildive2024dollargeneral,ocado2021annual}; scan shrink and food waste kept on separate denominators \\
4.\ Cashierless grocery video QA & Reported $\approx$700/1,000 Just Walk Out sales reviewed by $\approx$1,000 workers in India vs.\ $<$50/1,000 target; Fresh supermarket exit Apr 2024 & Certified robot price $c_R$ inclusive of machine QA & Investigative report and official dispute \citep{wayt2024justwalkout}; explicitly records Amazon's statement that associates primarily labeled training clips \\
5.\ Platform insider bribery & $>\$100\text{k}$ in seller bribes to Amazon staff; $>$24 Meta employees and guards fired/disciplined as Oops queue grew from 22k to $>$50k tickets & Lemma~\ref{lem:malice} high-bribe limit ($b\gg\beta_d w$), Proposition~\ref{prop:bond}(c) & Federal bribery indictments and internal audit reporting \citep{doj2020rosenberg,doj2023rosenberg,grind2022metaoops} \\
6.\ Warehouse cost of watching & $\approx$150\% annual hourly turnover (\$8B/yr attrition); Shreveport $\approx$1,000 robots ($-25\%$ staff, $-\$0.30$/item), 75\% automation target; Digit and Figure~02 pilots & Supervision and tracking in $v_H$ (turnover excluded from $m_H$) & Labor investigations and industrial robotics reports \citep{kantor2021amazon,delrey2022memo,ellis2022attrition,weise2025shreveport,agility2024gxo,agility2024digit,figure2025bmw,ifr2025world,bcg2015robotics,ark2018bigideas,mckinsey2017automation,morganstanley2025humanoid,bofa2025humanoid,goldmansachs2024humanoid} \\
7.\ RLHF black markets and migration gating & Leaked Scale AI cheater ledgers and account resale markets; Prolific $<$0.1\% ID-fraud acceptance; CloudResearch Sentry $<$1\% human false positives & Lemma~\ref{lem:contagion}, Theorem~\ref{thm:contagion} & Leaked tasker ledgers and platform KYC benchmarks \citep{rollet2025scaledocs,rollet2025scaleaccounts,bi2025outlier,prolific2026identity,cloudresearch2026sentry,chmielewski2020mturk,peer2022data} \\
8.\ Stolen-identity rideshare ring vs.\ Waymo & 19 defendants opened $>$2,000 fraudulent gig driver accounts with stolen SSNs; Waymo $>$14M autonomous paid trips in 2025 & Judgment-proof share $p_\infty>0$ in Proposition~\ref{prop:bond}(c) & \emph{U.S.\ v.\ Aguiar et al.}\ indictment and autonomous ride logs \citep{doj2021barbosa,smiley2024priscila,waymo2025review,uber2026form10k} \\
9.\ Builder.ai and digital ad fraud & Builder.ai May 2025 insolvency following inflated-sales reporting with VerSe; \$84B global ad fraud (22\% spend); 819M human hours on reCAPTCHAv2 & Vendor opacity and web-scale verification tax $v_H$ & Insolvency and Bloomberg VerSe reporting, ANA/Juniper ad-fraud audits, and CAPTCHA user study \citep{sun2025builderai,techcrunch2025builderai,juniper2023adfraud,ana2023programmatic,searles2023dazed} \\
10.\ Surety bonds, reward hacking, and outages & \$75,000 FMCSA broker bond vs.\ PRC Labor Contract Law Art.~9 employee deposit ban; frontier AI reward hacking; 8.5M Windows devices hit by CrowdStrike update & Proposition~\ref{prop:bond} legal scope; Proposition~\ref{prop:centralized} correlated risk & Statutory bond/labor law, METR, Microsoft outage report, and sector cost benchmarks \citep{fmcsa387broker,prc2007laborlaw,metr2025reward,weston2024crowdstrike,elish2019moral,insureon2025eo,morningstar2025robo,vanguard2025digital,kitces2024advisor,atri2026trucking,cargonet2026theft,bls2025oews,bls2025jolts,acfe2024nations,shrm2022cph,activatedinsights2025} \\
\bottomrule
\end{tabular}
\end{table}